\documentclass[11pt]{article}

\usepackage{fullpage}
\usepackage[protrusion=true,expansion=true]{microtype}
\usepackage{amsmath}
\usepackage{amsfonts}
\usepackage{amsthm}
\usepackage{smile}
\usepackage[colorlinks,linkcolor=red,anchorcolor=blue,citecolor=blue]{hyperref}
\usepackage{colortbl}
\definecolor{LightCyan}{rgb}{0.8, 0.9, 1}
\usepackage{titletoc}
\allowdisplaybreaks

\title{\huge Decision-Entropy Modulus: Sharp Complexity \\Characterizations for Offline Bandits}

\author{
    Qiwei Di\thanks{Equal contribution} \thanks{Department of Computer Science, University of California, Los Angeles, CA 90095, USA; e-mail: {\tt qiwei2000@cs.ucla.edu}}
    ~~
    Qingyue Zhao\footnotemark[1] \thanks{Department of Computer Science, University of California, Los Angeles, CA 90095, USA; e-mail: {\tt zhaoqy24@cs.ucla.edu}}
    ~~
    Kaixuan Ji\thanks{Department of Computer Science, University of California, Los Angeles, CA 90095, USA; e-mail: {\tt kaixuanji@cs.ucla.edu}}
    ~~
    Quanquan Gu\thanks{Department of Computer Science, University of California, Los Angeles, CA 90095, USA; e-mail: {\tt qgu@cs.ucla.edu}}
}
\date{}

\newcommand{\kl}[2]{\ensuremath{\mathsf{KL}\left(#1 \,\middle\|\, #2\right)}}
\newcommand{\kls}[2]{\ensuremath{\mathsf{kl}\left(#1 \,\middle\|\, #2\right)}}
\newcommand{\tv}[2]{\ensuremath{\mathsf{TV}\left(#1,\, #2\right)}}
\providecommand{\unif}{\mathsf{Unif}}
\providecommand{\Bern}{\mathsf{Bern}}
\providecommand{\conv}{\operatorname{conv}}
\providecommand{\supp}{\operatorname{supp}}
\providecommand{\offdec}{\mathsf{off\text{-}dec}}
\providecommand{\udec}{\mathsf{dem}}
\providecommand{\Ent}{\mathsf{H}}
\providecommand{\Nfrac}{N_{\mathrm{frac}}}
\providecommand{\subopt}{\mathrm{SubOpt}}

\renewcommand{\lstep}[1]{\stackrel{\text{(#1)}}{\le}}
\renewcommand{\estep}[1]{\stackrel{\text{(#1)}}{=}}
\renewcommand{\gstep}[1]{\stackrel{\text{(#1)}}{\ge}}

\begin{document}

\maketitle

\begin{abstract}
We study the minimax statistical complexity of offline bandit learning with a general reward function class $\cF \subset [-1, 1]^{\cA}$ over $K$ actions under a fixed behavior policy $\mu \in \Delta(\cA)$. Fixing the exploration distribution to $\mu$ in the constrained PAC Decision-Estimation Coefficient (DEC) yields a single-radius offline DEC; we show that on every compact convex class it characterizes the $n$-sample minimax risk $R_n(\cF, \mu)$ up to a $\log(eK)$ factor, and prove that this $\Theta(\log K)$ separation is worst-case tight. To break this barrier with a more geometric complexity measure, we introduce the \emph{decision-entropy modulus} $\udec_n(\cF, \mu)$, which calibrates each local $L_2(\mu)$-ball radius directly against the covering-style decision entropy of its near-optimal action sets. We prove that $\udec_n$ characterizes the sample complexity of every compact convex offline bandit up to doubly logarithmic $\log\log(eK)$ factors, extends naturally to compact metric action spaces, and provides a universal lower bound even without convexity. Moving beyond convexity, we establish a decomposition for finite unions of reward classes into within-piece risk and a cross-piece \emph{posterior aggregation complexity} with no explicit penalty in the number of pieces, illustrated by an all-sample-size characterization for Gaussian bandits with multiple optimal arms. Finally, for convex classes admitting sharp $S$-scale affine decompositions, a rank-calibrated multiscale upper bound removes the residual $\log\log(eK)$ gap at the same sample size $n$, yielding exact minimax rates for arbitrary non-uniform tabular and hypercube linear bandits; we further evaluate our framework explicitly across spherical linear, quadratic concave, and sparse linear families.
\end{abstract}

\section{Introduction}\label{sec:intro}

In offline bandit learning \citep{swaminathan2015counterfactual,xiao2021optimality,rashidinejad2021bridging,jin2021pessimism}, a learner observes $n$ independent action--reward pairs collected passively under a fixed behavior policy $\mu$ and outputs a policy minimizing worst-case expected suboptimality over a known reward function class $\cF$. In interactive decision making, unifying complexity measures such as the Decision-Estimation Coefficient (DEC) \citep{foster2021statistical,foster2023tight} and fractional-covering characterizations \citep{chen2024assouad} tightly capture adaptive exploration. In the passive offline setting, however, existing analyses largely rely on pessimistic algorithms and worst-case coverage or concentrability coefficients \citep{jin2021pessimism,rashidinejad2021bridging,xie2021bellman,li2022pessimism,nguyentang2024statistical,ji2026optimal}, which can be arbitrarily loose when logging coverage varies across actions or when only local reward geometry governs decision difficulty. While recent work has explored DEC-inspired offline complexity measures such as the Offline Estimation Coefficient \citep{mao2024fast}, its upper and lower bounds remain loose and do not tightly characterize the minimax risk. This leaves open a fundamental question:
\begin{center}
    \emph{What intrinsic complexity measure characterizes the minimax statistical complexity of offline bandit learning?}
\end{center}

A natural starting point is the constrained PAC DEC of \citet[Eq.~(10)]{foster2023tight}, which separates the learner's exploration distribution from its output policy; fixing the exploration distribution to the behavior policy $\mu$ yields a direct offline counterpart, the single-radius offline DEC. In this paper, we first pin down the exact limits of this direct offline specialization and show that it suffers an unavoidable $\Theta(\log K)$ gap even on convex classes, and then develop a sharper local decision-theoretic complexity framework spanning convex classes, non-convex unions, and structured multiscale problems. Our main contributions are summarized as follows:
\begin{itemize}[leftmargin=*]
    \item \emph{Single-radius offline DEC and its $\log K$ barrier.} Specializing the constrained PAC DEC to a fixed behavior policy $\mu$ yields a single-radius offline DEC $\offdec_{1/\sqrt{n}}(\cF, \mu)$. Via a quadratic extension property on convex classes, we prove that $\offdec_{1/\sqrt{n}}(\cF, \mu)$ characterizes the $n$-sample minimax risk $R_n(\cF, \mu)$ of every compact convex class over $K$ actions up to a $\log(eK)$ factor, and we construct a smooth quadratic decision problem showing that this $\Theta(\log K)$ separation is worst-case tight.
    \item \emph{Universal convex characterization via decision-entropy modulus.} To break the $\log K$ barrier with a more geometric complexity measure, we introduce the \emph{decision entropy} $\Ent(\cS, \epsilon)$ and the \emph{decision-entropy modulus} $\udec_n(\cF, \mu)$, which calibrates each local $L_2(\mu)$-ball radius to the covering-style entropy of its near-optimal action sets. Through a recursive posterior compression analysis, we prove that $\udec_n$ characterizes the sample complexity of every compact convex offline bandit up to doubly logarithmic $\log\log(eK)$ factors, extends naturally to compact metric action spaces by replacing $\log K$ with the global decision entropy, and yields a universal lower bound even without convexity.
    \item \emph{Beyond convexity and multiscale sharpening.} For any finite union of compact classes $\cF = \bigcup_{m=1}^M \cF_m$, we establish an exact factor-two decomposition splitting $R_n(\cF, \mu)$ into the worst within-piece risk plus a cross-piece \emph{posterior aggregation complexity} $\mathfrak{A}_n$ with no explicit $\log M$ penalty, and evaluate $\mathfrak{A}_n$ sharply across all sample sizes for Gaussian bandits with multiple optimal arms. Finally, for convex classes admitting sharp $S$-scale affine decompositions, we prove a rank-calibrated multiscale upper bound that eliminates the residual $\log\log(eK)$ gap at the exact sample size $n$---yielding matching minimax rates for arbitrary non-uniform tabular and hypercube linear bandits---and we further instantiate our complexity measures across spherical linear, quadratic concave, and sparse linear families.
\end{itemize}
Table~\ref{tab:examples-summary} summarizes the resulting unsaturated rates of $\offdec_{1/\sqrt{n}}$, $\udec_n$, and $R_n$ across representative convex and non-convex offline bandit families (detailed in Appendix~\ref{app:applications}).

\begin{table}[t]
\centering
\renewcommand{\arraystretch}{1.35}
\small
\begin{tabular}{lc>{\columncolor{LightCyan}}cc}
\hline
\textbf{Problem} & \textbf{Offline DEC} $\offdec_{1/\sqrt{n}}$ & \textbf{DEM} $\udec_n$ & \textbf{Minimax Risk} $R_n$ \\
\hline
Uniform tabular & $\sqrt{K / n}$ & $\sqrt{K\log K / n}$ & $\sqrt{K\log K / n}$ \\[3pt]
Non-uniform tabular & $(n\mu_{(1)})^{-1/2}$ & $\max_j \sqrt{\frac{\log(j+1)}{n\mu_{(j)}}}$ & $\max_j \sqrt{\frac{\log(j+1)}{n\mu_{(j)}}}$ \\[2pt]
Isotropic hypercube box & $\sqrt{d / n}$ & $d / \sqrt{n}$ & $d / \sqrt{n}$ \\
Isotropic linear sphere & $\sqrt{d / n}$ & $d / \sqrt{n}$ & $d / \sqrt{n}$ \\
Anisotropic linear sphere & $\sqrt{D_{\bSigma} / n}$ & $\sqrt{W_{\bSigma} / n}$ & $\sqrt{T_{\bSigma} / n}$ \\
Isotropic quadratic concave & $d / (\alpha n)$ & $d^2 / (\alpha n)$ & $d^2 / (\alpha n)$ \\
Anisotropic quadratic concave & $D_{\bSigma} / (\alpha n)$ & $W_{\bSigma} / (\alpha n)$ & $T_{\bSigma} / (\alpha n)$ \\
Sparse linear sphere (isotropic) & $\sqrt{d / n}$ & $\sqrt{s d\log(ed/s) / n}$ & $\sqrt{s d\log(ed/s) / n}$ \\
\hline
\end{tabular}
\caption{Unsaturated rates of $\offdec_{1/\sqrt{n}}$, $\udec_n$, and $R_n$ across representative convex and non-convex offline bandit families (proved in Appendix~\ref{app:applications}). Here $\mu_{(1)} \le \dots \le \mu_{(K)}$ denote sorted arm probabilities, $d$ is the ambient dimension, $s$ is the sparsity level, $\alpha$ is the quadratic curvature, and $D_{\bSigma} = 1/\lambda_1$, $W_{\bSigma} = \max_k k/\lambda_k$, and $T_{\bSigma} = \operatorname{tr}(\bSigma^{-1})$ for covariance eigenvalues $\lambda_1 \le \dots \le \lambda_d$.}\label{tab:examples-summary}
\end{table}

\paragraph{Notation.}
For any integer $N \ge 1$, we write $[N] \coloneqq \{1, \dots, N\}$. For $x, y \in \RR$, we denote $x \vee y \coloneqq \max\{x, y\}$ and $x \wedge y \coloneqq \min\{x, y\}$. We write $x_n \lesssim y_n$ or $x_n = O(y_n)$ if $x_n \le C y_n$ for a universal constant $C > 0$, $x_n \gtrsim y_n$ if $y_n \lesssim x_n$, and $x_n \asymp y_n$ if both hold. Boldfaced lowercase and uppercase letters denote vectors and matrices, $\eb_i$ is the $i$-th standard basis vector, $\mathbf{1}$ is the all-ones vector, $\norm{\cdot}_2$, $\norm{\cdot}_1$, and $\norm{\cdot}_\infty$ are the Euclidean, $\ell_1$, and $\ell_\infty$ norms, and $\dotp{\xb}{\yb} \coloneqq \xb^\top \yb$ denotes the inner product, with $\dotp{\pi}{h} \coloneqq \sum_{a \in \cA} \pi(a) h(a)$ for $\pi \in \Delta(\cA)$ and $h \in \RR^{\cA}$. For a measurable space $\cX$, $\Delta(\cX)$ denotes the space of probability measures on $\cX$, $\Delta_{\mathrm{fin}}(\cX)$ the subset with finite support, and $\unif(\cX)$ the uniform distribution on a finite set $\cX$. For $P \ll Q$, $\kl{P}{Q}$ and $\tv{P}{Q}$ denote the Kullback--Leibler divergence and total variation distance, and $\conv(\cS)$ denotes the convex hull of a set $\cS$.

\section{Related Work}\label{sec:related}

\paragraph{Offline Bandits, Pessimism, and Coverage Coefficients.}
Policy evaluation and learning from logged bandit feedback were studied early in doubly robust policy learning and counterfactual risk minimization \citep{dudik2011doubly,swaminathan2015counterfactual}, and subsequent work established the minimax optimality of pessimism alongside the impossibility of instance-dependent optimality in batch multi-armed bandits---including sorted-count lower bounds and minimum-count upper bounds in the fixed-design setting \citep[Theorems~1--2]{xiao2021optimality}. In offline bandits and reinforcement learning with general function approximation, pessimistic algorithms under single-policy coverage or concentrability assumptions have been studied extensively \citep{rashidinejad2021bridging,jin2021pessimism,xie2021bellman,li2022pessimism,li2024settling}. More recently, \citet{nguyentang2024statistical} characterized offline decision making through pseudo-dimension and policy transfer coefficients, while \citet{mao2024fast} introduced the Empirical Offline Estimation Coefficient to establish fast $O(1/n)$ convergence under partial coverage.

\paragraph{Decision-Estimation Coefficients and Fractional Covering.}
In interactive decision making, \citet{foster2021statistical} introduced the Decision-Estimation Coefficient (DEC) as a unifying complexity measure for adaptive exploration, and \citet[Eq.~(10)]{foster2023tight} developed the constrained PAC DEC separating exploration and output policies; this local worst-case viewpoint parallels the modulus of continuity in nonparametric estimation \citep{donoho1991geometrizing}. In the offline setting, \citet[Def.~4]{mao2024fast} also proposed an offset-style Offline Estimation Coefficient (OEC), whose upper and lower bounds have mismatched penalty parameters and explicit model-class cardinality dependence; by contrast, we establish the exact $\Theta(\log K)$ barrier of the constrained offline DEC on convex classes and break it via $\udec_n$. To bridge interactive complexity with classical statistical lower bounds, \citet[Eq.~(19)]{chen2024assouad} introduced the fractional covering number (closely related to the maximin level-set volume of \citealp[Def.~7]{hanneke2023bandit}) and combined it with convexified DEC to characterize bandit learnability. Our decision entropy $\Ent(\cS, \epsilon)$ directly adopts this fractional good-action covering structure, calibrating it against local $L_2(\mu)$-ball radii in the passive offline setting rather than interactive exploration; conceptually, calibrating local entropy against sample radius also resonates with local metric-entropy fixed points in convex estimation \citep{neykov2023minimax} and rate-distortion approximate-action targets in Bayesian bandits \citep[Section~5.1]{russo2022satisficing}, though here action tolerance is separated from observation radius and targets are recompressed conditionally on fresh data.

\paragraph{Information-Theoretic Minimax Analysis and Structured Bandits.}
Classical minimax lower-bound techniques rest on Le Cam, Fano, and Assouad methods \citep{lecam1973convergence,assouad1983deux,yu1997assouad,tsybakov2009introduction,wainwright2019high,polyanskiy2025information}. On the upper-bound side, \citet{russo2016information} pioneered information-theoretic Bayesian regret bounds via the information ratio, \citet{lattimore2019information} combined this framework with Sion's minimax theorem to derive minimax regret bounds directly, and chaining over metric action spaces has been used to eliminate logarithmic factors in structured bandits \citep{dudley1967sizes,talagrand2014upper,gouverneur2024chained}. Concrete minimax rates have also been studied extensively across structured convex bandit families, including linear bandits on the hypercube and sphere \citep{dani2008stochastic,abbasi2011improved,lattimore2020bandit} and strongly convex or concave quadratic bandits \citep{shamir2013complexity}.

\paragraph{Non-Convex Classes: Multiple Optimal Arms and Sparse Linear Bandits.}
Two canonical non-convex bandit families are bandits with multiple optimal arms and high-dimensional sparse linear bandits. Multiple optimal arms have been studied in interactive pure exploration \citep{degenne2019pure} and recently in offline multi-armed bandits with KL regularization \citep{ji2026optimal}, where \citet[Theorems~B.1--B.2]{ji2026optimal} established upper and lower bounds for the unregularized subproblem in the large-sample regime that differ by a $\log K$ factor. High-dimensional sparse linear bandits, where the parameter set forms a non-convex union of low-dimensional subspaces, have likewise received substantial attention \citep{abbasi2012online,hao2020high,lattimore2020bandit}.

\section{Problem Setup}\label{sec:setup}

We study offline bandit learning over a finite action space $\cA$ of size $K \coloneqq |\cA| \ge 2$ with a nonempty compact reward function class $\cF \subset [-1, 1]^{\cA}$ under a fixed, known behavior policy $\mu \in \Delta(\cA)$. Given a sample budget $n \ge 1$, the learner knows $(\cA, \cF, \mu, n)$ and receives an offline dataset $\cD = (Z_1, \dots, Z_n) \in \cZ^n$, where $\cZ \coloneqq \cA \times \RR$, generated as follows:
\begin{itemize}[leftmargin=*]
    \item Before sampling begins, nature fixes an unknown reward function $f \in \cF$.
    \item Independently for each $t \in [n]$, an action $X_t \sim \mu$ is drawn from the behavior policy and a noisy reward $Y_t = f(X_t) + \varepsilon_t$ is observed with $\varepsilon_t \given X_t \sim \cN(0, 1)$, forming $Z_t = (X_t, Y_t)$.
    \item After observing $\cD$, the learner outputs a policy $\hat{\pi} = \mathtt{Alg}(\cD) \in \Delta(\cA)$ via a measurable mapping $\mathtt{Alg} : \cZ^n \to \Delta(\cA)$.
\end{itemize}
Let $P_f$ denote the single-sample joint law of $(X_t, Y_t)$ under reward function $f$, so that $\cD \sim P_f^{\otimes n}$. Since the action marginal $X_t \sim \mu$ is invariant across $\cF$, the single-sample KL divergence between any $g, h \in \cF$ is given exactly by
\begin{align}\label{eq:gaussian-kl-exact}
    \kl{P_g}{P_h}
    \;=\; \sum_{a \in \cA} \mu(a)\,\kl{\cN(g(a), 1)}{\cN(h(a), 1)}
    \;=\; \frac{1}{2}\norm{g - h}_\mu^2,
\end{align}
where $\norm{g - h}_\mu \coloneqq \bigl(\sum_{a \in \cA} \mu(a)(g(a) - h(a))^2\bigr)^{1/2}$ is the $\mu$-weighted $L_2$ seminorm on $\RR^{\cA}$. Consequently, $\kl{P_g^{\otimes n}}{P_h^{\otimes n}} = \frac{n}{2}\norm{g - h}_\mu^2$, so pairwise KL divergence over $n$ offline samples is determined exactly by $\norm{\cdot}_\mu$.

\begin{definition}\label{def:minimax-risk}
For any reward function $f \in [-1, 1]^{\cA}$, let $f^\star \coloneqq \max_{a \in \cA} f(a)$ be its optimal value. The \emph{suboptimality gap} of an action $a \in \cA$ and of a policy $\pi \in \Delta(\cA)$ are
\begin{align}\label{eq:loss-def}
    \subopt(a; f) \;\coloneqq\; f^\star - f(a),
    \qquad
    \subopt(\pi; f) \;\coloneqq\; \EE_{a \sim \pi}\big[\subopt(a; f)\big] \;=\; f^\star - \dotp{\pi}{f}.
\end{align}
For a nonempty compact class $\cF \subset [-1, 1]^{\cA}$, behavior policy $\mu \in \Delta(\cA)$, and sample size $n \ge 1$, the $n$-sample \emph{minimax risk} and \emph{minimax sample complexity} at target accuracy $\epsilon > 0$ are
\begin{align}\label{eq:minimax-risk}
    R_n(\cF, \mu) &\;\coloneqq\; \inf_{\mathtt{Alg}} \sup_{f \in \cF} \EE_{\cD \sim P_f^{\otimes n}}\Big[\subopt\big(\mathtt{Alg}(\cD); f\big)\Big], \nonumber\\
    n^\star(\epsilon; \cF, \mu) &\;\coloneqq\; \inf\big\{n \ge 1 : R_n(\cF, \mu) \le \epsilon\big\},
\end{align}
where the infimum in $R_n(\cF, \mu)$ ranges over all measurable algorithms $\mathtt{Alg} : \cZ^n \to \Delta(\cA)$.
\end{definition}

Note that $f^\star$ is maximized over the entire action space $\cA$ regardless of whether the optimal action lies in $\supp(\mu)$; actions with $\mu(a) = 0$ are never observed in $\cD$, yet may still be optimal or suboptimal under $f \in \cF$. Moreover, $f \in [-1, 1]^{\cA}$ guarantees $\subopt(\pi; f) \le 2$ and hence $R_n(\cF, \mu) \le 2$ for every $n \ge 1$.

We adopt unit Gaussian noise $\cN(0, 1)$ as our primary observation model so that $R_n(\cF, \mu)$ is governed by the exact KL identity~\eqref{eq:gaussian-kl-exact}. Our general upper bounds extend directly to dominated conditionally $1$-sub-Gaussian observation models (including bounded and Bernoulli rewards; arbitrary $1$-sub-Gaussian noise can be reduced to the dominated case by adding independent $\cN(0, 1)$ noise internally), while our lower bounds and Gaussian tail refinements are stated under $\cN(0, 1)$.

\section{Universal Characterization of Convex Offline Bandits}\label{sec:convex-universal}

In interactive decision making, the constrained PAC Decision-Estimation Coefficient (DEC) of \citet[Eq.~(10)]{foster2023tight} (building on \citealp{foster2021statistical}) characterizes minimax complexity by jointly optimizing over the learner's exploration distribution and output policy. In offline bandits, the learner cannot choose how data are collected: the exploration distribution is fixed to the behavior policy $\mu$, so pairwise KL divergence between models is determined exactly by $\norm{f - \bar{f}}_\mu$ through~\eqref{eq:gaussian-kl-exact} and decouples from the output policy $\pi$.

\subsection{Single-Radius Offline DEC and Its \texorpdfstring{$\log K$}{log K} Barrier}\label{sec:dec-barrier}

Fixing the exploration distribution to $\mu$ in the constrained PAC DEC restricts statistically indistinguishable alternatives around a reference model $\bar{f} \in \cF$ to the $L_2(\mu)$-ball $\cF_{\bar{f}, r} \coloneqq \{f \in \cF : \norm{f - \bar{f}}_\mu \le r\}$. We begin by analyzing this direct offline specialization.

\begin{definition}\label{def:off-dec}
For a nonempty compact class $\cF \subset [-1, 1]^{\cA}$, behavior policy $\mu \in \Delta(\cA)$, reference model $\bar{f} \in \cF$, and radius $r \ge 0$, the \emph{constrained offline Decision-Estimation Coefficient} (DEC) at $\bar{f}$ and over $\cF$ are defined as
\begin{align}\label{eq:off-dec-def}
    \offdec_r(\bar{f}; \cF, \mu) &\;\coloneqq\; \inf_{\pi \in \Delta(\cA)} \sup_{f \in \cF_{\bar{f}, r}} \subopt(\pi; f),
    &
    \offdec_r(\cF, \mu) &\;\coloneqq\; \sup_{\bar{f} \in \cF} \offdec_r(\bar{f}; \cF, \mu).
\end{align}
\end{definition}

When the reward class $\cF$ is compact and convex, the constrained offline DEC characterizes the minimax risk up to a logarithmic factor in the number of actions.

\begin{theorem}\label{thm:dec-char}
Let $\cF \subset [-1, 1]^{\cA}$ be a nonempty compact convex class. For every behavior policy $\mu \in \Delta(\cA)$ and every sample size $n \ge 1$,
\begin{align}\label{eq:dec-sandwich}
    \offdec_{1/\sqrt{n}}(\cF, \mu) \;\lesssim\; R_n(\cF, \mu) \;\lesssim\; \log(eK)\,\offdec_{1/\sqrt{n}}(\cF, \mu).
\end{align}
\end{theorem}

Crucially, the $\log K$ gap in~\eqref{eq:dec-sandwich} is worst-case tight. To illustrate this, for any $K \ge 2$ and $r > 0$, let $\mathfrak{C}_K(r)$ denote the collection of all pairs $(\cF, \mu)$ where $\cF \subset [-1, 1]^{\cA}$ is a nonempty compact convex class on a $K$-action space $\cA$, $\mu \in \Delta(\cA)$, and $\offdec_r(\cF, \mu) > 0$.

\begin{theorem}\label{thm:dec-sep}
For all sufficiently large $K$ and every sample size $n \ge K\log K$,
\begin{align}\label{eq:dec-sep-r0}
    \inf_{(\cF, \mu) \in \mathfrak{C}_K(1/\sqrt{n})} \frac{R_n(\cF, \mu)}{\offdec_{1/\sqrt{n}}(\cF, \mu)} \;=\; \Theta(1),
    \qquad
    \sup_{(\cF, \mu) \in \mathfrak{C}_K(1/\sqrt{n})} \frac{R_n(\cF, \mu)}{\offdec_{1/\sqrt{n}}(\cF, \mu)} \;=\; \Theta(\log K).
\end{align}
\end{theorem}

Theorems~\ref{thm:dec-char} and~\ref{thm:dec-sep} pin down the worst-case accuracy of the single-radius offline DEC at $1/\sqrt{n}$ on compact convex classes as $\Theta(\log K)$.

\begin{example}\label{ex:linear-covering}
Consider a $d$-dimensional linear bandit with reward functions $f_{\btheta}(\ab) = \dotp{\btheta}{\ab}$ ($\norm{\btheta}_2 \le 1$) over the unit sphere $\mathbb{S}^{d-1}$. Discretizing $\mathbb{S}^{d-1}$ with a standard $\epsilon$-covering net ($\epsilon \in (0, 1/2]$) yields a finite action space with $\log(eK) \asymp d \log(1/\epsilon)$. Applying Theorem~\ref{thm:dec-char} therefore leaves an extra multiplicative gap of order $d \log(1/\epsilon)$ between the upper and lower bounds, scaling linearly with the ambient dimension $d$.
\end{example}

\subsection{Breaking the Barrier via Localized Decision Entropy}\label{sec:dem-characterization}

To tighten the $\Theta(\log K)$ characterization of Section~\ref{sec:dec-barrier}, we need a finer measure of how many distinct candidate actions actually compete within a model class $\cS \subseteq \cF$. The total cardinality $K = |\cA|$ is overly coarse: it counts actions that are never near-optimal and ignores overlap among near-optimal actions across different models. For each $f \in \cF$ and tolerance $\epsilon \ge 0$, let $G_f(\epsilon) \coloneqq \{a \in \cA : \subopt(a; f) \le \epsilon\}$ denote its set of $\epsilon$-optimal actions; a deterministic action cover of $\cS$ is a subset of actions intersecting $G_f(\epsilon)$ for every $f \in \cS$.

Because a learner may output a randomized policy $p \in \Delta(\cA)$, relaxing such a cover from a subset of actions to a distribution asks for the largest guaranteed probability $\inf_{f \in \cS} p(G_f(\epsilon))$ of selecting an $\epsilon$-optimal action uniformly over $\cS$. Its reciprocal is the \emph{fractional covering number} $\Nfrac(\cS, \epsilon)$ introduced by \citet[Eq.~(19)]{chen2024assouad} (closely related to the maximin level-set volume of \citealp[Def.~7]{hanneke2023bandit}, which equals $e^{-\Ent}$ after rescaling bounded rewards and tolerance). Taking the logarithm yields the decision entropy.

\begin{definition}\label{def:decision-entropy}
For any nonempty subset $\cS \subseteq \cF$ and tolerance $\epsilon \ge 0$, the \emph{decision entropy} of $\cS$ at tolerance $\epsilon$ is
\begin{align}\label{eq:decision-entropy}
    \Ent(\cS, \epsilon) \;\coloneqq\; \log \Nfrac(\cS, \epsilon)
    \;=\; \log \inf_{p \in \Delta(\cA)} \sup_{f \in \cS} \frac{1}{p\big(G_f(\epsilon)\big)} \;\in\; [0, \log K],
\end{align}
with $1/0 \coloneqq +\infty$.
\end{definition}

\begin{example}\label{ex:decision-entropy}
Consider $\Ent(\cF, \epsilon)$ on two canonical classes.

\noindent\emph{$K$-armed bandit.} For $\cF = [0, 1]^K$ on $\cA = [K]$ and $\epsilon \in [0, 1)$, the indicator models $e_1, \dots, e_K \in \cF$ have pairwise disjoint $\epsilon$-optimal sets $G_{e_a}(\epsilon) = \{a\}$, while $p = \unif([K])$ achieves $p(G_f(\epsilon)) \ge 1/K$ for every $f \in \cF$. Hence
\begin{align*}
    \Nfrac(\cF, \epsilon) \;=\; K,
    \qquad
    \Ent(\cF, \epsilon) \;=\; \log K.
\end{align*}

\noindent\emph{$d$-dimensional linear bandit.} For $d \ge 2$, $\epsilon \in (0, 1/16]$, and $\cF = \{f_\theta : \norm{\theta}_2 \le 1\}$ with $f_\theta(a) = \la \theta, a \ra$ on a $\delta$-covering net $\cA \subset \mathbb{S}^{d-1}$ ($\delta \le \sqrt{\epsilon}/2$), every nonzero $\theta \in \mathbb{B}_2^d$ satisfies $\subopt(a; f_\theta) \le \frac{1}{2}\norm{a - \theta/\norm{\theta}_2}_2^2$, whereas every $\theta \in \mathbb{S}^{d-1}$ has $G_{f_\theta}(\epsilon) \subseteq \{a \in \cA : \norm{a - \theta}_2 \le \frac{3}{2}\sqrt{\epsilon}\}$. Covering and packing $\mathbb{S}^{d-1}$ at Euclidean scale $\Theta(\sqrt{\epsilon})$ therefore yield
\begin{align*}
    \Ent(\cF, \epsilon) \;\asymp\; d \log(1/\epsilon),
\end{align*}
independent of how finely $\cA$ is discretized.
\end{example}

Using the decision entropy $\Ent(\cdot, t)$, we now introduce our localized complexity measure.

\begin{definition}\label{def:dem}
Let $c_1, c_2 > 0$ be the fixed universal normalization constants specified in Appendix~\ref{app:dem-proofs}. For a nonempty compact class $\cF \subset [-1, 1]^{\cA}$, behavior policy $\mu \in \Delta(\cA)$, and sample size $n \ge 1$, the \emph{decision-entropy modulus} of $(\cF, \mu)$ is
\begin{align}\label{eq:dem-def}
    \udec_n(\cF, \mu) \;\coloneqq\; \sup_{\bar{f} \in \cF,\; r \ge 0} \sup\Big\{ t > 0 \,:\, \Ent(\cF_{\bar{f}, r}, t) \ge c_1 n r^2 \vee c_2 \Big\},
\end{align}
with $\sup \emptyset \coloneqq 0$.
\end{definition}

The next lemma relates $\udec_n(\cF, \mu)$ directly to the single-radius offline DEC of Section~\ref{sec:dec-barrier}.

\begin{lemma}\label{lem:dem-dec-equiv}
Let $\cF \subset [-1, 1]^{\cA}$ be a nonempty compact convex class and $\mu \in \Delta(\cA)$. For every $\bar{f} \in \cF$ and every radius $r \ge 0$,
\begin{align}\label{eq:dec-ent-equiv}
    \offdec_r(\bar{f}; \cF, \mu) \;\asymp\; \sup\big\{ t > 0 \,:\, \Ent(\cF_{\bar{f}, r}, t) \ge c_2 \big\}.
\end{align}
Consequently, for every sample size $n \ge 1$,
\begin{align}\label{eq:dem-dec-sandwich}
    \offdec_{1/\sqrt{n}}(\cF, \mu)
    \;\lesssim\; \udec_n(\cF, \mu)
    \;\lesssim\; \offdec_{\sqrt{\log(eK)/n}}(\cF, \mu)
    \;\lesssim\; \log(eK)\,\offdec_{1/\sqrt{n}}(\cF, \mu).
\end{align}
\end{lemma}

By~\eqref{eq:dec-ent-equiv}, the offline DEC at any fixed radius $r$ is equivalent on convex classes to the constant-threshold decision-entropy level $\Ent(\cF_{\bar{f}, r}, t) \ge c_2$. In the single-radius characterization of Theorem~\ref{thm:dec-char}, the lower bound is governed by the small radius $1/\sqrt{n}$, whereas a universal upper bound must accommodate the worst-case radius $\sqrt{\log(eK)/n}$, leaving a gap of up to $\log(eK)$.

By contrast, the decision-entropy modulus $\udec_n(\cF, \mu)$ replaces a fixed radius with the self-consistent constraint $c_1 n r^2 \le \Ent(\cF_{\bar{f}, r}, t)$: it keeps $r$ at $O(1/\sqrt{n})$ in low-entropy balls where only $O(1)$ actions compete, while allowing $r$ to expand up to $\sqrt{\log(eK)/n}$ in high-entropy balls.

The next theorem characterizes the minimax risk and sample complexity of every compact convex offline bandit in terms of $\udec_n(\cF, \mu)$.

\begin{theorem}\label{thm:dem-char}
For every finite action space $\cA$ of size $K \ge 2$, every nonempty compact convex class $\cF \subset [-1, 1]^{\cA}$, every $\mu \in \Delta(\cA)$, and every sample size $n \ge 1$,
\begin{align}\label{eq:dem-char}
    \udec_n(\cF, \mu) \;\lesssim\; R_n(\cF, \mu)
    \qquad \text{and} \qquad
    R_{\Theta(n\log\log(eK))}(\cF, \mu) \;\lesssim\; \log\log(eK)\,\udec_n(\cF, \mu).
\end{align}
Consequently, defining $N_{\udec}(\epsilon; \cF, \mu) \coloneqq \inf\{n \ge 1 : \udec_n(\cF, \mu) \le \epsilon\}$, the minimax sample complexity satisfies, for every $\epsilon > 0$,
\begin{align}\label{eq:dem-sample-complexity}
    N_{\udec}\big(\Theta(\epsilon);\, \cF, \mu\big)
    \;\le\; n^\star(\epsilon; \cF, \mu)
    \;\lesssim\; \log\log(eK)\,N_{\udec}\!\bigg[\Theta\!\bigg(\frac{\epsilon}{\log\log(eK)}\bigg);\, \cF, \mu\bigg].
\end{align}
Moreover, the lower bound $\udec_n(\cF, \mu) \lesssim R_n(\cF, \mu)$ holds for every nonempty compact class $\cF \subset [-1, 1]^{\cA}$ without requiring convexity.
\end{theorem}

Theorem~\ref{thm:dem-char} reduces the universal characterization gap on compact convex classes exponentially, from $\Theta(\log K)$ in Theorems~\ref{thm:dec-char} and~\ref{thm:dec-sep} to $O(\log\log(eK))$. Revisiting Example~\ref{ex:linear-covering}, where discretizing the $d$-dimensional unit sphere gives $\log(eK) \asymp d \log(1/\epsilon)$, the extra multiplicative factor shrinks from linear in $d$ to $\log\log(eK) \asymp \log(d \log(1/\epsilon))$---only logarithmic in the ambient dimension. Whenever $R_n(\cF, \mu)$ decays polynomially as $n^{-\alpha}$ ($\alpha \in (0, 1]$), \eqref{eq:dem-char} further yields the same-$n$ bound $\udec_n(\cF, \mu) \lesssim R_n(\cF, \mu) \lesssim (\log\log(eK))^{1 + \alpha}\,\udec_n(\cF, \mu)$, whereas~\eqref{eq:dem-sample-complexity} holds universally without regularity assumptions. In fact, under the normalization of Definition~\ref{def:dem}, the quadratic-grid construction of Theorem~\ref{thm:dec-sep} (proved in Appendix~\ref{app:proof-dec-sep}) shows that $\sup R_n(\cF, \mu) / \udec_n(\cF, \mu) = \Theta(\log K)$ at the same sample size $n \ge K\log K$, demonstrating that some sample-size dilation in~\eqref{eq:dem-char} is essential (while leaving open whether a constant-factor dilation already suffices).

The anisotropic rows of Table~\ref{tab:examples-summary} illustrate concretely what the single-scale modulus $\udec_n$ captures and what its residual $\log\log(eK)$ gap misses. For quadratic concave rewards in the unsaturated regime (Proposition~\ref{prop:ex-quadratic}), multiplying $\offdec_{1/\sqrt{n}}$, $\udec_n$, and $R_n$ by $\alpha n$ yields the three spectral orders $D_{\bSigma} = \lambda_1^{-1}$, $W_{\bSigma} = \max_{k \in [d]} k / \lambda_k$, and $T_{\bSigma} = \sum_{i=1}^d \lambda_i^{-1}$, respectively. Under a harmonic covariance spectrum $\lambda_i = \frac{2i}{d(d+1)}$, we have $D_{\bSigma} = W_{\bSigma}$ while $T_{\bSigma} / W_{\bSigma} = \sum_{i=1}^d 1 / i \asymp \log d$: because $\udec_n$ maximizes over a single effective dimension $k$ rather than summing across all spectral scales, it misses the harmonic $\log d$ factor that appears in $R_n$.

\begin{remark}[Extension to Infinite Action Spaces]\label{rem:infinite-actions}
Although Theorem~\ref{thm:dem-char} is stated for finite $\cA$ of size $K$, the same characterization extends directly to any compact metric action space $\cA$ with a Borel behavior policy $\mu \in \Delta(\cA)$ and a compact convex class $\cF \subset C(\cA; [-1, 1])$ of continuous reward functions (compact under the uniform norm). In this setting, $f^\star \coloneqq \max_{a \in \cA} f(a)$, $G_f(\epsilon)$, $\Ent(\cS, \epsilon)$ (minimized over Borel measures $p \in \Delta(\cA)$), and $\udec_n(\cF, \mu)$ remain well defined without change. Replacing $\log K$ by the global decision entropy $\Ent(\cF, \tau)$ yields, for every $\tau > \udec_n(\cF, \mu)$ with $\Ent(\cF, \tau) < \infty$,
\begin{align}\label{eq:dem-infinite}
    \udec_n(\cF, \mu) \;\lesssim\; R_n(\cF, \mu),
    \qquad
    R_{\Theta(n\,L(\tau))}(\cF, \mu) \;\lesssim\; L(\tau)\,\tau,
    \qquad
    L(\tau) \;\coloneqq\; \log\big(e + \Ent(\cF, \tau)\big).
\end{align}
In particular, whenever $\udec_n(\cF, \mu) > 0$, taking $\tau = 2\,\udec_n(\cF, \mu)$ replaces $\log\log(eK)$ in~\eqref{eq:dem-char} by $L_n \coloneqq \log(e + \Ent(\cF, 2\,\udec_n(\cF, \mu)))$, which remains finite on continuous action spaces such as $\mathbb{S}^{d-1}$ and $\mathbb{B}_2^d$ (see Appendix~\ref{app:proof-dem-main} for the proof and Appendix~\ref{app:applications} for concrete applications).
\end{remark}

\section{Beyond Convexity: Exact Piecewise-Convex Decomposition}\label{sec:nonconvex}
The characterizations in Section~\ref{sec:convex-universal} rely on convexity of $\cF$. When $\cF$ is non-convex, a natural approach is to relax the problem to its convex hull $\conv(\cF)$, but doing so can incur substantial additional factors in the minimax risk. In this section, we move beyond convexification to provide a more comprehensive characterization of non-convex offline bandits, establishing an exact decomposition for finite unions of classes.

Suppose $\cF = \bigcup_{m=1}^M \cF_m \subset [-1, 1]^{\cA}$ is a finite union of $M \ge 1$ nonempty compact pieces, and write $V(f) \coloneqq \max_{a \in \cA} f(a)$ for the optimal value functional. For any finite-support joint prior $\nu$ on $\{(m, f) : m \in [M],\, f \in \cF_m\}$ generating $(I, f) \sim \nu$ and $\cD \given (I, f) \sim P_f^{\otimes n}$, define the posterior piece weights and conditional posterior means
\begin{align*}
    p_m(\cD) \;\coloneqq\; \PP_\nu(I = m \given \cD),
    \qquad
    g_m(\cD) \;\coloneqq\; \EE_\nu[f \given I = m, \cD],
    \qquad
    g(\cD) \;\coloneqq\; \sum_{m=1}^M p_m(\cD)\,g_m(\cD)
\end{align*}
(taking $g_m(\cD)$ arbitrary when $p_m(\cD) = 0$).

\begin{definition}[Posterior Aggregation Complexity]\label{def:agg-complexity}
For a finite union $\cF = \bigcup_{m=1}^M \cF_m \subset [-1, 1]^{\cA}$, behavior policy $\mu \in \Delta(\cA)$, and sample size $n \ge 1$, define the \emph{posterior aggregation complexity}
\begin{align}\label{eq:agg-complexity}
    \mathfrak{A}_n\big(\{\cF_m\}_{m=1}^M, \mu\big)
    \;\coloneqq\; \sup_{\nu} \EE_{\nu}\bigg[\sum_{m=1}^M p_m(\cD)\,V\big(g_m(\cD)\big) - V\big(g(\cD)\big)\bigg],
\end{align}
where the supremum ranges over all finite-support joint priors $\nu$ on $\{(m, f) : m \in [M],\, f \in \cF_m\}$.
\end{definition}

Because $V$ is convex, the integrand in~\eqref{eq:agg-complexity} is the nonnegative posterior Jensen gap of $V$ across the pieces: it measures the largest additional decision value an oracle could confer by revealing the true piece index $I$ after observing the offline dataset $\cD$. The following theorem shows that $\mathfrak{A}_n$ isolates the exact cross-piece cost up to a factor of two for any finite union of compact classes (proved in Appendix~\ref{app:proof-piecewise-decomp}).

\begin{theorem}[Exact Piecewise Decomposition]\label{thm:piecewise-decomp}
Let $\cF = \bigcup_{m=1}^M \cF_m \subset [-1, 1]^{\cA}$ be a finite union of $M \ge 1$ nonempty compact classes, let $\mu \in \Delta(\cA)$, and write $R_n^{\mathrm{in}} \coloneqq \max_{m \in [M]} R_n(\cF_m, \mu)$ and $\mathfrak{A}_n \coloneqq \mathfrak{A}_n(\{\cF_m\}_{m=1}^M, \mu)$. Then for every $n \ge 1$,
\begin{align}\label{eq:piecewise-decomp}
    R_n^{\mathrm{in}} \vee \mathfrak{A}_n
    \;\le\; R_n(\cF, \mu)
    \;\le\; R_n^{\mathrm{in}} + \mathfrak{A}_n.
\end{align}
\end{theorem}

Combining Theorem~\ref{thm:piecewise-decomp} with our universal convex characterization (Theorem~\ref{thm:dem-char}) yields the following reduction for unions of convex pieces (proved in Appendix~\ref{app:proof-piecewise-decomp}).

\begin{corollary}[Convex-Piece Reduction]\label{cor:piecewise-convex}
In the setting of Theorem~\ref{thm:piecewise-decomp} with $|\cA| = K \ge 2$, suppose further that every piece $\cF_m$ ($m \in [M]$) is compact and convex. Then there exist universal constants $C_1, C_2 > 0$ such that for every $n \ge 1$ and $N \coloneqq \lceil C_1 \log\log(eK) \rceil\,n$,
\begin{align}\label{eq:piecewise-dem}
\begin{aligned}
    \max_{m \in [M]} \udec_n(\cF_m, \mu) + \mathfrak{A}_n
    &\;\lesssim\; R_n(\cF, \mu), \\
    R_N(\cF, \mu)
    &\;\le\; C_2 \log\log(eK)\max_{m \in [M]} \udec_n(\cF_m, \mu) + \mathfrak{A}_N.
\end{aligned}
\end{align}
\end{corollary}

Corollary~\ref{cor:piecewise-convex} decouples any union of convex classes into within-piece convex learning, governed geometrically by $\max_m \udec_n(\cF_m, \mu)$ with no explicit $\log M$ penalty, and the cross-piece aggregation cost $\mathfrak{A}_n$; importantly, both the $\log\log(eK)$ factor and the sample-size dilation affect only the within-piece term, leaving $\mathfrak{A}_N$ unamplified. Unlike $\udec_n$, however, $\mathfrak{A}_n$ depends on the full observation law rather than solely on $L_2(\mu)$ geometry. The following example applies Theorem~\ref{thm:piecewise-decomp} and Corollary~\ref{cor:piecewise-convex} to a canonical non-convex class where the within-piece term vanishes completely, isolating $\mathfrak{A}_n$ and illustrating both why naive convexification fails and why $\mathfrak{A}_n$ exhibits non-geometric behavior.

\paragraph{Example: Multiple Optimal Arms.}
Let $\cA = [K]$ ($K \ge 2$), $\mu = \unif([K])$, and $1 \le A < K$, and consider the non-convex class of bandits with at least $A$ optimal arms:
\begin{align}\label{eq:mca-class}
    \cF_{K, A} \;\coloneqq\; \Big\{ f \in [0, 1]^K \,:\, \big|\big\{a \in [K] : f(a) = \max_{a' \in [K]} f(a')\big\}\big| \ge A \Big\}.
\end{align}
We decompose $\cF_{K, A} = \bigcup_{|S| = A} \cF_S$ into $M = \binom{K}{A}$ compact convex pieces
\begin{align*}
    \cF_S \;\coloneqq\; \Big\{f \in [0, 1]^K \,:\, f(i) = \max_{j \in [K]} f(j) \text{ for all } i \in S\Big\}.
\end{align*}
Within each piece $\cF_S$, playing any fixed arm $i \in S$ achieves zero suboptimality identically, so $R_n^{\mathrm{in}} = \max_{|S| = A} R_n(\cF_S, \mu) = 0$ and $\max_{|S| = A} \udec_n(\cF_S, \mu) = 0$. Applying Theorem~\ref{thm:piecewise-decomp} therefore reduces the minimax risk exactly to the aggregation complexity alone:
\begin{align*}
    R_n(\cF_{K, A}, \mu) \;=\; \mathfrak{A}_n\big(\{\cF_S\}_{|S| = A}, \mu\big).
\end{align*}
(Note that every compact finite-action class trivially admits the partition $\cF_i = \{f \in \cF : i \in \argmax_{a \in \cA} f(a)\}$ with $R_n^{\mathrm{in}} = 0$ and $\mathfrak{A}_n = R_n$, so such an identity alone does not determine the rate; one must still analyze $\mathfrak{A}_n$ directly.)
In contrast, directly evaluating $\udec_n$ on the non-convex union fails completely: the uniform policy hits an optimal arm with probability at least $A/K$, giving $\Ent(\cF_{\bar{f}, r}, t) \le \Ent(\cF_{K, A}, 0) = \log(K/A)$ for every ball $\cF_{\bar{f}, r}$ and $t > 0$. Consequently, whenever $A > e^{-c_2} K$ (where $c_2$ is the threshold in Definition~\ref{def:dem}), the inner set in~\eqref{eq:dem-def} is empty and $\udec_n(\cF_{K, A}, \mu) = 0$ identically for every $n \ge 1$, even though the true minimax risk $R_n(\cF_{K, A}, \mu)$ remains strictly positive. Moreover, naive convexification is severely loose on this example: as shown in Appendix~\ref{app:proof-mca-sharp}, the convex hull satisfies $R_n(\conv \cF_{K, A}, \mu) \asymp \frac{K - A}{K} \wedge \sqrt{\frac{K\log K}{n}}$, which remains $\Theta(1)$ at $n = K$ and $A = K / 2$ even though the true risk $R_K(\cF_{K, K/2}, \mu)$ vanishes below.

To evaluate $\mathfrak{A}_n(\{\cF_S\}_{|S| = A}, \mu)$ explicitly across every sample size $n \ge 1$, set $D \coloneqq n \wedge K$, $\lambda \coloneqq n/K$, $\ell \coloneqq \log(eD)$, and define the typical maximum per-arm occupancy
\begin{align}\label{eq:mca-occupancy}
    m_{n, K} \;\coloneqq\; 1 \vee \lambda \vee \frac{\ell}{\log(e + \ell / \lambda)}.
\end{align}
The following proposition characterizes $R_n(\cF_{K, A}, \mu) = \mathfrak{A}_n(\{\cF_S\}_{|S| = A}, \mu)$ sharply for all $n \ge 1$ (proved in Appendix~\ref{app:proof-mca-sharp}).

\begin{proposition}[Multiple-Optima Bandits Across All Sample Sizes]\label{thm:mca-sharp}
Under the Gaussian model of Section~\ref{sec:setup} with $\mu = \unif([K])$, for every $K \ge 2$, $1 \le A < K$, and $n \ge 1$,
\begin{align}\label{eq:mca-sharp}
    R_n(\cF_{K, A}, \mu)
    \;=\; \mathfrak{A}_n\big(\{\cF_S\}_{|S| = A}, \mu\big)
    \;\asymp\; \frac{K - A}{K} \;\wedge\; \frac{\log(K/A)}{\sqrt{m_{n, K}\,\log\big(e(n \wedge K)\big)}}.
\end{align}
\end{proposition}

Proposition~\ref{thm:mca-sharp} illustrates two sharp departures from the convex regime:
\begin{itemize}[leftmargin=*]
    \item \emph{Large-sample scaling and linear entropy dependence.} When $n \gtrsim K\log K$ ($m_{n, K} \asymp n/K$),~\eqref{eq:mca-sharp} simplifies to $R_n(\cF_{K, A}, \mu) \asymp \sqrt{\frac{K}{n\log K}}\log\frac{K}{A}$, closing the logarithmic gap in \citet[Theorems~B.1--B.2]{ji2026optimal} under Gaussian noise. Unlike uniform tabular bandits whose risk grows as the square root of the decision entropy $\log K$, $R_n(\cF_{K, A}, \mu)$ scales linearly in $\Ent(\cF_{K, A}, 0) = \log(K/A)$ while remaining strictly positive even when $A > e^{-c_2} K$ forces $\udec_n(\cF_{K, A}, \mu) = 0$.
    \item \emph{Small-sample occupancy effect.} When $n \lesssim K\log K$, $m_{n, K}$ can far exceed the average sample count $n/K$. For example, at $n = K$ (one sample per arm on average) and $A = K/2$, the third term of~\eqref{eq:mca-occupancy} dominates, yielding $m_{K, K} \asymp \frac{\log K}{\log\log K}$ and $R_K(\cF_{K, K/2}, \mu) \asymp \frac{\sqrt{\log\log K}}{\log K} \to 0$: whereas a single-optimum bandit ($A = 1$) incurs $\Theta(1)$ risk at $n = K$, abundant optimal arms allow the learner to focus on the heavily sampled arms that receive $\Omega(m_{K, K})$ observations and still contain an optimal arm with high probability.
\end{itemize}

\section{Sharpening the \texorpdfstring{$\log\log K$}{log log K} Gap: Multiscale Characterizations}\label{sec:multiscale}

We now return to structured convex problems where the residual $O(\log\log(eK))$ factor in Theorem~\ref{thm:dem-char} can be removed entirely, yielding exact $\Theta(1)$-matching minimax rates at the same sample size $n$.

In many structured bandits, choosing an action amounts to making $S$ additive sub-decisions on top of an action-independent reward offset: a single choice among $K$ arms in tabular or finite-action linear bandits ($S = 1$), or a sequence of coarse-to-fine or coordinatewise choices in hierarchical tree or hypercube bandits ($S > 1$). When each sub-decision's reward contribution depends affinely on the model $f$, the estimation error of posterior-mean greedy selection decomposes additively across scales. Within each scale, calibrating every competing group by its own difficulty rank---rather than multiplying the worst-covered group by the full group count---prevents a few rarely logged groups from inflating the bound across all actions.

\begin{definition}[$S$-Scale Affine Decomposition]\label{def:convex-chain}
Let $\cF \subset [-1, 1]^{\cA}$ be a nonempty compact convex class and $S \ge 1$. An \emph{$S$-scale affine decomposition} of $\cF$ consists of an affine offset $\Delta_0 : \cF \to \RR$ and $S$ affine component maps $f \mapsto f_s \in \RR^{\cA}$ ($s \in [S]$) such that
\begin{align}\label{eq:affine-chain}
    f(a) \;=\; \Delta_0(f) + \sum_{s=1}^S f_s(a) \qquad \text{for all } f \in \cF,\; a \in \cA.
\end{align}
Let $\cA^{\mathrm{opt}} \coloneqq \bigcup_{h \in \cF} \argmax_{a \in \cA} h(a)$ be the set of potentially optimal actions across $\cF$, and for each scale $s \in [S]$ let $\cG_s \coloneqq \{f \mapsto f_s(a) : a \in \cA^{\mathrm{opt}}\}$ be the resulting finite set of distinct scale-$s$ functionals. For any affine functional $L : \cF \to \RR$, define its range and statistical slope
\begin{align*}
    B(L) \;\coloneqq\; \frac{1}{2}\sup_{f, g \in \cF} |L(f) - L(g)|,
    \qquad
    \sigma(L) \;\coloneqq\; \frac{1}{\sqrt{n}}\sup_{\substack{f, g \in \cF \\ \norm{f - g}_\mu > 0}} \frac{|L(f) - L(g)|}{\norm{f - g}_\mu}
\end{align*}
(setting $\sigma(L) \coloneqq +\infty$ if $L(f) \ne L(g)$ for some $f, g \in \cF$ with $\norm{f - g}_\mu = 0$, and $\sigma(L) \coloneqq 0$ if $L$ is constant on $\cF$). Define the \emph{rank-calibrated scale-$s$ complexity}
\begin{align}\label{eq:rank-complexity}
    \mathfrak{R}_s(n) \;\coloneqq\; \max_{\emptyset \ne \cI \subseteq \cG_s} \min_{L \in \cI}\Big(B(L) \;\wedge\; \sigma(L)\sqrt{\log(e|\cI|)}\Big).
\end{align}
\end{definition}

Here $B(L)$ measures the reward range of a scale-$s$ component $L \in \cG_s$, while $\sigma(L)$ measures its $n$-sample estimation sensitivity relative to $\norm{\cdot}_\mu$. Restricting $\cG_s$ to $\cA^{\mathrm{opt}}$ drops strictly dominated actions, and actions sharing the same scale-$s$ contribution collapse automatically into a single element of $\cG_s$. Operationally, $\mathfrak{R}_s(n)$ is the largest difficulty level sustained simultaneously by a competing subset $\cI \subseteq \cG_s$: sorting $\cG_s$ by decreasing slope, a single poorly covered component pays only $\sigma_{(1)}\sqrt{\log e}$, whereas $r$ simultaneously hard components pay $\sigma_{(r)}\sqrt{\log(er)}$ (capped by their ranges $B(L)$). The following theorem shows that summing $\mathfrak{R}_s(n)$ across scales upper-bounds the minimax risk at the exact sample size $n$.

\begin{theorem}[Rank-Calibrated Multiscale Upper Bound]\label{thm:rank-multiscale}
Let $\cF \subset [-1, 1]^{\cA}$ be a nonempty compact convex class admitting an $S$-scale affine decomposition. Then for every $\mu \in \Delta(\cA)$ and every $n \ge 1$,
\begin{align}\label{eq:rank-multiscale-ub}
    R_n(\cF, \mu) \;\lesssim\; \sum_{s=1}^S \mathfrak{R}_s(n).
\end{align}
\end{theorem}

\paragraph{Example: Arbitrary Non-Uniform Tabular Bandits.}
Taking $S = 1$ with $\Delta_0 \equiv 0$ and $f_1(a) = f(a)$ in Theorem~\ref{thm:rank-multiscale} immediately recovers the exact minimax rate of $K$-armed tabular bandits under an arbitrary behavior policy $\mu \in \Delta([K])$ (proved in Appendix~\ref{app:ex-tabular}).

\begin{corollary}[Exact Minimax Rate for Arbitrary Non-Uniform Tabular Bandits]\label{thm:tabular-general}
Let $\cA = [K]$ with $K \ge 2$, $\cF = [0, 1]^K$, and let $\mu \in \Delta([K])$ be any behavior policy with sorted arm probabilities $\mu_{(1)} \le \mu_{(2)} \le \dots \le \mu_{(K)}$. Then for every $n \ge 1$,
\begin{align}\label{eq:tabular-general}
    R_n\big([0, 1]^K, \mu\big) \;\asymp\; 1 \;\wedge\; \max_{1 \le j \le K} \sqrt{\frac{\log(j + 1)}{n\mu_{(j)}}},
\end{align}
where $1/\mu_{(j)} \coloneqq +\infty$ whenever $\mu_{(j)} = 0$.
\end{corollary}

As shown in Proposition~\ref{prop:ex-tabular} (Appendix~\ref{app:ex-tabular}), the decision-entropy modulus itself evaluates to $\udec_n([0, 1]^K, \mu) \asymp 1 \wedge \max_{1 \le j \le K} \sqrt{\frac{\log(j + 1)}{n\mu_{(j)}}}$, so Theorem~\ref{thm:dem-char} already captures~\eqref{eq:tabular-general} up to $\log\log(eK)$ factors. Applying the rank-calibrated multiscale bound (Theorem~\ref{thm:rank-multiscale}) strictly sharpens this to an exact $\Theta(1)$-matching upper bound at the same sample size $n$, eliminating the residual $\log\log(eK)$ gap completely for every $\mu \in \Delta([K])$. (In the fixed-design setting, \citealp[Theorems~1--2]{xiao2021optimality} previously obtained the sorted-count lower bound $\max_j \sqrt{(1 \vee \log j) / n_{(j)}}$ and a minimum-count upper bound; Corollary~\ref{thm:tabular-general} establishes matching upper and lower bounds under i.i.d.\ logging with saturation and zero-probability arms.) Appendix~\ref{app:applications} works out a further $S > 1$ application of Theorem~\ref{thm:rank-multiscale} for isotropic hypercube linear bandits (Proposition~\ref{prop:ex-hypercube-box}), and evaluates $\offdec_{1/\sqrt{n}}$, $\udec_n$, and $R_n$ across spherical linear, quadratic concave, and sparse linear families (summarized in Table~\ref{tab:examples-summary}, Propositions~\ref{prop:ex-linear-sphere}, \ref{prop:ex-quadratic}, and~\ref{prop:ex-sparse-linear}).

\section{Conclusion}\label{sec:conclusion}

We have developed a local decision-theoretic characterization of the minimax statistical complexity of offline bandit learning under a fixed behavior policy $\mu$. Starting from the single-radius offline DEC (Theorems~\ref{thm:dec-char} and~\ref{thm:dec-sep}), we introduced the decision-entropy modulus $\udec_n(\cF, \mu)$ and proved that it characterizes every compact convex offline bandit up to $\log\log(eK)$ factors while extending directly to compact metric action spaces and providing a universal non-convex lower bound (Theorem~\ref{thm:dem-char} and Remark~\ref{rem:infinite-actions}); we further established an exact piecewise decomposition for non-convex unions (Theorem~\ref{thm:piecewise-decomp}, Corollary~\ref{cor:piecewise-convex}, and Proposition~\ref{thm:mca-sharp}) and a rank-calibrated multiscale bound that removes the residual $\log\log(eK)$ gap at the exact sample size $n$ for classes admitting sharp affine decompositions (Theorem~\ref{thm:rank-multiscale} and Corollary~\ref{thm:tabular-general}). Two concrete open problems stand out: whether a purely geometric multiscale functional can remove the residual $\log\log(eK)$ gap (and the sample-size dilation) across all compact convex classes, and whether the cross-piece posterior aggregation complexity $\mathfrak{A}_n$ admits a purely geometric characterization for a prescribed decomposition under Gaussian noise.

\section*{AI Usage Statement}

The research motivation and problem formulation of this work were proposed by the authors. An initial draft of the theoretical framework and derivations was developed through discussions with Gemini Argon, while several sharpening ideas and technical refinements originated from interactions with GPT Astra~6.3. The writing, organization, and polishing of the manuscript were primarily assisted by Gemini Neon. All mathematical statements, proofs, and claims have been carefully checked and verified by the authors, who take full responsibility for the contents of this paper.

\newpage
\appendix

\startcontents[appendix]
\printcontents[appendix]{l}{1}{\section*{Contents of the Appendix}\setcounter{tocdepth}{2}}
\newpage

\section{Proofs for Single-Radius Offline DEC (Section~\ref{sec:dec-barrier})}\label{app:dec-proofs}
\subsection{Proof of Theorem~\ref{thm:dec-char}}\label{app:proof-dec-char}

\begin{proof}[Proof of Theorem~\ref{thm:dec-char}]
We first establish the lower bound in~\eqref{eq:dec-sandwich}. Set 
\begin{align*}
r_0 \coloneqq \sqrt{\log(3/2)/(12n)}, \ \delta_0 \coloneqq \offdec_{r_0}(\cF, \mu).
\end{align*}
Assuming $\delta_0 > 0$ (the case $\delta_0 = 0$ is handled below), fix any $t \in (0, \frac{3}{8}\delta_0)$. By definition of $\offdec_{r_0}(\cF, \mu)$, there exists $\bar{f} \in \cF$ such that $\offdec_{r_0}(\bar{f}; \cF, \mu) > \frac{8}{3}\,t$. 

Because $\cF$ is compact and convex, the local ball $\cF_{\bar{f}, r_0}$ is also compact and convex. To translate this lower bound on expected suboptimality into a lower bound on the local decision entropy of $\cF_{\bar{f}, r_0}$, we use the following conversion on convex sets (proved in Appendix~\ref{app:dec-lemmas}).

\begin{lemma}[Quantile-to-Expectation Conversion on Convex Sets]\label{lem:convex-quantile-exp}
Let $\cA$ be finite and let $\cS \subset [-1, 1]^{\cA}$ be nonempty, compact, and convex. Recall that $G_f(t) \coloneqq \{a \in \cA : \subopt(a; f) \le t\}$ denotes the $t$-optimal action set of $f$. If there exist $p \in \Delta(\cA)$ and $t \ge 0$ such that $p(G_f(t)) \ge \frac{2}{3}$ for all $f \in \cS$, then $\inf_{\pi \in \Delta(\cA)} \sup_{f \in \cS} \subopt(\pi; f) \le \frac{8}{3}\,t$.
\end{lemma}

Because $\inf_{\pi \in \Delta(\cA)} \sup_{f \in \cF_{\bar{f}, r_0}} \subopt(\pi; f) = \offdec_{r_0}(\bar{f}; \cF, \mu) > \frac{8}{3}\,t$, the contrapositive of Lemma~\ref{lem:convex-quantile-exp} applied to $\cS = \cF_{\bar{f}, r_0}$ implies that for every $p \in \Delta(\cA)$ there exists $f \in \cF_{\bar{f}, r_0}$ with $p(G_f(t)) < \frac{2}{3}$, i.e., $\sup_{f \in \cF_{\bar{f}, r_0}} 1 / p(G_f(t)) > \frac{3}{2}$. Taking the infimum over $p \in \Delta(\cA)$ and the logarithm (Definition~\ref{def:decision-entropy}), and recalling $r_0 = \sqrt{\log(3/2)/(12n)}$, yields
\begin{align*}
    \Ent(\cF_{\bar{f}, r_0}, t)
    \;=\; \log \inf_{p \in \Delta(\cA)} \sup_{f \in \cF_{\bar{f}, r_0}} \frac{1}{p\big(G_f(t)\big)}
    \;\ge\; \log\frac{3}{2}
    \;=\; 12 n r_0^2.
\end{align*}
Next, the following local Fano bound turns a local decision-entropy lower bound into a minimax risk lower bound (proved in Appendix~\ref{app:dec-lemmas}).

\begin{lemma}[Local Fano Lower Bound on a Ball]\label{lem:fano-dem-lb}
Let $\cF \subset [-1, 1]^{\cA}$ be nonempty and compact, $\mu \in \Delta(\cA)$, and $n \ge 1$. For any $\bar{f} \in \cF$, $r \ge 0$, and $t > 0$ satisfying $\Ent(\cF_{\bar{f}, r}, t) \ge 12 n r^2 \vee \log\frac{3}{2}$, the minimax risk obeys $R_n(\cF, \mu) \ge \frac{1}{6}\,t$.
\end{lemma}

Applying Lemma~\ref{lem:fano-dem-lb} to $\cF_{\bar{f}, r_0}$ gives $R_n(\cF, \mu) \ge \frac{1}{6}\,t$; letting $t \uparrow \frac{3}{8}\delta_0$ yields $R_n(\cF, \mu) \ge \frac{1}{16}\,\offdec_{r_0}(\cF, \mu)$ (which also holds trivially when $\delta_0 = 0$). To relate $\offdec_{1/\sqrt{n}}(\cF, \mu)$ back to $\offdec_{r_0}(\cF, \mu)$---and likewise to control out-of-ball suboptimality in the upper bound---we use the following quadratic extension property of the offline DEC on convex classes (proved in Appendix~\ref{app:dec-lemmas}).

\begin{lemma}[Quadratic Extension of the Offline DEC]\label{lem:quad-ext}
Let $\cF \subset [-1, 1]^{\cA}$ be nonempty, compact, and convex, and let $\mu \in \Delta(\cA)$. For any $g \in \cF$ and $r > 0$, let $\pi_g \in \Delta(\cA)$ satisfy $\sup_{h \in \cF_{g, r}} \subopt(\pi_g; h) \le \offdec_r(\cF, \mu)$. Then
\begin{align}\label{eq:quad-ext}
    \subopt(\pi_g; h) \;\le\; \Big(1 + \frac{\norm{h - g}_\mu}{r}\Big)^2 \offdec_r(\cF, \mu) \qquad \text{for all } h \in \cF.
\end{align}
In particular, $\offdec_R(\cF, \mu) \le (1 + R/r)^2\,\offdec_r(\cF, \mu)$ for all $R, r > 0$.
\end{lemma}

Applying Lemma~\ref{lem:quad-ext} from $r_0$ to $1/\sqrt{n}$ gives
\begin{align*}
    \offdec_{1/\sqrt{n}}(\cF, \mu)
    \;\le\; \Big(1 + \sqrt{12 / \log(3/2)}\Big)^2 \offdec_{r_0}(\cF, \mu)
    \;\le\; 16\Big(1 + \sqrt{12 / \log(3/2)}\Big)^2 R_n(\cF, \mu),
\end{align*}
which establishes the lower bound in~\eqref{eq:dec-sandwich}.

We now prove the upper bound in~\eqref{eq:dec-sandwich}. Our strategy is to reduce the minimax risk to the worst-case Bayes risk over finite-support priors via Sion's minimax theorem, and then bound the Bayes risk by combining the quadratic extension property (Lemma~\ref{lem:quad-ext}) with a posterior-mean information argument.

Fix any radius $r > 0$ and discretization tolerance $\delta \in (0, r)$. By Definition~\ref{def:off-dec}, every reference reward model $g \in \cF$ admits a local minimax policy $\pi_g \in \Delta(\cA)$ achieving $\sup_{h \in \cF_{g, r}} \subopt(\pi_g; h) \le \offdec_r(\cF, \mu)$. To apply such a policy measurably to a data-dependent posterior mean $g \in \cF$, we first construct a Borel-measurable selector $g \mapsto \tilde{\pi}_g$ on $\cF$. Because $\cF$ is compact, it admits a finite $\delta$-net $\{\tilde{g}_1, \dots, \tilde{g}_M\} \subset \cF$ with respect to $\norm{\cdot}_\mu$. Let $\phi : \cF \to \{\tilde{g}_1, \dots, \tilde{g}_M\}$ map each $g \in \cF$ to the first index $m \in [M]$ minimizing $\norm{g - \tilde{g}_m}_\mu$, so that $\phi$ is Borel measurable and satisfies $\norm{\phi(g) - g}_\mu \le \delta$ for all $g \in \cF$. For each net point $\tilde{g}_m$, choose a minimax policy $\pi_{\tilde{g}_m} \in \Delta(\cA)$ achieving
\begin{align*}
    \sup_{h \in \cF_{\tilde{g}_m, r}} \subopt(\pi_{\tilde{g}_m}; h) \;\le\; \offdec_r(\cF, \mu),
\end{align*}
and define $\tilde{\pi}_g \coloneqq \pi_{\phi(g)}$. Then $g \mapsto \tilde{\pi}_g$ takes only finitely many values and is therefore Borel measurable. Applying Lemma~\ref{lem:quad-ext} at center $\phi(g)$ together with the triangle inequality gives
\begin{align}\label{eq:net-quad-ext}
    \subopt(\tilde{\pi}_g; h)
    \;\le\; \Big(1 + \frac{\norm{h - \phi(g)}_\mu}{r}\Big)^2 \offdec_r(\cF, \mu)
    \;\le\; \Big(1 + \frac{\delta + \norm{h - g}_\mu}{r}\Big)^2 \offdec_r(\cF, \mu)
\end{align}
for all $g, h \in \cF$.

Now fix an arbitrary finite-support prior $\nu_0 \in \Delta_{\mathrm{fin}}(\cF)$, and consider the Bayesian experiment
\begin{align*}
    f \sim \nu_0,
    \qquad
    U \coloneqq a^\star(f) \in \argmax_{a \in \cA} f(a),
    \qquad
    Z_{1:n} \given f \sim P_f^{\otimes n},
\end{align*}
where $a^\star(f)$ breaks ties deterministically so that $U$ is a function of $f$ alone; in particular, $U \perp Z_{1:n} \given f$. For each step $t \in \{0, \dots, n - 1\}$, write $\EE_t[\cdot] \coloneqq \EE[\cdot \given Z_{1:t}]$ and define the posterior mean reward functions
\begin{align*}
    g_t \;\coloneqq\; \EE_t[f] \;\in\; \cF,
    \qquad
    h_{t, u} \;\coloneqq\; \EE_t[f \given U = u] \;\in\; \cF,
\end{align*}
both of which belong to $\cF$ because $\cF$ is convex and $\nu_0$ has finite support. Playing the $Z_{1:t}$-measurable policy $\tilde{\pi}_{g_t}$ at step $t$ incurs conditional expected suboptimality
\begin{align*}
    \EE_t\big[\subopt(\tilde{\pi}_{g_t}; f)\big]
    &\estep{a} \EE_t\big[f(U) - \dotp{\tilde{\pi}_{g_t}}{f}\big] \\
    &\estep{b} \EE_t\big[h_{t, U}(U) - \dotp{\tilde{\pi}_{g_t}}{h_{t, U}}\big] \\
    &\lstep{c} \EE_t\big[\subopt(\tilde{\pi}_{g_t}; h_{t, U})\big] \\
    &\lstep{d} \offdec_r(\cF, \mu)\,\EE_t\bigg[\Big(1 + \frac{\delta + \norm{h_{t, U} - g_t}_\mu}{r}\Big)^2\bigg],
\end{align*}
where (a) uses $f(U) = f^\star$, (b) applies the tower property by conditioning on $(Z_{1:t}, U)$ (using that $\tilde{\pi}_{g_t}$ is $Z_{1:t}$-measurable), (c) uses $h_{t, U}(U) \le \max_{a \in \cA} h_{t, U}(a)$, and (d) applies~\eqref{eq:net-quad-ext}.

To bound the average squared posterior dispersion $\EE\norm{h_{t, U} - g_t}_\mu^2$ in terms of the mutual information between $U$ and the data $Z_{1:n}$, we use the following mixture information bound (proved in Appendix~\ref{app:dec-lemmas}).

\begin{lemma}[Mixture Information Bound under $1$-Sub-Gaussian Noise]\label{lem:mixture-kl}
Suppose $X \sim \mu$ and $Y = f(X) + \varepsilon$, where conditioned on $(f, X)$ the noise $\varepsilon$ is zero-mean and $1$-sub-Gaussian, and $\{P_f\}_{f \in \cF}$ is dominated by $\mu \otimes \nu_Y$ for a $\sigma$-finite measure $\nu_Y$ on $\RR$. Then for any two distributions $\nu_1, \nu_0 \in \Delta(\cF)$ with mean functions $\bar{f}_1 = \EE_{\nu_1}[f]$, $\bar{f}_0 = \EE_{\nu_0}[f]$ and mixture observation laws $\bar{P}_1 = \EE_{f \sim \nu_1}[P_f]$, $\bar{P}_0 = \EE_{f \sim \nu_0}[P_f]$,
\begin{align}\label{eq:mixture-kl-lb}
    \frac{1}{4}\norm{\bar{f}_1 - \bar{f}_0}_\mu^2 \;\le\; \kl{\bar{P}_1}{\bar{P}_0}.
\end{align}
\end{lemma}

Because $Z_{t+1} \perp (Z_{1:t}, U) \given f$, the conditional law of the next observation $Z_{t+1}$ given $Z_{1:t}$ is the mixture $\bar{P}_t \coloneqq \EE[P_f \given Z_{1:t}]$ (whose mean reward function is $g_t$), while its conditional law given $(Z_{1:t}, U)$ is the mixture $\bar{P}_{t, U} \coloneqq \EE[P_f \given Z_{1:t}, U]$ (whose mean reward function is $h_{t, U}$). By definition of conditional mutual information, $\EE[\kl{\bar{P}_{t, U}}{\bar{P}_t}] = I(U; Z_{t+1} \given Z_{1:t})$. Applying Lemma~\ref{lem:mixture-kl} to $(\bar{P}_{t, U}, \bar{P}_t)$ and averaging over $t = 0, \dots, n - 1$ gives
\begin{align*}
    \frac{1}{n}\sum_{t=0}^{n-1} \EE\norm{h_{t, U} - g_t}_\mu^2
    &\lstep{a} \frac{4}{n}\sum_{t=0}^{n-1} I(U; Z_{t+1} \given Z_{1:t}) \\
    &\estep{b} \frac{4}{n}\,I(U; Z_{1:n}) \\
    &\lstep{c} \frac{4}{n}\,H(U)
    \;\le\; \frac{4\log K}{n},
\end{align*}
where (a) applies~\eqref{eq:mixture-kl-lb}, (b) uses the chain rule for mutual information, and (c) uses $I(U; Z_{1:n}) \le H(U) \le \log K$ since $U \in \cA$ takes at most $K$ values.

Now define the randomized offline policy
\begin{align*}
    \hat{\pi}(\cD) \;\coloneqq\; \frac{1}{n}\sum_{t=0}^{n-1} \tilde{\pi}_{g_t(Z_{1:t})} \;\in\; \Delta(\cA).
\end{align*}
Averaging our per-step suboptimality bound over $t = 0, \dots, n - 1$ yields
\begin{align*}
    \EE\big[\subopt(\hat{\pi}(\cD); f)\big]
    &\;=\; \frac{1}{n}\sum_{t=0}^{n-1} \EE\big[\subopt(\tilde{\pi}_{g_t}; f)\big] \\
    &\;\le\; \offdec_r(\cF, \mu)\,\frac{1}{n}\sum_{t=0}^{n-1} \EE\bigg[\Big(1 + \frac{\delta}{r} + \frac{\norm{h_{t, U} - g_t}_\mu}{r}\Big)^2\bigg] \\
    &\;\le\; \offdec_r(\cF, \mu)\,\Big(1 + \frac{\delta}{r} + \frac{2}{r}\sqrt{\frac{\log K}{n}}\Big)^2,
\end{align*}
where the last inequality expands $(a + b)^2 = a^2 + 2ab + b^2$ with $a = 1 + \delta/r$ and $b = \norm{h_{t, U} - g_t}_\mu / r$, applies Cauchy--Schwarz to the cross term ($\frac{1}{n}\sum_t \EE[b] \le (\frac{1}{n}\sum_t \EE[b^2])^{1/2}$), and substitutes $\frac{1}{n}\sum_{t=0}^{n-1} \EE\norm{h_{t, U} - g_t}_\mu^2 \le \frac{4\log K}{n}$.

Finally, we convert this uniform Bayes risk bound into a minimax risk bound via Sion's minimax theorem. Identify randomized offline algorithms with behavioral decision rules in
\begin{align*}
    \Pi_n \;\coloneqq\; L^\infty\big(\cZ^n,\, (\mu \otimes \nu_Y)^{\otimes n};\, \Delta(\cA)\big),
\end{align*}
viewed as a closed convex subset of the dual space $L^\infty(\cZ^n, (\mu \otimes \nu_Y)^{\otimes n}; \RR^{\cA}) = L^1(\cZ^n, (\mu \otimes \nu_Y)^{\otimes n}; \RR^{\cA})^*$. By the Banach--Alaoglu theorem, $\Pi_n$ is weak-$^*$ compact and convex. Moreover, since $P_f^{\otimes n} \ll (\mu \otimes \nu_Y)^{\otimes n}$ for every $f \in \cF$, the expected risk functional $(\hat{\pi}, \nu_0) \mapsto \int_{\cF} \EE_{\cD \sim P_f^{\otimes n}}[\subopt(\hat{\pi}(\cD); f)]\,\ud\nu_0(f)$ is bilinear on $\Pi_n \times \Delta_{\mathrm{fin}}(\cF)$ and weak-$^*$ continuous in $\hat{\pi}$ for each $\nu_0 \in \Delta_{\mathrm{fin}}(\cF)$. Applying Sion's minimax theorem (Lemma~\ref{lem:sion}) therefore gives
\begin{align*}
    R_n(\cF, \mu)
    &\;=\; \inf_{\hat{\pi} \in \Pi_n} \sup_{\nu_0 \in \Delta_{\mathrm{fin}}(\cF)} \int_{\cF} \EE_{\cD \sim P_f^{\otimes n}}\big[\subopt(\hat{\pi}(\cD); f)\big]\,\ud\nu_0(f) \\
    &\;=\; \sup_{\nu_0 \in \Delta_{\mathrm{fin}}(\cF)} \inf_{\hat{\pi} \in \Pi_n} \int_{\cF} \EE_{\cD \sim P_f^{\otimes n}}\big[\subopt(\hat{\pi}(\cD); f)\big]\,\ud\nu_0(f) \\
    &\;\le\; \Big(1 + \frac{\delta}{r} + \frac{2}{r}\sqrt{\frac{\log K}{n}}\Big)^2 \offdec_r(\cF, \mu).
\end{align*}
Letting $\delta \downarrow 0$ and taking the infimum over $r > 0$ yields
\begin{align*}
    R_n(\cF, \mu) \;\le\; \inf_{r > 0}\,\Big(1 + \frac{2}{r}\sqrt{\frac{\log K}{n}}\Big)^2 \offdec_r(\cF, \mu).
\end{align*}
Setting $r = 1/\sqrt{n}$ gives
\begin{align*}
    R_n(\cF, \mu) \;\le\; \big(1 + 2\sqrt{\log K}\big)^2\,\offdec_{1/\sqrt{n}}(\cF, \mu) \;\lesssim\; \log(eK)\,\offdec_{1/\sqrt{n}}(\cF, \mu),
\end{align*}
completing the proof.
\end{proof}

\subsection{Proof of Theorem~\ref{thm:dec-sep}}\label{app:proof-dec-sep}

\begin{proof}[Proof of Theorem~\ref{thm:dec-sep}]
We construct two nonempty compact convex classes on a $K$-action space: an unobserved two-arm class $(\cF_1, \mu_1)$ witnessing $\inf = \Theta(1)$ and a $d$-dimensional star-shaped quadratic grid $(\cF_2, \mu_2)$ witnessing $\sup = \Theta(\log K)$. Fix any integer $K \ge 64$ and sample size $n \ge K\log K$. Set $m \coloneqq \lceil\sqrt{\log K}\rceil \ge 3$ and $d \coloneqq \lfloor (K - 1) / m \rfloor \ge 21$, so that $\log d \asymp \log K$, $1 + d m \le K$, and $d\log d \le 4 n$.

For the infimum in~\eqref{eq:dec-sep-r0}, consider the unobserved two-arm class $(\cF_1, \mu_1)$ on $\cA = [K]$, where $\mu_1$ puts mass $1$ on arm $1$ (and mass $0$ on arms $2, \dots, K$) and
\begin{align*}
    \cF_1 \;\coloneqq\; \big\{ f_\theta \in [-1, 1]^K \,:\, f_\theta(1) = 0,\; f_\theta(2) = \theta,\; f_\theta(a) = -1\ \forall a \ge 3,\; \theta \in [-1, 1] \big\}.
\end{align*}
Clearly $\cF_1$ is compact and convex. Because $\mu_1$ puts zero mass on arm $2$, we have $\norm{f_\theta - f_{\theta'}}_{\mu_1} = 0$ for all $\theta, \theta' \in [-1, 1]$, so $P_{f_\theta}^{\otimes n}$ is independent of $\theta$ and $(\cF_1)_{f_{\bar{\theta}}, r} = \cF_1$ for every $r > 0$. Every policy $\pi \in \Delta([K])$ incurs $\max\{\subopt(\pi; f_1), \subopt(\pi; f_{-1})\} = \max\{1 - \pi(2) + \sum_{a \ge 3} \pi(a),\, \pi(2) + \sum_{a \ge 3} \pi(a)\} \ge \frac{1}{2}$, attained by $\pi = \frac{1}{2}\delta_1 + \frac{1}{2}\delta_2$. Hence $R_n(\cF_1, \mu_1) = \offdec_{1/\sqrt{n}}(\cF_1, \mu_1) = \frac{1}{2}$, so $(\cF_1, \mu_1) \in \mathfrak{C}_K(1/\sqrt{n})$ achieves ratio $1$. Combined with the lower bound of Theorem~\ref{thm:dec-char}, this yields
\begin{align*}
    \inf_{(\cF,\mu) \in \mathfrak{C}_K(1/\sqrt{n})} \frac{R_n(\cF,\mu)}{\offdec_{1/\sqrt{n}}(\cF,\mu)} \;=\; \Theta(1).
\end{align*}

For the supremum in~\eqref{eq:dec-sep-r0}, we construct the $d$-dimensional star-shaped quadratic grid $(\cF_2, \mu_2)$. Define the compact convex parameter set $\Theta \coloneqq \{\btheta \in \RR_+^d : \norm{\btheta}_1 \le 1\}$ and the action set
\begin{align*}
    \cA_{\mathrm{grid}} \;\coloneqq\; \{\zero\} \cup \Big\{\frac{j}{m}\,\eb_i \,:\, i \in [d],\; j \in [m]\Big\},
\end{align*}
which has cardinality $1 + d m \le K$; pad $\cA_{\mathrm{grid}}$ with $K - (1 + d m)$ dummy actions $\cA_{\mathrm{pad}}$ to form a $K$-action space $\cA_2 \coloneqq \cA_{\mathrm{grid}} \cup \cA_{\mathrm{pad}}$. For each $\btheta \in \Theta$, define
\begin{align*}
    f_{\btheta}(\xb) \;\coloneqq\; \dotp{\btheta - \tfrac{1}{2}\mathbf{1}}{\xb} - \frac{1}{4}\norm{\xb}_2^2 \quad (\xb \in \cA_{\mathrm{grid}}),
    \qquad
    f_{\btheta}(a) \;\coloneqq\; -1 \quad (a \in \cA_{\mathrm{pad}}),
\end{align*}
and set $\cF_2 \coloneqq \{f_{\btheta} : \btheta \in \Theta\}$. Because $f_{\btheta}$ is affine in $\btheta$ and takes values in $[-1, \frac{1}{4}] \subset [-1, 1]$, $\cF_2$ is compact and convex. Set $p_0 \coloneqq \frac{d\log d}{n} \in (0, 1]$ (since $d\log d \le K\log K \le n$) and define $\mu_2$ by $\mu_2(\eb_i) = p_0 / d$ for $i \in [d]$, $\mu_2(\zero) = 1 - p_0$, and $\mu_2(a) = 0$ elsewhere. Because $f_{\btheta}(\zero) = 0$ for all $\btheta \in \Theta$ and $f_{\btheta}(\eb_i) - f_{\btheta'}(\eb_i) = \theta_i - \theta'_i$, we have $\norm{f_{\btheta} - f_{\btheta'}}_{\mu_2} = \sqrt{p_0 / d}\,\norm{\btheta - \btheta'}_2 = \sqrt{(\log d)/n}\,\norm{\btheta - \btheta'}_2$.

We first lower-bound $R_n(\cF_2, \mu_2)$. Consider the $d$ basis parameters $\btheta^{(i)} = \eb_i \in \Theta$ ($i \in [d]$). Under $f_{\eb_i}$, the action $\eb_i$ attains reward $f_{\eb_i}(\eb_i) = \frac{1}{4}$, whereas every action $\frac{j}{m}\eb_{i'}$ on another coordinate $i' \ne i$, as well as $\zero$ and every $a \in \cA_{\mathrm{pad}}$, has reward at most $0$. Thus for $t = \frac{1}{8}$, the $t$-good sets $G_{f_{\eb_i}}(t)$ are pairwise disjoint subsets of $\{\frac{j}{m}\eb_i : j \in [m]\}$, while
\begin{align*}
    \kl{P_{f_{\eb_i}}^{\otimes n}}{P_{f_{\zero}}^{\otimes n}}
    \;=\; \frac{n}{2}\norm{f_{\eb_i} - f_{\zero}}_{\mu_2}^2
    \;=\; \frac{n p_0}{2 d}
    \;=\; \frac{1}{2}\log d.
\end{align*}
Applying Fano's inequality (Lemma~\ref{lem:fano-std}) with reference $P_{f_{\zero}}^{\otimes n}$ and $d \ge 21$ yields
\begin{align}\label{eq:f2-risk}
    R_n(\cF_2, \mu_2) \;\ge\; \frac{1}{8}\bigg(1 - \frac{\frac{1}{2}\log d + \log 2}{\log d}\bigg) \;\ge\; \frac{1}{8}\Big(\frac{1}{2} - \frac{\log 2}{\log 21}\Big) \;>\; \frac{1}{32},
\end{align}
while $R_n(\cF_2, \mu_2) \le 2$, so $R_n(\cF_2, \mu_2) \asymp 1$.

We next upper-bound $\offdec_{1/\sqrt{n}}(\cF_2, \mu_2)$ and, simultaneously, $\udec_n(\cF_2, \mu_2)$. Fix any $\bar{\btheta} \in \Theta$ and any $\btheta \in \Theta$ with $\norm{\btheta - \bar{\btheta}}_2 \le \rho$. Over the continuous star-shaped domain $\cA_{\mathrm{cont}} \coloneqq \bigcup_{i=1}^d [0, 1]\eb_i$, the unique maximizer of $f_{\btheta}$ is $\xb^\star(\btheta) \coloneqq 2(\btheta - \frac{1}{2}\mathbf{1})_+$ with value $V_{\mathrm{cont}}(\btheta) \coloneqq \sum_{i=1}^d (\theta_i - \frac{1}{2})_+^2$ (since $\norm{\btheta}_1 \le 1$, at most one coordinate exceeds $\frac{1}{2}$). Let $\bar{\xb} \in \cA_{\mathrm{grid}}$ be the nearest grid point to $\xb^\star(\bar{\btheta})$ along its active coordinate (or $\bar{\xb} = \zero$ if $\xb^\star(\bar{\btheta}) = \zero$), so that $\norm{\bar{\xb} - \xb^\star(\bar{\btheta})}_2 \le \frac{1}{2m}$ and $f_{\bar{\btheta}}(\xb^\star(\bar{\btheta})) - f_{\bar{\btheta}}(\bar{\xb}) = \frac{1}{4}\norm{\bar{\xb} - \xb^\star(\bar{\btheta})}_2^2 \le \frac{1}{16 m^2}$. Decomposing the suboptimality of $\bar{\xb}$ under $f_{\btheta}$ gives
\begin{align*}
    \subopt(\bar{\xb}; f_{\btheta})
    &\lstep{a} V_{\mathrm{cont}}(\btheta) - f_{\btheta}(\bar{\xb}) \\
    &\estep{b} \big(V_{\mathrm{cont}}(\btheta) - f_{\btheta}(\xb^\star(\bar{\btheta}))\big) + \big(f_{\bar{\btheta}}(\xb^\star(\bar{\btheta})) - f_{\bar{\btheta}}(\bar{\xb})\big) + \dotp{\btheta - \bar{\btheta}}{\xb^\star(\bar{\btheta}) - \bar{\xb}} \\
    &\lstep{c} \big(V_{\mathrm{cont}}(\btheta) - f_{\btheta}(\xb^\star(\bar{\btheta}))\big) + \frac{1}{16 m^2} + \frac{\norm{\btheta - \bar{\btheta}}_2}{2m},
\end{align*}
where (a) uses $\max_{\xb \in \cA_2} f_{\btheta}(\xb) \le V_{\mathrm{cont}}(\btheta)$, (b) adds and subtracts $f_{\btheta}(\xb^\star(\bar{\btheta}))$ and uses $f_{\btheta}(\xb) - f_{\bar{\btheta}}(\xb) = \dotp{\btheta - \bar{\btheta}}{\xb}$ on $\cA_{\mathrm{grid}}$, and (c) applies Cauchy--Schwarz. For the first term, we consider two cases:
\begin{itemize}[leftmargin=*]
    \item If $\xb^\star(\bar{\btheta}) = \zero$, then $\bar{\theta}_j \le \frac{1}{2}$ for every $j \in [d]$, so $V_{\mathrm{cont}}(\btheta) - f_{\btheta}(\zero) = \sum_{j=1}^d (\theta_j - \frac{1}{2})_+^2 \le \norm{\btheta - \bar{\btheta}}_2^2$. If $\xb^\star(\btheta)$ and $\xb^\star(\bar{\btheta})$ are both nonzero on the same coordinate $i$, completing the square gives $V_{\mathrm{cont}}(\btheta) - f_{\btheta}(\xb^\star(\bar{\btheta})) = \frac{1}{4}\norm{\xb^\star(\btheta) - \xb^\star(\bar{\btheta})}_2^2 = (\theta_i - \bar{\theta}_i)^2 \le \norm{\btheta - \bar{\btheta}}_2^2$.
    \item Otherwise, $\xb^\star(\bar{\btheta})$ is nonzero on some coordinate $k$ (so $\bar{\theta}_k > \frac{1}{2}$) and either $\xb^\star(\btheta) = \zero$ or $\xb^\star(\btheta)$ is nonzero on a different coordinate $i \ne k$. In both subcases, $\norm{\btheta}_1 \le 1$ and $\norm{\bar{\btheta}}_1 \le 1$ imply $\theta_k \le \frac{1}{2}$ and $\bar{\theta}_j \le \frac{1}{2}$ for all $j \ne k$, whence $V_{\mathrm{cont}}(\btheta) = \sum_{j \ne k}(\theta_j - \frac{1}{2})_+^2 \le \sum_{j \ne k}(\theta_j - \bar{\theta}_j)^2$ and $-f_{\btheta}(\xb^\star(\bar{\btheta})) = 2(\frac{1}{2} - \theta_k)(\bar{\theta}_k - \frac{1}{2}) + (\bar{\theta}_k - \frac{1}{2})^2 \le 3(\bar{\theta}_k - \theta_k)^2$.
\end{itemize}
Thus, for every $\btheta \in \Theta$ with $\norm{\btheta - \bar{\btheta}}_2 \le \rho$,
\begin{align}\label{eq:f2-quad-regret}
    \subopt(\bar{\xb}; f_{\btheta}) \;\le\; 3\rho^2 + \frac{\rho}{2m} + \frac{1}{16 m^2}.
\end{align}
At radius $r = 1/\sqrt{n}$, we have $\rho = 1/\sqrt{\log d}$ and $m = \lceil\sqrt{\log K}\rceil \asymp \sqrt{\log d}$, so~\eqref{eq:f2-quad-regret} yields $\offdec_{1/\sqrt{n}}(\cF_2, \mu_2) \lesssim 1 / \log K$. At $\bar{\btheta} = (\frac{1}{2} + \frac{1}{4m})\eb_1 \in \Theta$, the actions $\zero$ and $\frac{1}{m}\eb_1$ tie with reward $0$; perturbing $\bar{\btheta}$ by $\pm\delta_0\eb_1$ with $\delta_0 \coloneqq \frac{1}{4m} \wedge \frac{1}{\sqrt{\log d}} > 0$ gives $\offdec_{1/\sqrt{n}}(\cF_2, \mu_2) \ge \delta_0 / (2m) > 0$, whence $(\cF_2, \mu_2) \in \mathfrak{C}_K(1/\sqrt{n})$. Combining with~\eqref{eq:f2-risk} and Theorem~\ref{thm:dec-char} proves~\eqref{eq:dec-sep-r0}.

\paragraph{Same-sample-size separation for $\udec_n$.}
We now show that on the same instance $(\cF_2, \mu_2)$, for all sufficiently large $K$ and every $n \ge K\log K$, we also have $\udec_n(\cF_2, \mu_2) \lesssim 1 / \log K$, yielding $R_n(\cF_2, \mu_2) / \udec_n(\cF_2, \mu_2) \asymp \log K$ at the same sample size $n$. Consider any admissible tuple $(\bar{\btheta}, r, t)$ in Definition~\ref{def:dem} (with $c_1 = 12$, $c_2 = \log\frac{3}{2}$), and write $H \coloneqq \Ent((\cF_2)_{\bar{\btheta}, r}, t) \ge 12 n r^2 \vee \log\frac{3}{2}$. The Euclidean radius $\rho \coloneqq r\sqrt{n / \log d}$ satisfies $\rho^2 = n r^2 / \log d \le H / (12 \log d)$. Because no action in $\cA_{\mathrm{pad}}$ is ever optimal, $H \le \log(1 + dm)$. For all sufficiently large $K$, we have $m \le 2\sqrt{\log d}$ and $\log(1 + dm) \le \frac{4}{3}\log d$, whence $\rho^2 \le \frac{1}{9}$ and $\rho \le \frac{1}{3}$. Any coordinate $i \in [d]$ carrying a nonzero optimal grid action for some $\btheta \in \Theta_{\bar{\btheta}, r}$ must satisfy $\theta_i > \frac{1}{2}$, hence $\bar{\theta}_i \ge \theta_i - \rho > \frac{1}{6}$; because $\bar{\btheta} \in \RR_+^d$ has $\norm{\bar{\btheta}}_1 \le 1$, at most $5$ such coordinates exist. On each such coordinate, the continuous maximizer $2(\theta_i - \frac{1}{2})_+$ varies over an interval of length at most $4\rho$, so at most $2 + 4m\rho$ grid actions on that coordinate can be optimal. Including $\zero$, at most $11 + 20 m\rho$ distinct actions can be optimal across $\Theta_{\bar{\btheta}, r}$, so placing uniform mass on them gives
\begin{align*}
    H \;\le\; \log(11 + 20 m\rho) \;\le\; \log\Big(11 + 40\sqrt{\frac{H}{12}}\Big) \;<\; \log(11 + 12\sqrt{H}).
\end{align*}
Since $\log(11 + 12\sqrt{4}) = \log 35 < 4$, this forces $H < 4$ and hence $\rho < 1/\sqrt{3\log d}$. By~\eqref{eq:f2-quad-regret}, any $t > 3\rho^2 + \frac{\rho}{2m} + \frac{1}{16 m^2}$ would make $\bar{\xb} \in G_{f_{\btheta}}(t)$ for all $\btheta \in \Theta_{\bar{\btheta}, r}$ and force $H = 0$, a contradiction. Therefore $\udec_n(\cF_2, \mu_2) \lesssim \frac{1}{\log d} \asymp \frac{1}{\log K}$, while $R_n(\cF_2, \mu_2) \asymp 1$; combined with Lemma~\ref{lem:dem-dec-equiv} and Theorem~\ref{thm:dec-char} ($R_n \lesssim \log(eK)\,\offdec_{1/\sqrt{n}} \lesssim \log(eK)\,\udec_n$), this establishes $\sup R_n / \udec_n = \Theta(\log K)$ at the same sample size $n \ge K\log K$.
\end{proof}

\subsection{Proofs of Supporting Lemmas}\label{app:dec-lemmas}

\begin{proof}[Proof of Lemma~\ref{lem:convex-quantile-exp}]
We use convexity of $\cS$ together with Sion's minimax theorem to construct an $f$-independent row-stochastic matrix $W$, and then extract a common policy $\pi_\star \in \Delta(\cA)$ from $W^2$.

Recall Sion's minimax theorem (Lemma~\ref{lem:sion}): if $\cX$ is a compact convex set, $\cY$ is a convex set, and $\phi : \cX \times \cY \to \RR$ is continuous, convex in $x \in \cX$, and concave in $y \in \cY$, then
\begin{align*}
    \min_{x \in \cX} \sup_{y \in \cY} \phi(x, y) \;=\; \sup_{y \in \cY} \min_{x \in \cX} \phi(x, y).
\end{align*}
Define the compact convex polytope of distributions dominated by $\frac{3}{2}p$:
\begin{align*}
    \cQ_p \;\coloneqq\; \Big\{q \in \Delta(\cA) \,:\, q(a) \le \frac{3}{2}\,p(a)\ \text{for all } a \in \cA\Big\},
\end{align*}
which is nonempty since $p \in \cQ_p$. For each model $f \in \cS$, conditioning $p$ on its $t$-optimal action set $G_f(t)$ yields the distribution
\begin{align*}
    q_f(a) \;\coloneqq\; \frac{p(a)\,\ind\{a \in G_f(t)\}}{p\big(G_f(t)\big)} \qquad (a \in \cA).
\end{align*}
Because $p(G_f(t)) \ge \frac{2}{3}$, we have $q_f(a) \le \frac{3}{2}p(a)$ for all $a \in \cA$, so $q_f \in \cQ_p$. Moreover, $q_f$ is supported on $G_f(t)$, so $\subopt(q_f; f) \le t$, and hence for every action $i \in \cA$,
\begin{align*}
    f(i) - \dotp{q_f}{f} \;\le\; f^\star - \dotp{q_f}{f} \;=\; \subopt(q_f; f) \;\le\; t.
\end{align*}
Now fix any action $i \in \cA$ and apply Sion's minimax theorem with $\cX = \cQ_p$ (compact and convex), $\cY = \cS$ (convex), and the continuous bilinear payoff $\phi_i(q, f) \coloneqq f(i) - \dotp{q}{f}$ (which is affine in $q$ and affine in $f$). Since $q = q_f \in \cQ_p$ achieves $\phi_i(q_f, f) \le t$ for every $f \in \cS$, we obtain
\begin{align*}
    \min_{q \in \cQ_p} \sup_{f \in \cS} \big(f(i) - \dotp{q}{f}\big)
    \;=\; \sup_{f \in \cS} \min_{q \in \cQ_p} \big(f(i) - \dotp{q}{f}\big)
    \;\le\; t.
\end{align*}
Therefore, for each $i \in \cA$, there exists a distribution $W_{i, \cdot} \in \cQ_p$ (independent of $f$, though still dependent on $i$) such that
\begin{align}\label{eq:W-one-step}
    f(i) - \sum_{a \in \cA} W_{i, a}\,f(a) \;\le\; t \qquad \text{for all } f \in \cS.
\end{align}

Collect these distributions as the rows of a row-stochastic matrix $W = (W_{i, a})_{i, a \in \cA}$. To eliminate the dependence on the starting action $i$, we take two steps along $W$. Applying~\eqref{eq:W-one-step} twice shows that for all $i \in \cA$ and $f \in \cS$,
\begin{align}\label{eq:W-two-step}
    f(i) - \sum_{j \in \cA} (W^2)_{i, j}\,f(j)
    \;=\; \bigg(f(i) - \sum_{k \in \cA} W_{i, k}\,f(k)\bigg) + \sum_{k \in \cA} W_{i, k}\bigg(f(k) - \sum_{j \in \cA} W_{k, j}\,f(j)\bigg)
    \;\le\; 2 t.
\end{align}
We next lower-bound every row $(W^2)_{i, \cdot}$ uniformly in $i$. Because every row of $W$ lies in $\cQ_p$, we have $p(k) - \frac{2}{3}W_{i, k} \ge 0$ for all $k \in \cA$, with $\sum_{k \in \cA}(p(k) - \frac{2}{3}W_{i, k}) = 1 - \frac{2}{3} = \frac{1}{3}$, and $W_{k, j} \le \frac{3}{2}p(j)$ for all $k, j \in \cA$. Consequently,
\begin{align*}
    \sum_{k \in \cA} \Big(p(k) - \frac{2}{3}W_{i, k}\Big) W_{k, j}
    \;\le\; \frac{3}{2}\,p(j)\sum_{k \in \cA} \Big(p(k) - \frac{2}{3}W_{i, k}\Big)
    \;=\; \frac{1}{2}\,p(j).
\end{align*}
Multiplying by $\frac{3}{2}$ and rearranging gives $(W^2)_{i, j} = \sum_{k \in \cA} W_{i, k} W_{k, j} \ge \frac{3}{2}\sum_{k \in \cA} p(k) W_{k, j} - \frac{3}{4}p(j)$. Since $(W^2)_{i, j} \ge 0$ as well, defining the $i$-independent nonnegative vector
\begin{align*}
    u(j) \;\coloneqq\; \bigg(\frac{3}{2}\sum_{k \in \cA} p(k) W_{k, j} - \frac{3}{4}\,p(j)\bigg)_+ \qquad (j \in \cA)
\end{align*}
satisfies $(W^2)_{i, j} \ge u(j)$ for all $i, j \in \cA$.

Using $(x)_+ \ge x$ and $\sum_{j \in \cA} W_{k, j} = 1$, the total mass $\alpha \coloneqq \sum_{j \in \cA} u(j)$ obeys
\begin{align*}
    \alpha
    \;\ge\; \frac{3}{2}\sum_{k \in \cA} p(k)\sum_{j \in \cA} W_{k, j} - \frac{3}{4}\sum_{j \in \cA} p(j)
    \;=\; \frac{3}{2} - \frac{3}{4}
    \;=\; \frac{3}{4},
\end{align*}
while $\alpha \le \sum_{j \in \cA} (W^2)_{i, j} = 1$. Define the $i$-independent policy $\pi_\star(j) \coloneqq u(j)/\alpha \in \Delta(\cA)$ and decompose $(W^2)_{i, j} = u(j) + r_{i, j}$, where $r_{i, j} \coloneqq (W^2)_{i, j} - u(j) \ge 0$ sums to $\sum_{j \in \cA} r_{i, j} = 1 - \alpha$. Finally, for any $f \in \cS$, choose $i \in \argmax_{a \in \cA} f(a)$ so that $f(i) = f^\star$. Since $f(j) \le f^\star$ for all $j \in \cA$ and $r_{i, j} \ge 0$, we have $\sum_{j \in \cA} r_{i, j} f(j) \le (1 - \alpha)f^\star$, and~\eqref{eq:W-two-step} yields
\begin{align*}
    2 t
    \;\ge\; f^\star - \sum_{j \in \cA} u(j)\,f(j) - \sum_{j \in \cA} r_{i, j}\,f(j)
    \;\ge\; f^\star - \alpha\dotp{\pi_\star}{f} - (1 - \alpha)f^\star
    \;=\; \alpha\,\subopt(\pi_\star; f).
\end{align*}
Dividing by $\alpha \ge \frac{3}{4}$ gives $\subopt(\pi_\star; f) \le \frac{8}{3}\,t$ for every $f \in \cS$, completing the proof.
\end{proof}

\begin{remark}\label{rem:quantile-exp-chen}
Unlike the quantile-to-expectation conversions in \citet{chen2024assouad}, which rely on interactive exploration coupling or metric losses, Lemma~\ref{lem:convex-quantile-exp} is purely a convex-analytic statement for an exogenous policy $p$. Passing from $W$ to $W^2$ to extract the $i$-independent lower bound $(W^2)_{i, \cdot} \ge \alpha\pi_\star$ is an explicit instance of \emph{two-step Doeblin minorization} (or splitting) from Markov chain theory \citep{meyn2009markov}.
\end{remark}

\begin{proof}[Proof of Lemma~\ref{lem:fano-dem-lb}]
Write
\begin{align*}
    \cS \;\coloneqq\; \cF_{\bar{f}, r},
    \qquad
    H \;\coloneqq\; \Ent(\cS, t) \;\ge\; 12 n r^2 \vee \log\frac{3}{2}.
\end{align*}
Following the fractional-covering lower-bound argument of \citet{chen2024assouad} in the passive offline setting, we choose a single hard alternative $f \in \cS$ directly against the marginal action distribution of a given algorithm under the reference law $P_{\bar{f}}^{\otimes n}$ (without needing minimax duality or a prior over $\cS$).

Fix any offline algorithm $\mathtt{Alg}$ outputting $\hat{\pi} = \mathtt{Alg}(\cD) \in \Delta(\cA)$, and let $\bar{p} \in \Delta(\cA)$ denote the marginal distribution of its selected action $A \sim \hat{\pi}$ when the dataset is drawn from $P_{\bar{f}}^{\otimes n}$:
\begin{align*}
    \bar{p}(a) \;\coloneqq\; \EE_{\cD \sim P_{\bar{f}}^{\otimes n}}\big[\mathtt{Alg}(\cD)(a)\big] \qquad (a \in \cA).
\end{align*}
By Definition~\ref{def:decision-entropy}, no distribution $p \in \Delta(\cA)$ can hit $G_f(t)$ with probability larger than $e^{-H}$ uniformly over $\cS$, so
\begin{align*}
    \inf_{f \in \cS} \bar{p}\big(G_f(t)\big)
    \;\le\; \sup_{p \in \Delta(\cA)} \inf_{f \in \cS} p\big(G_f(t)\big)
    \;=\; \bigg(\inf_{p \in \Delta(\cA)} \sup_{f \in \cS} \frac{1}{p\big(G_f(t)\big)}\bigg)^{-1}
    \;=\; e^{-H}.
\end{align*}
Note that $H \le \log K < \infty$ (witnessed by $p = \Unif(\cA)$). Since $H \ge \log\frac{3}{2} > 0$, we have $e^{-H} < e^{-11 H / 12}$, and hence there exists a model $f \in \cS = \cF_{\bar{f}, r}$ such that
\begin{align}\label{eq:fano-single-hit}
    q_0 \;\coloneqq\; \bar{p}\big(G_f(t)\big) \;\le\; e^{-11 H / 12}.
\end{align}

For this fixed model $f \in \cF_{\bar{f}, r}$, let
\begin{align*}
    p_0 \;\coloneqq\; \EE_{\cD \sim P_f^{\otimes n}}\big[\mathtt{Alg}(\cD)\big(G_f(t)\big)\big]
\end{align*}
be the probability that $A \sim \mathtt{Alg}(\cD)$ lies in $G_f(t)$ under $\cD \sim P_f^{\otimes n}$. Applying the same randomized channel $\cD \mapsto \ind\{A \in G_f(t)\}$ (with $A \given \cD \sim \mathtt{Alg}(\cD)$) to $\cD \sim P_f^{\otimes n}$ and $\cD \sim P_{\bar{f}}^{\otimes n}$ produces $\Bern(p_0)$ and $\Bern(q_0)$, respectively. By the data-processing inequality for KL divergence and the Gaussian KL identity~\eqref{eq:gaussian-kl-exact},
\begin{align*}
    \kls{p_0}{q_0}
    \;\le\; \kl{P_f^{\otimes n}}{P_{\bar{f}}^{\otimes n}}
    \;=\; \frac{n}{2}\norm{f - \bar{f}}_\mu^2
    \;\le\; \frac{1}{2}n r^2
    \;\le\; \frac{H}{24},
\end{align*}
where the last two inequalities use $f \in \cF_{\bar{f}, r}$ and $12 n r^2 \le H$.

We now deduce $p_0 < \frac{5}{6}$. If $q_0 = 0$, then finiteness of $\kls{p_0}{q_0} \le H/24$ forces $p_0 = 0 < \frac{5}{6}$. Assume henceforth that $q_0 > 0$. By~\eqref{eq:fano-single-hit} and $H \ge \log\frac{3}{2}$, we have
\begin{align*}
    q_0 \;\le\; e^{-11 H / 12} \;\le\; (3/2)^{-11/12} \;<\; \frac{11}{15} \;<\; \frac{5}{6},
\end{align*}
and therefore
\begin{align*}
    u_0 \;\coloneqq\; -\log q_0 \;\ge\; \frac{11}{12}H \;\ge\; \frac{11}{12}\log\frac{3}{2} \;>\; 0.37.
\end{align*}
For $u > \log\frac{6}{5}$ (so that $e^{-u} < \frac{5}{6}$), define $g(u) \coloneqq \kls{5/6}{e^{-u}} = \frac{5}{6}\log\frac{5}{6} + \frac{1}{6}\log\frac{1}{6} + \frac{5}{6}u - \frac{1}{6}\log(1 - e^{-u})$. Differentiating twice yields
\begin{align*}
    g'(u) \;=\; \frac{5}{6} - \frac{1}{6}\frac{e^{-u}}{1 - e^{-u}},
    \qquad
    g''(u) \;=\; \frac{1}{6}\frac{e^{-u}}{(1 - e^{-u})^2} \;>\; 0,
\end{align*}
so $g$ is strictly convex on $(\log\frac{6}{5}, \infty)$. At $u = 0.37$, direct evaluation gives $g(0.37) > 0.044 > \frac{0.37}{12}$ and $g'(0.37) > 0.45 > \frac{1}{12}$; by convexity, for all $u \ge 0.37$,
\begin{align*}
    g(u) \;\ge\; g(0.37) + g'(0.37)(u - 0.37) \;>\; \frac{0.37}{12} + \frac{u - 0.37}{12} \;=\; \frac{u}{12}.
\end{align*}
Evaluating at $u = u_0 > 0.37$ yields
\begin{align*}
    \kls{5/6}{q_0} \;=\; g(u_0) \;>\; \frac{u_0}{12} \;\ge\; \frac{11 H}{144} \;>\; \frac{H}{24} \;\ge\; \kls{p_0}{q_0}.
\end{align*}
Because $p \mapsto \kls{p}{q_0}$ is strictly increasing on $[q_0, 1]$ (its derivative is $\log\frac{p(1 - q_0)}{(1 - p)q_0} > 0$ for $p > q_0$) and $q_0 < \frac{5}{6}$, it follows that $p_0 < \frac{5}{6}$ in every case.

Finally, whenever $A \notin G_f(t)$ we have $\subopt(A; f) > t$. By Markov's inequality,
\begin{align*}
    \sup_{h \in \cF} \EE_{\cD \sim P_h^{\otimes n}}\Big[\subopt\big(\mathtt{Alg}(\cD); h\big)\Big]
    \;\ge\; \EE_{\cD \sim P_f^{\otimes n}}\Big[\subopt\big(\mathtt{Alg}(\cD); f\big)\Big]
    \;\ge\; t(1 - p_0)
    \;>\; \frac{t}{6}.
\end{align*}
Taking the infimum over all offline algorithms $\mathtt{Alg}$ proves $R_n(\cF, \mu) \ge \frac{1}{6}\,t$.
\end{proof}

\begin{proof}[Proof of Lemma~\ref{lem:quad-ext}]
Recall from Definition~\ref{def:off-dec} that
\begin{align*}
    \offdec_r(\cF, \mu) \;=\; \sup_{\bar{f} \in \cF} \inf_{\pi \in \Delta(\cA)} \sup_{f \in \cF_{\bar{f}, r}} \subopt(\pi; f),
    \qquad
    \cF_{\bar{f}, r} \;=\; \{f \in \cF : \norm{f - \bar{f}}_\mu \le r\}.
\end{align*}
By hypothesis, $\pi_g$ controls $\subopt(\pi_g; f)$ only on the local ball $\cF_{g, r}$ of radius $r$, whereas we want to bound $\subopt(\pi_g; h)$ at an arbitrary model $h \in \cF$ that may lie far outside $\cF_{g, r}$. 

Let $V(f) \coloneqq \max_{a \in \cA} f(a)$ denote the optimal value function. Because $\subopt(\pi_g; f) = V(f) - \dotp{\pi_g}{f}$ differs from $V(f)$ by a linear function of $f$, its curvature along any line segment coincides with that of $V$, and $\offdec_r(\cF, \mu)$ bounds how sharply $V$ can bend at step size $r$. This motivates discretizing the line segment from $g$ to $h$ into steps of length at most $r$, bounding the discrete second difference at every interior point via $\offdec_r(\cF, \mu)$, and summing twice to obtain quadratic growth in the number of steps.

Fix $g, h \in \cF$ and $r > 0$. Set
\begin{align*}
    N \;\coloneqq\; \max\bigg\{1,\; \bigg\lceil \frac{\norm{h - g}_\mu}{r} \bigg\rceil\bigg\},
    \qquad
    h_j \;\coloneqq\; g + \frac{j}{N}(h - g) \qquad (j = 0, 1, \dots, N).
\end{align*}
Because $\cF$ is convex and $h_j = (1 - \frac{j}{N})g + \frac{j}{N}h$, every grid point $h_j$ lies in $\cF$. Moreover, consecutive points satisfy
\begin{align*}
    \norm{h_{j+1} - h_j}_\mu \;=\; \frac{\norm{h - g}_\mu}{N} \;\le\; r,
    \qquad
    \frac{h_{j-1} + h_{j+1}}{2} \;=\; h_j,
\end{align*}
so for every interior index $j \in \{1, \dots, N - 1\}$, both neighbors $h_{j-1}$ and $h_{j+1}$ belong to the local ball $\cF_{h_j, r}$. Applying the definition of $\offdec_r(\cF, \mu)$ at center $\bar{f} = h_j$ therefore gives
\begin{align*}
    \offdec_r(\cF, \mu)
    &\gstep{a} \inf_{\pi \in \Delta(\cA)} \sup_{f \in \cF_{h_j, r}} \subopt(\pi; f) \\
    &\gstep{b} \inf_{\pi \in \Delta(\cA)} \frac{1}{2}\Big(\subopt(\pi; h_{j-1}) + \subopt(\pi; h_{j+1})\Big) \\
    &\estep{c} \frac{V(h_{j-1}) + V(h_{j+1})}{2} - \sup_{\pi \in \Delta(\cA)} \dotp{\pi}{h_j} \\
    &\estep{d} \frac{V(h_{j-1}) + V(h_{j+1})}{2} - V(h_j),
\end{align*}
where (a) evaluates the supremum over $\bar{f} \in \cF$ at $\bar{f} = h_j$, (b) bounds the supremum over $\cF_{h_j, r}$ from below by the average at $h_{j-1}, h_{j+1} \in \cF_{h_j, r}$, (c) expands $\subopt(\pi; f) = V(f) - \dotp{\pi}{f}$ and uses $\frac{1}{2}(h_{j-1} + h_{j+1}) = h_j$, and (d) uses $\sup_{\pi \in \Delta(\cA)} \dotp{\pi}{h_j} = V(h_j)$. Multiplying by $2$ yields the discrete second-difference bound
\begin{align}\label{eq:V-second-diff}
    V(h_{j+1}) - 2V(h_j) + V(h_{j-1}) \;\le\; 2\,\offdec_r(\cF, \mu) \qquad (j = 1, \dots, N - 1).
\end{align}

Now define the suboptimality sequence along the segment,
\begin{align*}
    u_j \;\coloneqq\; \subopt(\pi_g; h_j) \;=\; V(h_j) - \dotp{\pi_g}{h_j} \qquad (j = 0, 1, \dots, N).
\end{align*}
Because $h_{j+1} - 2h_j + h_{j-1} = 0$, the affine term $-\dotp{\pi_g}{h_j}$ cancels in every second difference, so~\eqref{eq:V-second-diff} implies
\begin{align*}
    u_{j+1} - 2u_j + u_{j-1} \;=\; V(h_{j+1}) - 2V(h_j) + V(h_{j-1}) \;\le\; 2\,\offdec_r(\cF, \mu) \qquad (j = 1, \dots, N - 1).
\end{align*}
Setting the first differences $d_j \coloneqq u_j - u_{j-1}$ for $j \in [N]$, this bound reads $d_{k+1} - d_k \le 2\,\offdec_r(\cF, \mu)$. Telescoping from $k = 1$ to $j - 1$ gives
\begin{align*}
    d_j \;=\; d_1 + \sum_{k=1}^{j-1}(d_{k+1} - d_k) \;\le\; d_1 + 2(j - 1)\,\offdec_r(\cF, \mu) \qquad (j \in [N]).
\end{align*}
Summing $d_j$ over $j = 1, \dots, N$ and using $\sum_{j=1}^N 2(j - 1) = N(N - 1)$ yields
\begin{align*}
    u_N \;=\; u_0 + \sum_{j=1}^N d_j
    &\;\le\; u_0 + N d_1 + N(N - 1)\,\offdec_r(\cF, \mu) \\
    &\;=\; N u_1 - (N - 1) u_0 + N(N - 1)\,\offdec_r(\cF, \mu),
\end{align*}
where the last equality substitutes $d_1 = u_1 - u_0$. Since $u_0 = \subopt(\pi_g; g) \ge 0$, $N - 1 \ge 0$, and $h_1 \in \cF_{g, r}$ implies $u_1 = \subopt(\pi_g; h_1) \le \offdec_r(\cF, \mu)$ by the choice of $\pi_g$, we conclude that
\begin{align*}
    \subopt(\pi_g; h) \;=\; u_N \;\le\; N\,\offdec_r(\cF, \mu) + N(N - 1)\,\offdec_r(\cF, \mu) \;=\; N^2\,\offdec_r(\cF, \mu).
\end{align*}
Finally, $N = \max\{1, \lceil \norm{h - g}_\mu / r \rceil\} \le 1 + \norm{h - g}_\mu / r$ holds both when $\norm{h - g}_\mu \le r$ (where $N = 1$) and when $\norm{h - g}_\mu > r$ (where $\lceil x \rceil < x + 1$), which proves~\eqref{eq:quad-ext}. Taking the supremum over $h \in \cF_{g, R}$, the infimum over $\pi \in \Delta(\cA)$, and the supremum over $g \in \cF$ yields
\begin{align*}
    \offdec_R(\cF, \mu) \;\le\; \Big(1 + \frac{R}{r}\Big)^2 \offdec_r(\cF, \mu).
\end{align*}
\end{proof}

\begin{proof}[Proof of Lemma~\ref{lem:mixture-kl}]
We bound the cumulant generating function of $Y - \bar{f}_0(a)$ under $\bar{P}_0(\cdot \given X = a)$ by conditioning on $(f, X)$ first, and then apply Donsker--Varadhan duality \citep{donsker1975asymptotic}. Fix any $a \in \cA$ and $\lambda \in \RR$. Conditioning first on $(f, X = a)$ and using the $1$-sub-Gaussian hypothesis on $\varepsilon = Y - f(a)$ gives $\EE[\exp(\lambda(Y - f(a))) \given f, X = a] \le \exp(\lambda^2 / 2)$. Taking expectation over $f \sim \nu_0$ and applying Hoeffding's lemma \citep{hoeffding1963probability} to $f(a) \in [-1, 1]$ (an interval of length $2$) with mean $\bar{f}_0(a)$ gives
\begin{align*}
    \log \EE_{\bar{P}_0}\big[\exp\big(\lambda(Y - \bar{f}_0(a))\big) \given X = a\big]
    &\;\le\; \frac{\lambda^2}{2} + \log \EE_{f \sim \nu_0}\big[\exp\big(\lambda(f(a) - \bar{f}_0(a))\big)\big] \\
    &\;\le\; \frac{\lambda^2}{2} + \frac{\lambda^2}{2} \;=\; \lambda^2.
\end{align*}
By the Donsker--Varadhan variational formula applied to $Q = \bar{P}_1(\cdot \given X = a)$ and $P = \bar{P}_0(\cdot \given X = a)$ with test function $y \mapsto \lambda(y - \bar{f}_0(a))$,
\begin{align*}
    \kl{\bar{P}_1(\cdot \given X = a)}{\bar{P}_0(\cdot \given X = a)}
    \;\ge\; \sup_{\lambda \in \RR}\Big\{\lambda\big(\bar{f}_1(a) - \bar{f}_0(a)\big) - \lambda^2\Big\}
    \;=\; \frac{1}{4}\big(\bar{f}_1(a) - \bar{f}_0(a)\big)^2.
\end{align*}
Taking expectation over $X = a \sim \mu$ via $\kl{\bar{P}_1}{\bar{P}_0} = \sum_{a \in \cA} \mu(a)\,\kl{\bar{P}_1(\cdot \given X = a)}{\bar{P}_0(\cdot \given X = a)}$ proves~\eqref{eq:mixture-kl-lb}.
\end{proof}

\section{Proofs for Localized Decision-Entropy Characterization (Section~\ref{sec:dem-characterization})}\label{app:dem-proofs}

Throughout this section we set the universal constants in Definition~\ref{def:dem} to $c_1 \coloneqq 12$ and $c_2 \coloneqq \log\frac{3}{2}$, so that
\begin{align*}
    \udec_n(\cF, \mu) \;=\; \sup_{\bar{f} \in \cF,\; r \ge 0} \sup\Big\{ t > 0 \,:\, \Ent(\cF_{\bar{f}, r}, t) \ge 12 n r^2 \vee \log\tfrac{3}{2} \Big\}.
\end{align*}

\subsection{Proof of Theorem~\ref{thm:dem-char}}\label{app:proof-dem-main}

\begin{proof}[Proof of Theorem~\ref{thm:dem-char}]
For the lower bound in~\eqref{eq:dem-char}, taking the supremum in Lemma~\ref{lem:fano-dem-lb} over all $(\bar{f}, r, t)$ satisfying $\Ent(\cF_{\bar{f}, r}, t) \ge 12 n r^2 \vee \log\frac{3}{2}$ directly yields
\begin{align}\label{eq:dem-lb-exact}
    R_n(\cF, \mu) \;\ge\; \frac{1}{6}\,\udec_n(\cF, \mu).
\end{align}

We now prove the upper bound in~\eqref{eq:dem-char}. In the proof of Theorem~\ref{thm:dec-char}, jumping in one step from the optimal action $U_0 = a^\star(f)$ (mutual information at most $\log K$) to a data-only policy forced the posterior dispersion to scale as $\sqrt{\log K / n}$, incurring a $\log K$ quadratic penalty. Here we instead compress the target action recursively across $L \coloneqq \lceil \log_2(1 + \log K) \rceil$ fresh data blocks of size $200n$: each stage resamples a new auxiliary target action $U_{\ell+1}$ that adds at most $\tau > \udec_n(\cF, \mu)$ to expected suboptimality while halving its conditional mutual information (up to an additive constant). After $L$ stages, the remaining mutual information drops to $O(1)$, so a single final block of $600n$ samples brings the posterior dispersion down to the base radius $r_0 \asymp 1/\sqrt{n}$, where the local DEC policy pays only $O(\udec_n(\cF, \mu))$.

Fix any $\tau > \udec_n(\cF, \mu)$ and any discretization tolerance $\delta > 0$, and set
\begin{align*}
    L \;\coloneqq\; \big\lceil \log_2(1 + \log K) \big\rceil,
    \qquad
    k \;\coloneqq\; 200 n,
    \qquad
    N \;\coloneqq\; (200 L + 600)n,
    \qquad
    r_0 \;\coloneqq\; \sqrt{\frac{\log(3/2)}{12 n}}.
\end{align*}
Fix an arbitrary finite-support prior $\nu_0 \in \Delta_{\mathrm{fin}}(\cF)$, and partition the $N$ independent observations from $P_f^{\otimes N}$ into $L$ fresh blocks $Z^{(0)}_{1:k}, \dots, Z^{(L-1)}_{1:k}$ of size $k = 200 n$ followed by a final fresh block $Z^{\mathrm{fin}}_{1:600n}$ of size $600 n$. Initialize
\begin{align*}
    \cH_0 \;\coloneqq\; \emptyset,
    \qquad
    U_0 \;\coloneqq\; a^\star(f) \in \argmax_{a \in \cA} f(a),
\end{align*}
which satisfies $\EE[\subopt(U_0; f)] = 0$ and $I(f; U_0 \given \cH_0) \le H(U_0) \le \log K$.

To resample a $\tau$-optimal action around a posterior mean $g \in \cF$ with coding cost proportional to $n\norm{h - g}_\mu^2$, we first construct a measurable distance-adaptive action prior from $\udec_n(\cF, \mu)$.

\begin{lemma}[Distance-Adaptive Local Action Prior]\label{lem:dist-prior}
Let $\cF \subset [-1, 1]^{\cA}$ be nonempty and compact, $\mu \in \Delta(\cA)$, $n \ge 1$, and $\tau > \udec_n(\cF, \mu)$. There exists a Borel measurable mapping $g \mapsto p_g \in \Delta(\cA)$ on $\cF$ (taking finitely many values) such that
\begin{align}\label{eq:dist-prior}
    -\log p_g\big(G_h(\tau)\big) \;\le\; 2 + 25 n \norm{h - g}_\mu^2 \qquad \text{for all } g, h \in \cF.
\end{align}
\end{lemma}

Using $p_g$, a single fresh block of $k = 200 n$ samples halves the remaining conditional mutual information of an auxiliary target action at an additive risk cost of at most $\tau$.

\begin{lemma}[One-Stage Posterior Information Contraction]\label{lem:rec-contract}
Let $\cF \subset [-1, 1]^{\cA}$ be nonempty, compact, and convex, $\mu \in \Delta(\cA)$, $n \ge 1$, and $\tau > \udec_n(\cF, \mu)$, and let $g \mapsto p_g$ be given by Lemma~\ref{lem:dist-prior}. Fix a prior $\nu_0 \in \Delta_{\mathrm{fin}}(\cF)$, a history $\cH$, a random action $U \in \cA$, and a fresh block $Z'_{1:k} \given f \sim P_f^{\otimes k}$ ($k = 200 n$) that is conditionally independent of $(U, \cH)$ given $f$. Draw $T \sim \unif(\{0, \dots, k - 1\})$ independently of $(f, U, \cH, Z'_{1:k})$, set
\begin{align*}
    \cH' \;\coloneqq\; (\cH, T, Z'_{1:T}),
    \qquad
    g \;\coloneqq\; \EE[f \given \cH'] \in \cF,
    \qquad
    h_U \;\coloneqq\; \EE[f \given U, \cH'] \in \cF,
\end{align*}
and draw $V \in \cA$ conditionally on $(U, \cH')$ from $p_g(\cdot \given G_{h_U}(\tau))$ independently of $f$ and future samples. Then
\begin{align}\label{eq:rec-contract}
    \EE\big[\subopt(V; f)\big] \;\le\; \EE\big[\subopt(U; f)\big] + \tau
    \qquad \text{and} \qquad
    I(f; V \given \cH') \;\le\; 2 + \frac{1}{2}\,I(f; U \given \cH).
\end{align}
\end{lemma}

For each stage $\ell = 0, \dots, L - 1$, apply Lemma~\ref{lem:rec-contract} to $(\cH_\ell, U_\ell)$ using the fresh block $Z^{(\ell)}_{1:k}$ (which is conditionally independent of $(U_\ell, \cH_\ell)$ given $f$) to produce $(\cH_{\ell+1}, U_{\ell+1})$ with random index $T_\ell$. By induction on $\ell$, after $L$ stages we obtain
\begin{align*}
    \EE\big[\subopt(U_L; f)\big] &\;\le\; L\tau, \\
    I(f; U_L \given \cH_L) &\;\le\; 2\sum_{j=0}^{L-1} 2^{-j} + 2^{-L}\,I(f; U_0) \;\le\; 4 + 2^{-L}\log K \;\le\; 5,
\end{align*}
where the last inequality uses $2^L \ge 1 + \log K \ge \log K$.

In the final stage, draw $T_{\mathrm{fin}} \sim \unif(\{0, \dots, 600n - 1\})$ independently of everything else, and define
\begin{align*}
    \cH_{\mathrm{fin}} \;\coloneqq\; \big(\cH_L, T_{\mathrm{fin}}, Z^{\mathrm{fin}}_{1:T_{\mathrm{fin}}}\big),
    \qquad
    g_{\mathrm{fin}} \;\coloneqq\; \EE[f \given \cH_{\mathrm{fin}}] \in \cF,
    \qquad
    h_{U_L} \;\coloneqq\; \EE[f \given U_L, \cH_{\mathrm{fin}}] \in \cF.
\end{align*}
Because $Z^{\mathrm{fin}}_{1:600n}$ is conditionally independent of $(U_L, \cH_L)$ given $f$, applying Lemma~\ref{lem:mixture-kl}, the chain rule for mutual information, and data processing along $U_L - (f, \cH_L) - Z^{\mathrm{fin}}_{1:600n}$ gives
\begin{align*}
    \EE\norm{h_{U_L} - g_{\mathrm{fin}}}_\mu^2
    &\;\le\; \frac{4}{600 n}\,I\big(U_L; Z^{\mathrm{fin}}_{1:600n} \given \cH_L\big)
    \;\le\; \frac{4}{600 n}\,I(f; U_L \given \cH_L) \\
    &\;\le\; \frac{20}{600 n}
    \;=\; \frac{1}{30 n}
    \;\le\; \frac{\log(3/2)}{12 n}
    \;=\; r_0^2,
\end{align*}
where the last inequality holds because $\frac{1}{30} < 0.0334 < 0.0337 < \frac{\log(3/2)}{12}$.

As in the proof of Theorem~\ref{thm:dec-char}, fix a finite $\delta$-net of $\cF$ in $\norm{\cdot}_\mu$ and let $g \mapsto \tilde{\pi}_g \in \Delta(\cA)$ be the resulting Borel-measurable, finite-valued selector satisfying~\eqref{eq:net-quad-ext} at radius $r_0$. 

Notice how the output policy $\tilde{\pi}_{g_{\mathrm{fin}}}$ relates to the sequence $U_0, \dots, U_L$: the policy $\tilde{\pi}_{g_{\mathrm{fin}}}$ never observes or depends on $U_0, \dots, U_L$; it is determined solely by the ordinary posterior mean $g_{\mathrm{fin}} = \EE[f \given \cH_{\mathrm{fin}}]$, which depends only on the observed samples in $\cH_{\mathrm{fin}}$ and the independent random indices $(T_0, \dots, T_{L-1}, T_{\mathrm{fin}})$. Instead, $U_0, \dots, U_L$ is a purely analytical sequence of benchmark actions constructed on the same probability space, with $U_L$ serving as a low-information proxy for the true optimal action $U_0 = a^\star(f)$: because $U_L$ incurs expected suboptimality at most $L\tau$ while retaining only $I(f; U_L \given \cH_L) \le 5$ of residual mutual information, conditioning on $U_L$ shifts the posterior mean from $g_{\mathrm{fin}}$ to $h_{U_L}$ by at most $r_0$ in root-mean-square $L_2(\mu)$ distance, allowing $\tilde{\pi}_{g_{\mathrm{fin}}}$ to compete with $U_L$ up to $O(\offdec_{r_0}(\cF, \mu))$. 

Formally, adding and subtracting $f(U_L)$ decomposes its expected suboptimality as
\begin{align*}
    \EE\big[\subopt(\tilde{\pi}_{g_{\mathrm{fin}}}; f)\big]
    &\;=\; \EE\big[\subopt(U_L; f)\big] + \EE\big[f(U_L) - \dotp{\tilde{\pi}_{g_{\mathrm{fin}}}}{f}\big] \\
    &\;=\; \EE\big[\subopt(U_L; f)\big] + \EE\big[h_{U_L}(U_L) - \dotp{\tilde{\pi}_{g_{\mathrm{fin}}}}{h_{U_L}}\big] \\
    &\;\le\; L\tau + \EE\big[\subopt(\tilde{\pi}_{g_{\mathrm{fin}}}; h_{U_L})\big],
\end{align*}
where the second equality applies the tower property given $(U_L, \cH_{\mathrm{fin}})$ (since $\tilde{\pi}_{g_{\mathrm{fin}}}$ is $\cH_{\mathrm{fin}}$-measurable), and the inequality uses $\EE[\subopt(U_L; f)] \le L\tau$ and $h_{U_L}(U_L) \le \max_{a \in \cA} h_{U_L}(a)$. For the second term, applying~\eqref{eq:net-quad-ext} at radius $r_0$ gives
\begin{align*}
    \EE\big[\subopt(\tilde{\pi}_{g_{\mathrm{fin}}}; h_{U_L})\big]
    &\;\le\; \offdec_{r_0}(\cF, \mu)\,\EE\bigg[\Big(1 + \frac{\delta}{r_0} + \frac{\norm{h_{U_L} - g_{\mathrm{fin}}}_\mu}{r_0}\Big)^2\bigg] \\
    &\;\le\; \Big(2 + \frac{\delta}{r_0}\Big)^2 \offdec_{r_0}(\cF, \mu),
\end{align*}
where the second inequality expands $(a + b)^2 = a^2 + 2ab + b^2$ with $a = 1 + \delta/r_0$ and $b = \norm{h_{U_L} - g_{\mathrm{fin}}}_\mu / r_0$ and applies Cauchy--Schwarz with $\EE[b^2] = \EE\norm{h_{U_L} - g_{\mathrm{fin}}}_\mu^2 / r_0^2 \le 1$. Moreover, since $12 n r_0^2 = \log\frac{3}{2}$, Lemma~\ref{lem:dem-dec-equiv} (specifically~\eqref{eq:dec-r0-vs-dem}, proved in Appendix~\ref{app:proof-dem-dec-equiv}) yields $\offdec_{r_0}(\cF, \mu) \le \frac{8}{3}\,\udec_n(\cF, \mu)$, so
\begin{align*}
    \EE\big[\subopt(\tilde{\pi}_{g_{\mathrm{fin}}}; f)\big]
    \;\le\; L\tau + \frac{8}{3}\Big(2 + \frac{\delta}{r_0}\Big)^2 \udec_n(\cF, \mu).
\end{align*}

Finally, averaging $\tilde{\pi}_{g_{\mathrm{fin}}}$ over the independent uniform indices $(T_0, \dots, T_{L-1}, T_{\mathrm{fin}})$ defines a behavioral decision rule
\begin{align*}
    \hat{\pi}(\cD) \;\coloneqq\; \EE_{T_0, \dots, T_{L-1}, T_{\mathrm{fin}}}\big[\tilde{\pi}_{g_{\mathrm{fin}}} \given \cD\big] \;\in\; \Delta(\cA)
\end{align*}
in $\Pi_N$ whose Bayes risk under $\nu_0$ obeys the same upper bound. Invoking Sion's minimax theorem (Lemma~\ref{lem:sion}) on $\Pi_N \times \Delta_{\mathrm{fin}}(\cF)$ exactly as in the proof of Theorem~\ref{thm:dec-char} gives
\begin{align*}
    R_N(\cF, \mu) \;\le\; L\tau + \frac{8}{3}\Big(2 + \frac{\delta}{r_0}\Big)^2 \udec_n(\cF, \mu).
\end{align*}
Letting $\delta \downarrow 0$ and $\tau \downarrow \udec_n(\cF, \mu)$ yields
\begin{align}\label{eq:dem-ub-exact}
    R_{(200 L + 600)n}(\cF, \mu) \;\le\; \Big(L + \frac{32}{3}\Big)\,\udec_n(\cF, \mu).
\end{align}
Combining~\eqref{eq:dem-lb-exact} and~\eqref{eq:dem-ub-exact} with $L \asymp \log\log(eK)$ proves~\eqref{eq:dem-char}.

Finally, to deduce~\eqref{eq:dem-sample-complexity}, fix any target accuracy $\epsilon > 0$. For the lower bound, if $n < N_{\udec}(6\epsilon; \cF, \mu)$ then $\udec_n(\cF, \mu) > 6\epsilon$, so~\eqref{eq:dem-lb-exact} gives $R_n(\cF, \mu) > \epsilon$; hence $n^\star(\epsilon; \cF, \mu) \ge N_{\udec}(6\epsilon; \cF, \mu)$ (including when $N_{\udec}(6\epsilon; \cF, \mu) = +\infty$). For the upper bound, set
\begin{align*}
    n_0 \;\coloneqq\; N_{\udec}\!\Big(\frac{\epsilon}{L + 32/3};\, \cF, \mu\Big).
\end{align*}
If $n_0 = +\infty$, the upper bound is vacuous; otherwise, $\udec_{n_0}(\cF, \mu) \le \epsilon / (L + \frac{32}{3})$, so~\eqref{eq:dem-ub-exact} gives $R_{(200 L + 600)n_0}(\cF, \mu) \le \epsilon$, whence
\begin{align*}
    N_{\udec}(6\epsilon; \cF, \mu)
    \;\le\; n^\star(\epsilon; \cF, \mu)
    \;\le\; (200 L + 600)\,N_{\udec}\!\Big(\frac{\epsilon}{L + 32/3};\, \cF, \mu\Big),
\end{align*}
establishing~\eqref{eq:dem-sample-complexity}.
\end{proof}

\begin{proof}[Proof of Remark~\ref{rem:infinite-actions}]
The lower bound $\frac{1}{6}\udec_n(\cF, \mu) \le R_n(\cF, \mu)$ holds directly: Lemma~\ref{lem:fano-dem-lb} uses only the marginal distribution $p_0 \in \Delta(\cA)$ of $\mathtt{Alg}(\cD)$ under $P_{\bar{f}}^{\otimes n}$ and never requires $\cA$ to be finite.

For the upper bound, fix any $\tau > \udec_n(\cF, \mu)$ with $\Ent(\cF, \tau) < \infty$, set $L \coloneqq 1 + \lceil \log_2(1 + \Ent(\cF, \tau)) \rceil$, and fix any $\delta \in (0, 1)$. Because $\cF \subset C(\cA; [-1, 1])$ is compact in the uniform norm on compact $\cA$, it is uniformly equicontinuous, so there exists a finite subset $\cA_\delta \subset \cA$ and a Borel map $\psi : \cA \to \cA_\delta$ with $\sup_{f \in \cF} |f(a) - f(\psi(a))| \le \delta$ for all $a \in \cA$. Let $f^\star_{\cA_\delta} \coloneqq \max_{a' \in \cA_\delta} f(a')$ and $G_f^{\cA_\delta}(\epsilon) \coloneqq \{a' \in \cA_\delta : f(a') \ge f^\star_{\cA_\delta} - \epsilon\}$. Every $a \in G_f(\epsilon)$ satisfies $f(\psi(a)) \ge f^\star - \epsilon - \delta \ge f^\star_{\cA_\delta} - (\epsilon + \delta)$, so pushing any $p \in \Delta(\cA)$ forward via $\psi$ gives $\Ent_{\cA_\delta}(\cS, \epsilon + \delta) \le \Ent(\cS, \epsilon)$ for all $\cS \subseteq \cF$ and $\epsilon \ge 0$, and hence $\udec_n^{\cA_\delta}(\cF, \mu) \le \udec_n(\cF, \mu) + \delta$.

Restrict the learner's output policy to $\Delta(\cA_\delta) \subset \Delta(\cA)$ while keeping the continuous observation law $P_f$ unchanged (the weak-$^*$ compactness of $\Pi_N(\cA_\delta) = L^\infty(\cZ^N, (\mu \otimes \nu_Y)^{\otimes N}; \Delta(\cA_\delta))$ requires only that $\cA_\delta$ is finite). Set $\tau_0 \coloneqq \tau + 2\delta > \udec_n^{\cA_\delta}(\cF, \mu)$, choose $p_0 \in \Delta(\cA_\delta)$ with $\sup_{f \in \cF} \log(1 / p_0(G_f^{\cA_\delta}(\tau_0))) \le \Ent_{\cA_\delta}(\cF, \tau_0) + \delta \le \Ent(\cF, \tau) + \delta$, and initialize the recursive compression in Theorem~\ref{thm:dem-char} with $U_0 \given f \sim p_0(\cdot \given G_f^{\cA_\delta}(\tau_0))$ instead of an exact optimal action. Then $\EE[\subopt_{\cA_\delta}(U_0; f)] \le \tau_0$ and $I(f; U_0) \le \EE[-\log p_0(G_f^{\cA_\delta}(\tau_0))] \le \Ent(\cF, \tau) + \delta < 2^L$. Running $L$ halving stages of Lemma~\ref{lem:rec-contract} on $\cA_\delta$ brings the residual mutual information to $I(f; U_L \given \cH_L) \le 4 + 2^{-L} I(f; U_0) \le 5$, and the final $600n$-sample block yields
\begin{align*}
    R_{(200 L + 600)n}(\cF, \mu)
    \;\le\; \delta + (L + 1)\tau_0 + \frac{32}{3}\big(\udec_n(\cF, \mu) + \delta\big),
\end{align*}
where the leading $\delta$ accounts for $\subopt(a'; f) \le \subopt_{\cA_\delta}(a'; f) + \delta$ on $\cA_\delta$. Letting $\delta \downarrow 0$ with $L$ fixed gives $R_{(200 L + 600)n}(\cF, \mu) \le (L + \frac{35}{3})\tau$, proving~\eqref{eq:dem-infinite}.
\end{proof}

\subsection{Proof of Lemma~\ref{lem:dem-dec-equiv}}\label{app:proof-dem-dec-equiv}

\begin{proof}[Proof of Lemma~\ref{lem:dem-dec-equiv}]
Fix $\bar{f} \in \cF$ and $r \ge 0$, and define
\begin{align*}
    t^\star \;\coloneqq\; \sup\Big\{t > 0 \,:\, \Ent(\cF_{\bar{f}, r}, t) \ge \log\frac{3}{2}\Big\}
\end{align*}
(with $\sup\emptyset \coloneqq 0$). Because $\cF$ is compact and convex, the local ball $\cF_{\bar{f}, r}$ is also compact and convex.

For the upper bound $\offdec_r(\bar{f}; \cF, \mu) \le \frac{8}{3}\,t^\star$, write $\delta \coloneqq \offdec_r(\bar{f}; \cF, \mu)$. If $\delta = 0$, the inequality holds trivially. Otherwise, fix any $t \in (0, \frac{3}{8}\delta)$, so that
\begin{align*}
    \inf_{\pi \in \Delta(\cA)} \sup_{f \in \cF_{\bar{f}, r}} \subopt(\pi; f) \;=\; \delta \;>\; \frac{8}{3}\,t.
\end{align*}
By the contrapositive of Lemma~\ref{lem:convex-quantile-exp} applied to $\cS = \cF_{\bar{f}, r}$, for every $p \in \Delta(\cA)$ there exists $f \in \cF_{\bar{f}, r}$ with $p(G_f(t)) < \frac{2}{3}$, and hence $\sup_{f \in \cF_{\bar{f}, r}} 1 / p(G_f(t)) > \frac{3}{2}$. Taking the infimum over $p \in \Delta(\cA)$ and the logarithm yields
\begin{align*}
    \Ent(\cF_{\bar{f}, r}, t)
    \;=\; \log \inf_{p \in \Delta(\cA)} \sup_{f \in \cF_{\bar{f}, r}} \frac{1}{p\big(G_f(t)\big)}
    \;\ge\; \log\frac{3}{2},
\end{align*}
so $t^\star \ge t$. Letting $t \uparrow \frac{3}{8}\delta$ gives $\offdec_r(\bar{f}; \cF, \mu) \le \frac{8}{3}\,t^\star$.

Conversely, for any $t > 0$ with $\Ent(\cF_{\bar{f}, r}, t) \ge \log\frac{3}{2}$ and any policy $\pi \in \Delta(\cA)$, we have $\inf_{f \in \cF_{\bar{f}, r}} \pi(G_f(t)) \le e^{-\Ent(\cF_{\bar{f}, r}, t)} \le \frac{2}{3}$. Since $\subopt(a; f) > t$ whenever $a \notin G_f(t)$, Markov's inequality yields
\begin{align*}
    \sup_{f \in \cF_{\bar{f}, r}} \subopt(\pi; f)
    \;\ge\; t\Big(1 - \inf_{f \in \cF_{\bar{f}, r}} \pi\big(G_f(t)\big)\Big)
    \;\ge\; \frac{t}{3}.
\end{align*}
Taking the infimum over $\pi \in \Delta(\cA)$ and then the supremum over $t$ gives $\frac{1}{3}\,t^\star \le \offdec_r(\bar{f}; \cF, \mu)$, establishing~\eqref{eq:dec-ent-equiv}.

To prove~\eqref{eq:dem-dec-sandwich}, set $r_0 \coloneqq \sqrt{\log(3/2)/(12n)}$. At $r = r_0$ we have $12 n r_0^2 = \log\frac{3}{2}$, so comparing Definition~\ref{def:dem} with~\eqref{eq:dec-ent-equiv} gives
\begin{align}\label{eq:dec-r0-vs-dem}
    \offdec_{r_0}(\cF, \mu) \;\le\; \frac{8}{3}\,\udec_n(\cF, \mu).
\end{align}
Applying Lemma~\ref{lem:quad-ext} from $r_0$ to $1/\sqrt{n}$ yields
\begin{align*}
    \offdec_{1/\sqrt{n}}(\cF, \mu)
    \;\le\; \Big(1 + \sqrt{12/\log(3/2)}\Big)^2 \offdec_{r_0}(\cF, \mu)
    \;\le\; \frac{8}{3}\Big(1 + \sqrt{12/\log(3/2)}\Big)^2 \udec_n(\cF, \mu).
\end{align*}
For the upper bounds, any $(\bar{f}, r, t)$ satisfying $\Ent(\cF_{\bar{f}, r}, t) \ge 12 n r^2 \vee \log\frac{3}{2}$ obeys
\begin{align*}
    12 n r^2 \;\le\; \Ent(\cF_{\bar{f}, r}, t) \;\le\; \log K
    \qquad\Longrightarrow\qquad
    r \;\le\; \sqrt{\frac{\log K}{12 n}} \;\le\; \sqrt{\frac{\log(eK)}{n}}.
\end{align*}
Since $\Ent(\cF_{\bar{f}, r}, t) \ge \log\frac{3}{2}$, applying~\eqref{eq:dec-ent-equiv} and monotonicity of $r \mapsto \offdec_r(\cF, \mu)$ gives
\begin{align*}
    t \;\le\; 3\,\offdec_r(\bar{f}; \cF, \mu) \;\le\; 3\,\offdec_{\sqrt{\log(eK)/n}}(\cF, \mu).
\end{align*}
Taking the supremum over $(\bar{f}, r, t)$ yields $\udec_n(\cF, \mu) \le 3\,\offdec_{\sqrt{\log(eK)/n}}(\cF, \mu)$, and Lemma~\ref{lem:quad-ext} further gives
\begin{align*}
    \offdec_{\sqrt{\log(eK)/n}}(\cF, \mu)
    \;\le\; \big(1 + \sqrt{\log(eK)}\big)^2 \offdec_{1/\sqrt{n}}(\cF, \mu)
    \;\le\; 4\log(eK)\,\offdec_{1/\sqrt{n}}(\cF, \mu).
\end{align*}
\end{proof}

\subsection{Proofs of Supporting Lemmas}\label{app:dem-lemmas}

\begin{proof}[Proof of Lemma~\ref{lem:dist-prior}]
Because $\tau > \udec_n(\cF, \mu)$, the definition of $\udec_n(\cF, \mu)$ bounds the local decision entropy on every ball $\cF_{\tilde{g}, r}$ by $12 n r^2$ whenever $12 n r^2 \ge \log\frac{3}{2}$. To obtain a single policy $p_g$ that adapts simultaneously to every distance $\norm{h - g}_\mu$, we take a geometric mixture over concentric radii $r_j \coloneqq \sqrt{(j + 1)/(12 n)}$ on a finite $\delta$-net of $\cF$.

Choose a finite $\delta$-net $\{\tilde{g}_1, \dots, \tilde{g}_M\} \subset \cF$ of the compact set $\cF$ in $\norm{\cdot}_\mu$ with $12 n \delta^2 \le \frac{1}{500}$, and let $\phi : \cF \to \{\tilde{g}_1, \dots, \tilde{g}_M\}$ map each $g \in \cF$ to the first index $m \in [M]$ minimizing $\norm{g - \tilde{g}_m}_\mu$; then $\phi$ is Borel measurable and satisfies $\norm{g - \phi(g)}_\mu \le \delta$ for all $g \in \cF$.

For each net point $\tilde{g}_m$ ($m \in [M]$) and each integer $j \ge 0$, set $r_j \coloneqq \sqrt{(j + 1)/(12n)}$. Because $12 n r_j^2 = j + 1 \ge 1 > \log\frac{3}{2}$ and $\tau > \udec_n(\cF, \mu)$, Definition~\ref{def:dem} implies $\Ent(\cF_{\tilde{g}_m, r_j}, \tau) < j + 1$. By Definition~\ref{def:decision-entropy}, there therefore exists a distribution $p_{\tilde{g}_m, j} \in \Delta(\cA)$ such that
\begin{align*}
    p_{\tilde{g}_m, j}\big(G_h(\tau)\big) \;\ge\; e^{-(j + 1)} \qquad \text{for all } h \in \cF_{\tilde{g}_m, r_j}.
\end{align*}
Define the geometric mixture over all shells $j \ge 0$,
\begin{align*}
    p_{\tilde{g}_m} \;\coloneqq\; (1 - e^{-1})\sum_{j=0}^\infty e^{-j}\,p_{\tilde{g}_m, j} \;\in\; \Delta(\cA),
\end{align*}
and set $p_g \coloneqq p_{\phi(g)}$. Then $g \mapsto p_g$ takes finitely many values and is Borel measurable.

Now fix any $g, h \in \cF$. By the triangle inequality and Young's inequality $(a + b)^2 \le \frac{25}{24} a^2 + 25 b^2$,
\begin{align*}
    12 n \norm{h - \phi(g)}_\mu^2
    \;\le\; 12 n\Big(\frac{25}{24}\norm{h - g}_\mu^2 + 25\delta^2\Big)
    \;\le\; \frac{25}{2}\,n\norm{h - g}_\mu^2 + \frac{1}{20}.
\end{align*}
Choose the shell index $j \coloneqq \lfloor 12 n \norm{h - \phi(g)}_\mu^2 \rfloor \ge 0$. Then $12 n \norm{h - \phi(g)}_\mu^2 < j + 1 = 12 n r_j^2$, so $h \in \cF_{\phi(g), r_j}$. Retaining only the $j$-th term in the mixture $p_g = p_{\phi(g)}$ yields
\begin{align*}
    p_g\big(G_h(\tau)\big)
    \;\ge\; (1 - e^{-1}) e^{-j}\,p_{\phi(g), j}\big(G_h(\tau)\big)
    \;\ge\; (1 - e^{-1}) e^{-(2j + 1)}.
\end{align*}
Taking $-\log$ and substituting $2j \le 24 n \norm{h - \phi(g)}_\mu^2 \le 25 n \norm{h - g}_\mu^2 + \frac{1}{10}$ gives
\begin{align*}
    -\log p_g\big(G_h(\tau)\big)
    &\;\le\; 2j + 1 - \log(1 - e^{-1}) \\
    &\;\le\; 25 n \norm{h - g}_\mu^2 + \frac{1}{10} + 1 - \log(1 - e^{-1})
    \;\le\; 2 + 25 n \norm{h - g}_\mu^2,
\end{align*}
since $\frac{1}{10} + 1 - \log(1 - e^{-1}) < 1.56 < 2$. This proves~\eqref{eq:dist-prior}.
\end{proof}

\begin{proof}[Proof of Lemma~\ref{lem:rec-contract}]
Because $g \mapsto p_g$ is Borel measurable and $p_g(G_{h_U}(\tau)) \ge e^{-(2 + 25 n \norm{h_U - g}_\mu^2)} > 0$ by Lemma~\ref{lem:dist-prior}, the conditioned distribution $p_g(\cdot \given G_{h_U}(\tau))$ defines a valid measurable Markov kernel from $(U, \cH')$ to $\cA$.

We first bound the risk increment. Because $V$ is generated conditionally on $(U, \cH')$ independently of $f$, we have $f \perp V \given (U, \cH')$, so $\EE[f(V) \given U, \cH', V] = h_U(V)$ and $\EE[f(U) \given U, \cH'] = h_U(U)$. Moreover, $V \in G_{h_U}(\tau)$ almost surely, so $h_U(U) - h_U(V) \le \max_{a \in \cA} h_U(a) - h_U(V) \le \tau$. Taking expectations gives
\begin{align*}
    \EE\big[\subopt(V; f)\big] - \EE\big[\subopt(U; f)\big]
    \;=\; \EE\big[f(U) - f(V)\big]
    \;=\; \EE\big[h_U(U) - h_U(V)\big]
    \;\le\; \tau,
\end{align*}
proving the first inequality in~\eqref{eq:rec-contract}.

We next prove the information contraction. Because $Z'_{1:k} \given f \sim P_f^{\otimes k}$ is conditionally independent of $(U, \cH)$ given $f$, for each $t \in \{0, \dots, k - 1\}$ the next sample $Z'_{t+1}$ is conditionally independent of $(U, \cH, Z'_{1:t})$ given $f$. Define the posterior mean functions and conditional observation mixtures
\begin{align*}
    \bar{f}_t &\;\coloneqq\; \EE[f \given \cH, Z'_{1:t}],
    &
    \bar{f}_{t, U} &\;\coloneqq\; \EE[f \given U, \cH, Z'_{1:t}], \\
    \bar{P}_t &\;\coloneqq\; \EE[P_f \given \cH, Z'_{1:t}],
    &
    \bar{P}_{t, U} &\;\coloneqq\; \EE[P_f \given U, \cH, Z'_{1:t}].
\end{align*}
Since $Z'_{t+1} \perp (U, \cH, Z'_{1:t}) \given f$, the conditional law of $Z'_{t+1}$ given $(\cH, Z'_{1:t})$ is $\bar{P}_t$ and its conditional law given $(U, \cH, Z'_{1:t})$ is $\bar{P}_{t, U}$. Applying Lemma~\ref{lem:mixture-kl} to the two posterior laws $\nu_1 = P_{f \given U, \cH, Z'_{1:t}}$ and $\nu_0 = P_{f \given \cH, Z'_{1:t}}$ gives $\frac{1}{4}\norm{\bar{f}_{t, U} - \bar{f}_t}_\mu^2 \le \kl{\bar{P}_{t, U}}{\bar{P}_t}$ pointwise; taking expectation and using $\EE[\kl{\bar{P}_{t, U}}{\bar{P}_t}] = I(U; Z'_{t+1} \given \cH, Z'_{1:t})$ yields
\begin{align*}
    \EE\norm{h_U - g}_\mu^2
    &\estep{a} \frac{1}{k}\sum_{t=0}^{k-1} \EE\norm{\bar{f}_{t, U} - \bar{f}_t}_\mu^2 \\
    &\lstep{b} \frac{4}{k}\sum_{t=0}^{k-1} \EE\big[\kl{\bar{P}_{t, U}}{\bar{P}_t}\big]
    \;=\; \frac{4}{k}\sum_{t=0}^{k-1} I(U; Z'_{t+1} \given \cH, Z'_{1:t}) \\
    &\estep{c} \frac{4}{k}\,I(U; Z'_{1:k} \given \cH) \\
    &\lstep{d} \frac{4}{k}\,I(f; U \given \cH),
\end{align*}
where (a) expands the uniform expectation over $T \in \{0, \dots, k - 1\}$, (b) applies Lemma~\ref{lem:mixture-kl} to $(\nu_1, \nu_0)$ for each $t$, (c) applies the chain rule for mutual information, and (d) uses data processing since $U \perp Z'_{1:k} \given (f, \cH)$.

Finally, recall that $f - (U, \cH') - V$ is a Markov chain, and that $p_g$ is measurable with respect to $\cH'$. For any $\cH'$-measurable reference distribution $p_g \in \Delta(\cA)$, the variational identity for conditional mutual information gives $I(U; V \given \cH') = \EE[\kl{P_{V \given U, \cH'}}{p_g}] - \EE[\kl{P_{V \given \cH'}}{p_g}] \le \EE[\kl{P_{V \given U, \cH'}}{p_g}]$. Because $P_{V \given U, \cH'} = p_g(\cdot \given G_{h_U}(\tau))$ has density $1 / p_g(G_{h_U}(\tau))$ relative to $p_g$ on its support $G_{h_U}(\tau)$, we obtain
\begin{align*}
    I(f; V \given \cH')
    &\lstep{a} I(U; V \given \cH') \\
    &\lstep{b} \EE\Big[\kl{p_g(\cdot \given G_{h_U}(\tau))}{p_g}\Big] \\
    &\estep{c} \EE\big[-\log p_g(G_{h_U}(\tau))\big] \\
    &\lstep{d} 2 + 25 n\,\EE\norm{h_U - g}_\mu^2 \\
    &\lstep{e} 2 + \frac{100 n}{k}\,I(f; U \given \cH)
    \;=\; 2 + \frac{1}{2}\,I(f; U \given \cH),
\end{align*}
where (a) uses data processing along $f - (U, \cH') - V$, (b) uses the variational upper bound above, (c) evaluates the KL divergence of the conditioned distribution, (d) applies Lemma~\ref{lem:dist-prior}, and (e) substitutes the $L_2(\mu)$ dispersion bound with $k = 200 n$.
\end{proof}

\section{Proofs Beyond Convexity (Section~\ref{sec:nonconvex})}\label{app:nonconvex}\label{app:proof-piecewise-decomp}

\begin{proof}[Proof of Theorem~\ref{thm:piecewise-decomp}]
Start from the minimax risk 
\begin{align*}
R_n(\cF, \mu) = \inf_{\pi \in \Pi_n} \sup_{f \in \cF} \EE_f[V(f) - \dotp{\pi(\cD)}{f}],
\end{align*}
where $\Pi_n$ is the weak-$^*$ compact convex space of behavioral decision rules from Appendix~\ref{app:proof-dec-char}. Because $\cF = \bigcup_{m=1}^M \cF_m$ and the expected suboptimality of $\pi$ depends only on $f$, taking the supremum over $f \in \cF$ is identical to taking the supremum over tagged pairs $(m, f)$ with $m \in [M]$ and $f \in \cF_m$. Applying Sion's minimax theorem (Lemma~\ref{lem:sion}) on $\Pi_n$ exactly as in Appendix~\ref{app:proof-dec-char} therefore expresses the minimax risk as the worst-case Bayes risk over all finite-support joint priors $\nu$ on $(I, f)$ with $f \in \cF_I$:
\begin{align*}
    R_n(\cF, \mu)
    \;=\; \sup_{\nu} \inf_{\pi \in \Pi_n} \EE_{\nu}\big[V(f) - \dotp{\pi(\cD)}{f}\big].
\end{align*}

Fix any such joint prior $\nu$. Given the dataset $\cD$, the posterior expected reward of any decision rule $\pi(\cD)$ is $\EE_{\nu}[\dotp{\pi(\cD)}{f} \given \cD] = \dotp{\pi(\cD)}{g(\cD)}$, which is maximized pointwise in $\cD$ by choosing a measurable greedy action $\hat{a}(\cD) \in \argmax_{a \in \cA} g(\cD)(a)$ with value $V(g(\cD))$. Thus the Bayes risk under $\nu$ simplifies to $\EE_{\nu}[V(f) - V(g(\cD))]$. Comparing this learner with an oracle that also observes the piece index $I$---and hence attains posterior value $V(g_I(\cD))$---decomposes the Bayes risk into two terms:
\begin{align}\label{eq:bayes-decomp}
    \EE_{\nu}\big[V(f) - V\big(g(\cD)\big)\big]
    \;=\; \EE_{\nu}\big[V(f) - V\big(g_I(\cD)\big)\big]
    + \EE_{\nu}\big[V\big(g_I(\cD)\big) - V\big(g(\cD)\big)\big].
\end{align}
Because $V(f) = \max_{a \in \cA} f(a)$ is convex in $f$, Jensen's inequality gives $\EE_{\nu}[V(f) \given I, \cD] \ge V(g_I(\cD))$ and $\EE_{\nu}[V(g_I(\cD)) \given \cD] = \sum_{m=1}^M p_m(\cD)\,V(g_m(\cD)) \ge V(g(\cD))$, so both expectations on the right-hand side of~\eqref{eq:bayes-decomp} are nonnegative.

We now identify each term in~\eqref{eq:bayes-decomp}:
\begin{itemize}[leftmargin=*]
    \item \emph{Within-piece Bayes risk.} Conditioned on any piece $I = m$ with $\PP_{\nu}(I = m) > 0$, the conditional law $\nu_m(\cdot) \coloneqq \nu(\cdot \given I = m)$ is a finite-support prior supported on $\cF_m$, and the posterior mean of $f$ given $\cD$ under $\nu_m$ is $g_m(\cD)$. By the same Bayes-risk calculation on $\cF_m$, its Bayes risk is $\EE_{\nu}[V(f) - V(g_m(\cD)) \given I = m] \le R_n(\cF_m, \mu)$. Averaging over $I$ yields
    \begin{align*}
        \EE_{\nu}\big[V(f) - V\big(g_I(\cD)\big)\big]
        \;\le\; \sum_{m=1}^M \PP_{\nu}(I = m)\,R_n(\cF_m, \mu)
        \;\le\; \max_{m \in [M]} R_n(\cF_m, \mu)
        \;=\; R_n^{\mathrm{in}}.
    \end{align*}
    \item \emph{Cross-piece aggregation cost.} Conditioning on $\cD$ writes the second term as
    \begin{align*}
        \EE_{\nu}\big[V\big(g_I(\cD)\big) - V\big(g(\cD)\big)\big]
        \;=\; \EE_{\nu}\bigg[\sum_{m=1}^M p_m(\cD)\,V\big(g_m(\cD)\big) - V\big(g(\cD)\big)\bigg],
    \end{align*}
    whose supremum over all finite-support joint priors $\nu$ is precisely $\mathfrak{A}_n$ (Definition~\ref{def:agg-complexity}).
\end{itemize}

Taking the supremum over $\nu$ in~\eqref{eq:bayes-decomp} immediately gives $R_n(\cF, \mu) \le R_n^{\mathrm{in}} + \mathfrak{A}_n$. Conversely, dropping the nonnegative first term in~\eqref{eq:bayes-decomp} and taking the supremum over $\nu$ yields $R_n(\cF, \mu) \ge \mathfrak{A}_n$, while the inclusion $\cF_m \subseteq \cF$ trivially gives $R_n(\cF, \mu) \ge R_n^{\mathrm{in}}$. Combining both sides establishes~\eqref{eq:piecewise-decomp}.
\end{proof}

\begin{proof}[Proof of Corollary~\ref{cor:piecewise-convex}]
Set $L \coloneqq \lceil \log_2(1 + \log K) \rceil$ and $N_0 \coloneqq (200 L + 600)n$. Because $K \ge 2$, we have $\log\log(eK) \ge \log(1 + \log 2) > 0.526$ and $L \le 1 + \frac{\log\log(eK)}{\log 2}$; choosing $C_1 \coloneqq 1810$ and $C_2 \coloneqq 24$ therefore ensures that $N \coloneqq \lceil C_1 \log\log(eK) \rceil\,n \ge N_0$ and $L + \frac{32}{3} \le C_2 \log\log(eK)$ for all $K \ge 2$ and $n \ge 1$. By Theorem~\ref{thm:dem-char} (specifically~\eqref{eq:dem-lb-exact} and~\eqref{eq:dem-ub-exact}) and the monotonicity of $R_n(\cF_m, \mu)$ in $n$ (obtained by ignoring extra samples), every compact convex piece $\cF_m$ satisfies
\begin{align*}
    \frac{1}{6}\,\udec_n(\cF_m, \mu) \;\le\; R_n(\cF_m, \mu),
    \qquad
    R_N(\cF_m, \mu) \;\le\; R_{N_0}(\cF_m, \mu) \;\le\; C_2 \log\log(eK)\,\udec_n(\cF_m, \mu).
\end{align*}
Applying~\eqref{eq:piecewise-decomp} at sample size $n$ yields
\begin{align*}
    \max_{m \in [M]} \udec_n(\cF_m, \mu) + \mathfrak{A}_n
    \;\le\; 6 R_n^{\mathrm{in}} + \mathfrak{A}_n
    \;\le\; 7 R_n(\cF, \mu),
\end{align*}
while applying~\eqref{eq:piecewise-decomp} directly at sample size $N$ yields
\begin{align*}
    R_N(\cF, \mu)
    \;\le\; R_N^{\mathrm{in}} + \mathfrak{A}_N
    \;\le\; C_2 \log\log(eK)\max_{m \in [M]} \udec_n(\cF_m, \mu) + \mathfrak{A}_N,
\end{align*}
which proves~\eqref{eq:piecewise-dem}. By the same finite-output discretization $\cA_\delta$ used in the proof of Remark~\ref{rem:infinite-actions}, both Theorem~\ref{thm:piecewise-decomp} (letting $\delta \downarrow 0$) and Corollary~\ref{cor:piecewise-convex} extend verbatim to any compact metric action space $\cA$ and compact convex pieces $\cF_m \subset C(\cA; [-1, 1])$, with $\log\log(eK)$ replaced by $L_n \coloneqq \max_{m \in [M]} \log(e + \Ent(\cF_m, 2\,\udec_n(\cF_m, \mu)))$.
\end{proof}

\section{Proofs for Multiscale Characterizations (Section~\ref{sec:multiscale})}\label{app:multiscale}

\subsection{Proof of Theorem~\ref{thm:rank-multiscale}}\label{app:proof-rank-multiscale}

\begin{proof}[Proof of Theorem~\ref{thm:rank-multiscale}]
Fix any finite-support prior $\nu_0 \in \Delta_{\mathrm{fin}}(\cF)$, draw $f \sim \nu_0$, $U \coloneqq a^\star(f) \in \argmax_{a \in \cA} f(a)$ (with deterministic tie-breaking), and $Z_{1:n} \given f \sim P_f^{\otimes n}$. For each step $t \in \{0, \dots, n - 1\}$, let $g_t \coloneqq \EE[f \given Z_{1:t}] \in \cF$ (by convexity of $\cF$) and play the greedy action $\hat{a}_t \in \argmax_{a \in \cA} g_t(a)$. Because $\hat{a}_t$ is $Z_{1:t}$-measurable, $\EE[f(\hat{a}_t) - g_t(\hat{a}_t)] = 0$, while $g_t(U) \le g_t(\hat{a}_t)$. Hence
\begin{align*}
    \EE\big[\subopt(\hat{a}_t; f)\big]
    &\;=\; \EE\big[f(U) - f(\hat{a}_t)\big] \\
    &\;=\; \EE\big[f(U) - g_t(U)\big] + \EE\big[g_t(U) - g_t(\hat{a}_t)\big]
    \;\le\; \EE\big[f(U) - g_t(U)\big].
\end{align*}
For each scale $s \in [S]$, let $L_s \in \cG_s$ denote the random functional $h \mapsto h_s(U)$ induced by $U \in \cA^{\mathrm{opt}}$, and write $p_{s, L} \coloneqq \PP(L_s = L)$ and $h_{t, L}^{(s)} \coloneqq \EE[f \given L_s = L, Z_{1:t}] \in \cF$ for $L \in \cG_s$. Substituting the affine decomposition~\eqref{eq:affine-chain} and noting that $\EE[\Delta_0(f) - \Delta_0(g_t)] = 0$ (since $\Delta_0$ is affine in $f$) gives
\begin{align*}
    \EE\big[f(U) - g_t(U)\big]
    \;=\; \sum_{s=1}^S \EE\big[L_s(f) - L_s(g_t)\big]
    \;=\; \sum_{s=1}^S \sum_{L \in \cG_s} p_{s, L}\,\EE\big[L(h^{(s)}_{t, L}) - L(g_t) \given L_s = L\big],
\end{align*}
where the second equality uses the tower property and affineness of $L$.

To bound the conditional posterior dispersion $\EE[\norm{h^{(s)}_{t, L} - g_t}_\mu^2 \given L_s = L]$ individually for each $L \in \cG_s$, we use the following action-dependent refinement of the mixture information bound (proved in Appendix~\ref{app:multiscale-lemmas}).

\begin{lemma}[Action-Dependent Mixture Information Bound]\label{lem:action-info}
Let $f \sim \nu_0 \in \Delta_{\mathrm{fin}}(\cF)$, let $J = J(f)$ be a discrete random variable taking values in a finite set $\cJ$, and let $Z_{1:n} \given f \sim P_f^{\otimes n}$. Set $p_j \coloneqq \PP(J = j)$, $g_t \coloneqq \EE[f \given Z_{1:t}]$, and $h_{t, j} \coloneqq \EE[f \given J = j, Z_{1:t}]$. For every $j \in \cJ$ with $p_j > 0$,
\begin{align}\label{eq:action-info}
    \frac{1}{n}\sum_{t=0}^{n-1} \EE\big[\norm{h_{t, j} - g_t}_\mu^2 \given J = j\big]
    \;\le\; \frac{4\log(1 / p_j)}{n}.
\end{align}
\end{lemma}

By definition of $B(L)$ and $\sigma(L)$, every $h, g \in \cF$ satisfies $|L(h) - L(g)| \le (2 B(L)) \wedge (\sqrt{n}\,\sigma(L)\norm{h - g}_\mu)$. Averaging the greedy policy $\hat{\pi}(\cD) \coloneqq \frac{1}{n}\sum_{t=0}^{n-1} \delta_{\hat{a}_t(Z_{1:t})}$ over $t = 0, \dots, n - 1$ and applying Cauchy--Schwarz together with Lemma~\ref{lem:action-info} (with $J = L_s \in \cG_s$) yields
\begin{align*}
    \EE\big[\subopt(\hat{\pi}(\cD); f)\big]
    \;\le\; 2\sum_{s=1}^S \sum_{L \in \cG_s} p_{s, L}\Big(B(L) \;\wedge\; \sigma(L)\sqrt{\log(1 / p_{s, L})}\Big).
\end{align*}

We now prove the deterministic sorting inequality: for any finite index set $\cJ$, any $B_j, \sigma_j \in [0, \infty]$, and any $p \in \Delta(\cJ)$,
\begin{align}\label{eq:rank-sort-ineq}
    \sum_{j \in \cJ} p_j\Big(B_j \;\wedge\; \sigma_j\sqrt{\log(1 / p_j)}\Big)
    \;\le\; 3\,Q,
    \qquad
    Q \;\coloneqq\; \max_{\emptyset \ne I \subseteq \cJ} \min_{j \in I}\Big(B_j \;\wedge\; \sigma_j\sqrt{\log(e|I|)}\Big).
\end{align}
Indeed, indices with $B_j \le Q$ contribute at most $\sum_{j : B_j \le Q} p_j B_j \le Q$. Let $\cR \coloneqq \{j \in \cJ : B_j > Q\}$ and sort $\cR$ in nonincreasing order of $\sigma_j$: $\sigma_{(1)} \ge \sigma_{(2)} \ge \dots \ge \sigma_{(|\cR|)}$. For every rank $r \in [|\cR|]$, testing the set $I_r \coloneqq \{(1), \dots, (r)\} \subseteq \cR$ in the definition of $Q$ gives
\begin{align*}
    Q \;\ge\; \min_{j \in I_r}\Big(B_j \;\wedge\; \sigma_j\sqrt{\log(er)}\Big)
    \;=\; \Big(\min_{j \in I_r} B_j\Big) \;\wedge\; \sigma_{(r)}\sqrt{\log(er)}.
\end{align*}
Because $\min_{j \in I_r} B_j > Q$, we must have $\sigma_{(r)} \le Q / \sqrt{\log(er)}$. Thus the indices in $\cR$ contribute at most
\begin{align*}
    Q\sum_{r=1}^{|\cR|} p_{(r)}\sqrt{\frac{\log(1 / p_{(r)})}{\log(er)}}.
\end{align*}
Splitting this sum according to whether $p_{(r)} \ge (er)^{-2}$: the first part has $\sqrt{\log(1/p_{(r)}) / \log(er)} \le \sqrt{2}$ and sums to at most $\sqrt{2}\,Q$; in the second part, since $x \mapsto x\sqrt{\log(1/x)}$ is increasing on $(0, e^{-1/2}]$ and $(er)^{-2} \le e^{-2} < e^{-1/2}$, each term is at most $(er)^{-2}\sqrt{2} = \sqrt{2} e^{-2} r^{-2}$, summing to at most $\frac{\sqrt{2}\pi^2}{6 e^2}\,Q < 0.32 Q$. Hence the total sum is at most $(1 + \sqrt{2} + 0.32)Q < 3 Q$, proving~\eqref{eq:rank-sort-ineq}.

Substituting~\eqref{eq:rank-sort-ineq} at each scale $s \in [S]$ gives $\EE[\subopt(\hat{\pi}(\cD); f)] \le 6\sum_{s=1}^S \mathfrak{R}_s(n)$ for every finite-support prior $\nu_0 \in \Delta_{\mathrm{fin}}(\cF)$. Invoking Sion's minimax theorem (Lemma~\ref{lem:sion}) on $\Pi_n \times \Delta_{\mathrm{fin}}(\cF)$ as in Theorem~\ref{thm:dec-char} establishes~\eqref{eq:rank-multiscale-ub}.
\end{proof}

\subsection{Proof of Supporting Lemma}\label{app:multiscale-lemmas}

\begin{proof}[Proof of Lemma~\ref{lem:action-info}]
Fix any $j \in \cJ$ with $p_j = \PP(J = j) > 0$. Let $P_j$ denote the conditional law of $Z_{1:n}$ given $J = j$, and let $P \coloneqq \sum_{i \in \cJ} p_i P_i$ denote the unconditional marginal law of $Z_{1:n}$. Because $Z_{t+1} \perp (J, Z_{1:t}) \given f$ for every $t \in \{0, \dots, n - 1\}$, the conditional laws $P_j(Z_{t+1} \given Z_{1:t})$ and $P(Z_{t+1} \given Z_{1:t})$ are mixtures of $P_f$ with mean reward functions $h_{t, j} = \EE[f \given J = j, Z_{1:t}]$ and $g_t = \EE[f \given Z_{1:t}]$, respectively. Applying Lemma~\ref{lem:mixture-kl} pointwise at each step $t$, summing over $t = 0, \dots, n - 1$, and using the chain rule for KL divergence yields
\begin{align*}
    \sum_{t=0}^{n-1} \EE\big[\norm{h_{t, j} - g_t}_\mu^2 \given J = j\big]
    &\;\le\; 4\sum_{t=0}^{n-1} \EE_{P_j}\Big[\kl{P_j(Z_{t+1} \given Z_{1:t})}{P(Z_{t+1} \given Z_{1:t})}\Big] \\
    &\;=\; 4\,\kl{P_j}{P}.
\end{align*}
Since $P = \sum_{i \in \cJ} p_i P_i \ge p_j P_j$, the Radon--Nikodym derivative satisfies $\frac{\ud P_j}{\ud P} \le \frac{1}{p_j}$ $P_j$-almost surely, and therefore $\kl{P_j}{P} \le \log(1 / p_j)$. Dividing by $n$ proves~\eqref{eq:action-info}.
\end{proof}

\section{Applications and Proofs of Concrete Examples}\label{app:applications}

This appendix collects all concrete examples and application proofs in one place, evaluating $\offdec_{1/\sqrt{n}}$, $\udec_n$, and $R_n$ across tabular, coordinate-box hypercube, spherical linear, quadratic concave, multiple-optima, and sparse offline bandit families. Throughout, we use $c_1 = 12$ and $c_2 = \log\frac{3}{2}$ in Definition~\ref{def:dem}. Table~\ref{tab:examples-summary} in Section~\ref{sec:intro} summarizes the unsaturated rates across all families.

\subsection{Non-Uniform \texorpdfstring{$K$}{K}-Armed Tabular Bandits}\label{app:ex-tabular}

Let $\cA = [K]$ ($K \ge 2$), $\cF = [0, 1]^K$, and let $\mu \in \Delta([K])$ be an arbitrary logging policy with sorted probabilities $\mu_{(1)} \le \mu_{(2)} \le \dots \le \mu_{(K)}$ (interpreting $1/0 \coloneqq +\infty$), extending classical batch multi-armed bandit analyses \citep{xiao2021optimality,rashidinejad2021bridging,jin2021pessimism} to arbitrary non-uniform coverage profiles.

\begin{proposition}[DEC and DEM for Non-Uniform Tabular Bandits]\label{prop:ex-tabular}
For every $K \ge 2$, $\mu \in \Delta([K])$, and $n \ge 1$,
\begin{align}\label{eq:ex-tabular-dem}
    \offdec_{1/\sqrt{n}}\big([0, 1]^K, \mu\big)
    \;\asymp\; 1 \;\wedge\; \frac{1}{\sqrt{n\,\mu_{(1)}}},
    \qquad
    \udec_n\big([0, 1]^K, \mu\big)
    \;\asymp\; 1 \;\wedge\; \max_{j \in [K]} \sqrt{\frac{\log(j + 1)}{n\,\mu_{(j)}}}.
\end{align}
Consequently, Theorem~\ref{thm:dem-char} characterizes $R_n([0, 1]^K, \mu)$ up to $\log\log(eK)$ factors for every $\mu$, while Corollary~\ref{thm:tabular-general} removes the residual factor completely.
\end{proposition}

\begin{proof}
Write $a_{(1)}, \dots, a_{(K)}$ for the arms ordered so that $\mu(a_{(j)}) = \mu_{(j)}$.

\paragraph{Offline DEC.}
Recall from Definition~\ref{def:off-dec} that
\begin{align*}
    \offdec_{1/\sqrt{n}}\big([0, 1]^K, \mu\big)
    \;=\; \sup_{\bar{f} \in [0, 1]^K} \inf_{\pi \in \Delta([K])} \sup_{f \in \cF_{\bar{f}, 1/\sqrt{n}}} \subopt(\pi; f),
\end{align*}
where $\cF_{\bar{f}, r} = \{f \in [0, 1]^K : \norm{f - \bar{f}}_\mu \le r\}$. Fix any center $\bar{f} \in [0, 1]^K$ and let $\bar{a} \in \argmax_{a \in [K]} \bar{f}(a)$. For every $f \in \cF_{\bar{f}, 1/\sqrt{n}}$ and every arm $a \in [K]$,
\begin{align*}
    \big|f(a) - \bar{f}(a)\big|
    \;\le\; \frac{\norm{f - \bar{f}}_\mu}{\sqrt{\mu(a)}}
    \;\le\; \frac{1}{\sqrt{n\,\mu_{(1)}}}.
\end{align*}
Hence, letting $a^\star \in \argmax_{a \in [K]} f(a)$, playing $\bar{a}$ incurs suboptimality
\begin{align*}
    \subopt(\bar{a}; f)
    \;=\; f(a^\star) - f(\bar{a})
    \;\le\; \bar{f}(a^\star) - \bar{f}(\bar{a}) + \frac{2}{\sqrt{n\,\mu_{(1)}}}
    \;\le\; 1 \;\wedge\; \frac{2}{\sqrt{n\,\mu_{(1)}}},
\end{align*}
which gives the upper bound on $\offdec_{1/\sqrt{n}}([0, 1]^K, \mu)$.

For the matching lower bound, take center $\bar{f} \equiv \frac{1}{2}$ and the two models
\begin{align}\label{eq:tabular-j1-pair}
    f_\pm \;\coloneqq\; \frac{1}{2}\mathbf{1} \pm \frac{u_1}{2}\,\eb_{a_{(1)}} \;\in\; [0, 1]^K,
    \qquad
    u_1 \;\coloneqq\; 1 \;\wedge\; \sqrt{\frac{\log 2}{3 n\,\mu_{(1)}}}
\end{align}
(taking $u_1 \coloneqq 1$ if $\mu_{(1)} = 0$). Their distance to $\bar{f}$ satisfies
\begin{align*}
    r_1 \;\coloneqq\; \norm{f_\pm - \bar{f}}_\mu
    \;=\; \frac{u_1}{2}\sqrt{\mu_{(1)}}
    \;\le\; \sqrt{\frac{\log 2}{12 n}}
    \;<\; \frac{1}{\sqrt{n}},
\end{align*}
so $f_\pm \in \cF_{\bar{f}, 1/\sqrt{n}}$. Under $f_+$, arm $a_{(1)}$ is uniquely optimal with gap $\frac{u_1}{2}$, whereas under $f_-$, every arm $a \ne a_{(1)}$ is optimal and $a_{(1)}$ has gap $\frac{u_1}{2}$. For any policy $\pi \in \Delta([K])$,
\begin{align*}
    \max\big\{\subopt(\pi; f_+),\, \subopt(\pi; f_-)\big\}
    \;=\; \frac{u_1}{2}\max\big\{1 - \pi(a_{(1)}),\, \pi(a_{(1)})\big\}
    \;\ge\; \frac{u_1}{4}
    \;\gtrsim\; 1 \;\wedge\; \frac{1}{\sqrt{n\,\mu_{(1)}}},
\end{align*}
establishing the $\offdec_{1/\sqrt{n}}$ characterization in~\eqref{eq:ex-tabular-dem}.

\paragraph{Lower bound on $\udec_n$.}
Recall from Definitions~\ref{def:decision-entropy} and~\ref{def:dem} (with $c_1 = 12$ and $c_2 = \log\frac{3}{2}$) that
\begin{align*}
    \udec_n\big([0, 1]^K, \mu\big)
    \;=\; \sup\Big\{t > 0 \,:\, \exists \bar{f} \in [0, 1]^K,\; r \ge 0 \text{ such that } \Ent(\cF_{\bar{f}, r}, t) \ge 12 n r^2 \vee \log\frac{3}{2}\Big\},
\end{align*}
where $\Ent(\cS, t) = \log \inf_{p \in \Delta([K])} \sup_{f \in \cS} \frac{1}{p(G_f(t))}$; in particular, whenever $m$ models in $\cF_{\bar{f}, r}$ have pairwise disjoint $t$-good sets $G_{f_i}(t)$, every $p \in \Delta([K])$ obeys $\min_{i \in [m]} p(G_{f_i}(t)) \le 1/m$, giving $\Ent(\cF_{\bar{f}, r}, t) \ge \log m$.

For $j = 1$, reuse the pair $f_\pm$ in~\eqref{eq:tabular-j1-pair} around $\bar{f} \equiv \frac{1}{2}$ with radius $r_1 = \frac{u_1}{2}\sqrt{\mu_{(1)}}$. For every $t \in (0, u_1 / 2)$, the good-action sets $G_{f_+}(t) = \{a_{(1)}\}$ and $G_{f_-}(t) = [K] \setminus \{a_{(1)}\}$ are disjoint, so
\begin{align*}
    \Ent(\cF_{\bar{f}, r_1}, t)
    \;\ge\; \log 2
    \;\ge\; 12 n r_1^2 \;\vee\; \log\frac{3}{2}.
\end{align*}
Letting $t \uparrow u_1 / 2$ yields $\udec_n([0, 1]^K, \mu) \ge \frac{u_1}{2} \gtrsim 1 \wedge (n\,\mu_{(1)})^{-1/2}$.

For any $j \in \{2, \dots, K\}$, set $I_j \coloneqq \{a_{(1)}, \dots, a_{(j)}\}$, center $\bar{f} \equiv 0$, and the $j$ coordinate spikes
\begin{align*}
    f_a \;\coloneqq\; u_j\,\eb_a \;\in\; [0, 1]^K \quad (a \in I_j),
    \qquad
    u_j \;\coloneqq\; 1 \;\wedge\; \sqrt{\frac{\log j}{12 n\,\mu_{(j)}}}
\end{align*}
(taking $u_j \coloneqq 1$ if $\mu_{(j)} = 0$). Setting $r_j \coloneqq u_j\sqrt{\mu_{(j)}}$, every $a \in I_j$ obeys
\begin{align*}
    \norm{f_a - \bar{f}}_\mu \;=\; u_j\sqrt{\mu(a)} \;\le\; r_j,
    \qquad
    12 n r_j^2 \;=\; 12 n u_j^2\,\mu_{(j)} \;\le\; \log j.
\end{align*}
For every $t \in (0, u_j)$, the $j$ good-action sets $G_{f_a}(t) = \{a\}$ ($a \in I_j$) are pairwise disjoint, so
\begin{align*}
    \Ent(\cF_{\bar{f}, r_j}, t)
    \;\ge\; \log j
    \;\ge\; 12 n r_j^2 \;\vee\; \log\frac{3}{2}.
\end{align*}
Letting $t \uparrow u_j$ gives $\udec_n([0, 1]^K, \mu) \ge u_j$; maximizing over $j \in [K]$ yields the lower bound in~\eqref{eq:ex-tabular-dem}.

\paragraph{Upper bound on $\udec_n$.}
Fix any $\bar{f} \in [0, 1]^K$, $r \ge 0$, and $t > 0$ satisfying $\Ent(\cF_{\bar{f}, r}, t) \ge 12 n r^2 \vee \log\frac{3}{2}$. Clearly $t \le 1$. Partition the arms into the poorly covered set
\begin{align*}
    S \;\coloneqq\; \Big\{a \in [K] \,:\, \mu(a) \le \frac{4 r^2}{t^2}\Big\}
\end{align*}
and its well-covered complement $[K] \setminus S$. If $S \ne [K]$, pick $a_1 \in \argmax_{a \in [K] \setminus S} \bar{f}(a)$. For any $f \in \cF_{\bar{f}, r}$ and any well-covered arm $a \notin S$, retaining the single term $a$ in $\norm{f - \bar{f}}_\mu^2 \le r^2$ together with $\mu(a) > 4 r^2 / t^2$ gives
\begin{align*}
    \big|f(a) - \bar{f}(a)\big|
    \;\le\; \frac{\norm{f - \bar{f}}_\mu}{\sqrt{\mu(a)}}
    \;\le\; \frac{r}{\sqrt{\mu(a)}}
    \;<\; \frac{t}{2}.
\end{align*}
In particular, letting $a^\star \in \argmax_{a \in [K]} f(a)$, whenever $a^\star \notin S$ both $a^\star$ and $a_1 \in [K] \setminus S$ satisfy this bound, and hence
\begin{align*}
    f(a_1)
    \;>\; \bar{f}(a_1) - \frac{t}{2}
    \;\ge\; \bar{f}(a^\star) - \frac{t}{2}
    \;>\; f(a^\star) - t,
\end{align*}
which means $a_1 \in G_f(t)$. Consequently, every $f \in \cF_{\bar{f}, r}$ has $G_f(t) \cap (S \cup \{a_1\}) \ne \emptyset$ (and $G_f(t) \cap S \ne \emptyset$ when $S = [K]$). In particular, $j \coloneqq |S| \ge 1$, since $S = \emptyset$ would give $a_1 \in G_f(t)$ for all $f \in \cF_{\bar{f}, r}$ and thus $\Ent(\cF_{\bar{f}, r}, t) = 0 < \log\frac{3}{2}$. Placing the uniform distribution $p = \unif(S \cup \{a_1\})$ gives $p(G_f(t)) \ge \frac{1}{j + 1}$ for all $f \in \cF_{\bar{f}, r}$, and hence $\Ent(\cF_{\bar{f}, r}, t) \le \log(j + 1)$ by Definition~\ref{def:decision-entropy}. Since all $j$ arms in $S$ obey $\mu(a) \le 4 r^2 / t^2$, the $j$-th smallest probability satisfies $\mu_{(j)} \le 4 r^2 / t^2$, whence
\begin{align*}
    3 n\,\mu_{(j)}\,t^2
    \;\le\; 12 n r^2
    \;\le\; \Ent(\cF_{\bar{f}, r}, t)
    \;\le\; \log(j + 1).
\end{align*}
Solving for $t$ gives $t \le 1 \wedge \sqrt{\log(j + 1) / (3 n\,\mu_{(j)})}$, completing the proof of~\eqref{eq:ex-tabular-dem}.
\end{proof}

\begin{proof}[Proof of Corollary~\ref{thm:tabular-general}]
Reindex the arms so that $\mu(1) \le \mu(2) \le \dots \le \mu(K)$. The lower bound follows immediately from Lemma~\ref{lem:fano-dem-lb} and Proposition~\ref{prop:ex-tabular}:
\begin{align*}
    R_n\big([0, 1]^K, \mu\big)
    \;\ge\; \frac{1}{6}\,\udec_n\big([0, 1]^K, \mu\big)
    \;\gtrsim\; 1 \;\wedge\; \max_{1 \le j \le K} \sqrt{\frac{\log(j + 1)}{n\,\mu(j)}}.
\end{align*}
For the upper bound, recall from Definition~\ref{def:convex-chain} and Theorem~\ref{thm:rank-multiscale} that whenever every $f \in \cF$ admits an $S$-scale affine decomposition $f(a) = \Delta_0(f) + \sum_{s=1}^S f_s(a)$ with affine $\Delta_0$ and $f \mapsto f_s$, the minimax risk obeys $R_n(\cF, \mu) \lesssim \sum_{s=1}^S \mathfrak{R}_s(n)$, where $\mathfrak{R}_s(n) = \max_{\emptyset \ne \cI \subseteq \cG_s} \min_{L \in \cI}(B(L) \wedge \sigma(L)\sqrt{\log(e|\cI|)})$ and $\cG_s = \{f \mapsto f_s(a) : a \in \cA^{\mathrm{opt}}\}$. For $\cF = [0, 1]^K$, write the $1$-scale affine decomposition explicitly as
\begin{align*}
    f(a) \;=\; \underbrace{0}_{\Delta_0(f)} + \underbrace{f(a)}_{f_1(a)} \qquad (a \in [K]).
\end{align*}
Every arm $j \in [K]$ is potentially optimal ($\cA^{\mathrm{opt}} = [K]$), so $\cG_1 = \{L_j : j \in [K]\}$ where $L_j(f) \coloneqq f(j)$. We evaluate $B(L_j)$ and $\sigma(L_j)$ directly from Definition~\ref{def:convex-chain}:
\begin{itemize}[leftmargin=*]
    \item Since $f(j), g(j) \in [0, 1]$ for all $f, g \in [0, 1]^K$, we have $\sup_{f, g \in [0, 1]^K} |f(j) - g(j)| = 1$, giving
    \begin{align*}
        B(L_j) \;=\; \frac{1}{2}\sup_{f, g \in [0, 1]^K} |f(j) - g(j)| \;=\; \frac{1}{2}.
    \end{align*}
    \item Recall from Definition~\ref{def:convex-chain} that
    \begin{align*}
        \sigma(L_j) \;=\; \frac{1}{\sqrt{n}}\sup_{\substack{f, g \in [0, 1]^K \\ \norm{f - g}_\mu > 0}} \frac{|L_j(f) - L_j(g)|}{\norm{f - g}_\mu}
    \end{align*}
    (with $\sigma(L_j) \coloneqq +\infty$ if $L_j(f) \ne L_j(g)$ for some $f, g$ with $\norm{f - g}_\mu = 0$). If $\mu(j) > 0$, then $|L_j(f) - L_j(g)| = |f(j) - g(j)| \le \norm{f - g}_\mu / \sqrt{\mu(j)}$ for all $f, g \in [0, 1]^K$, with equality when $f - g = \eb_j$; if $\mu(j) = 0$, then $f = \eb_j$ and $g = \zero$ satisfy $\norm{f - g}_\mu = 0$ while $L_j(f) \ne L_j(g)$. In both cases,
    \begin{align*}
        \sigma(L_j) \;=\; \frac{1}{\sqrt{n\,\mu(j)}}
    \end{align*}
    (interpreting $1/0 \coloneqq +\infty$).
\end{itemize}
Substituting $B(L_j)$ and $\sigma(L_j)$ into~\eqref{eq:rank-complexity} gives
\begin{align*}
    \mathfrak{R}_1(n)
    \;=\; \max_{\emptyset \ne I \subseteq [K]} \min_{i \in I}\bigg(\frac{1}{2} \;\wedge\; \sqrt{\frac{\log(e|I|)}{n\,\mu(i)}}\bigg).
\end{align*}
For any nonempty subset $I \subseteq [K]$ of size $j \coloneqq |I|$, its largest index $i_{\max} \coloneqq \max I$ obeys $i_{\max} \ge j$ and hence $\mu(i_{\max}) \ge \mu(j)$ (by the ordering $\mu(1) \le \dots \le \mu(K)$). Therefore,
\begin{align*}
    \min_{i \in I}\bigg(\frac{1}{2} \;\wedge\; \sqrt{\frac{\log(e|I|)}{n\,\mu(i)}}\bigg)
    \;=\; \frac{1}{2} \;\wedge\; \sqrt{\frac{\log(ej)}{n\,\mu(i_{\max})}}
    \;\le\; \frac{1}{2} \;\wedge\; \sqrt{\frac{\log(ej)}{n\,\mu(j)}},
\end{align*}
with equality attained at the prefix $I = \{1, \dots, j\}$. Taking the maximum over $j \in [K]$ and noting that $\log(ej) \asymp \log(j + 1)$ for all $j \ge 1$, Theorem~\ref{thm:rank-multiscale} yields
\begin{align*}
    R_n\big([0, 1]^K, \mu\big)
    \;\lesssim\; \mathfrak{R}_1(n)
    \;=\; \frac{1}{2} \;\wedge\; \max_{1 \le j \le K} \sqrt{\frac{\log(ej)}{n\,\mu(j)}}
    \;\asymp\; 1 \;\wedge\; \max_{1 \le j \le K} \sqrt{\frac{\log(j + 1)}{n\,\mu(j)}},
\end{align*}
completing the proof.
\end{proof}

\subsection{Isotropic Hypercube Linear Bandits}\label{app:ex-hypercube-box}

We consider linear bandits on the Boolean hypercube $\cA = \{-1, +1\}^d$ ($d \ge 1$, $K = 2^d$; cf.\ \citealp{dani2008stochastic,lattimore2020bandit}) under uniform logging $\mu = \unif(\{-1, +1\}^d)$ (so $\EE_{\xb \sim \mu}[\xb\xb^\top] = \Ib_d$ and $\norm{f_{\btheta} - f_{\btheta'}}_\mu = \norm{\btheta - \btheta'}_2$), with coordinate-box parameter set
\begin{align*}
    \Theta \;\coloneqq\; [-b, b]^d \quad \big(b \in (0, 1 / d]\big),
    \qquad
    \cF_\Theta \;\coloneqq\; \big\{f_{\btheta}(\xb) = \dotp{\btheta}{\xb} \,:\, \btheta \in \Theta\big\} \;\subset\; [-1, 1]^{\cA}.
\end{align*}
Whereas Corollary~\ref{thm:tabular-general} applies Theorem~\ref{thm:rank-multiscale} at a single scale ($S = 1$), this example illustrates the multi-scale regime $S = d > 1$: the decision-entropy modulus provides the sharp lower bound, while a $d$-scale coordinate decomposition in Theorem~\ref{thm:rank-multiscale} yields an exact matching upper bound at the same sample size $n$, removing the $\log\log(eK) \asymp \log d$ factor from Theorem~\ref{thm:dem-char}.

\begin{proposition}[Exact Characterization of Isotropic Hypercube Bandits]\label{prop:ex-hypercube-box}
Under the isotropic hypercube linear bandit setting above, for every $n \ge 1$,
\begin{align}\label{eq:hypercube-box-iso}
    \offdec_{1/\sqrt{n}}(\cF_\Theta, \mu) \;\asymp\; d b \;\wedge\; \sqrt{\frac{d}{n}},
    \qquad
    \udec_n(\cF_\Theta, \mu) \;\asymp\; R_n(\cF_\Theta, \mu) \;\asymp\; d b \;\wedge\; \frac{d}{\sqrt{n}}.
\end{align}
\end{proposition}

\begin{proof}
Because $\Theta = [-b, b]^d$ is compact and convex and $|f_{\btheta}(\xb)| \le \norm{\btheta}_1 \le d b \le 1$, the class $\cF_\Theta \subset [-1, 1]^{\cA}$ is nonempty, compact, and convex.

\paragraph{Offline DEC.}
Recall Definition~\ref{def:off-dec}. Fix any center $\bar{\btheta} \in \Theta$ and play $\bar{\xb} \coloneqq \mathrm{sign}(\bar{\btheta}) \in \{-1, +1\}^d$ (with $\mathrm{sign}(0) \coloneqq 1$). For any $\btheta \in \Theta$ with $\norm{f_{\btheta} - f_{\bar{\btheta}}}_\mu = \norm{\btheta - \bar{\btheta}}_2 \le 1/\sqrt{n}$, every coordinate with $\theta_s \bar{x}_s < 0$ satisfies $|\theta_s| \le |\theta_s - \bar{\theta}_s|$ as well as $|\theta_s| \le b$, so Cauchy--Schwarz gives
\begin{align*}
    \subopt(\bar{\xb}; f_{\btheta})
    \;=\; 2\sum_{s : \theta_s \bar{x}_s < 0} |\theta_s|
    \;\le\; (2 d b) \;\wedge\; \big(2\norm{\btheta - \bar{\btheta}}_1\big)
    \;\le\; 2\bigg(d b \;\wedge\; \sqrt{\frac{d}{n}}\bigg).
\end{align*}
Conversely, set $u_0 \coloneqq b \wedge \frac{1}{\sqrt{n d}}$ and take the two models $\btheta_\pm \coloneqq \pm u_0 \mathbf{1} \in \Theta$ centered at $\bar{\btheta} = \zero$. Since $\norm{\btheta_\pm - \zero}_2 = u_0\sqrt{d} \le 1/\sqrt{n}$, both lie in $\cF_{\zero, 1/\sqrt{n}}$, and any policy $\pi \in \Delta(\cA)$ with mean $\bar{\xb} \coloneqq \EE_{\xb \sim \pi}[\xb] \in [-1, 1]^d$ incurs
\begin{align*}
    \max\big\{\subopt(\pi; f_{\btheta_+}),\, \subopt(\pi; f_{\btheta_-})\big\}
    \;=\; u_0\max\big\{d - \dotp{\mathbf{1}}{\bar{\xb}},\, d + \dotp{\mathbf{1}}{\bar{\xb}}\big\}
    \;\ge\; d u_0
    \;=\; d b \;\wedge\; \sqrt{\frac{d}{n}},
\end{align*}
proving $\offdec_{1/\sqrt{n}}(\cF_\Theta, \mu) \asymp d b \wedge \sqrt{d / n}$.

\paragraph{Lower bound on $\udec_n$ and $R_n$.}
Recall from Definitions~\ref{def:decision-entropy} and~\ref{def:dem} (with $c_1 = 12$ and $c_2 = \log\frac{3}{2}$) that $\udec_n(\cF_\Theta, \mu)$ is the supremum of all $t > 0$ admitting $(\bar{\btheta}, r)$ with $\Ent(\cF_{\bar{\btheta}, r}, t) \ge 12 n r^2 \vee \log\frac{3}{2}$. Set
\begin{align*}
    u \;\coloneqq\; b \;\wedge\; \frac{1}{6\sqrt{n}},
    \qquad
    \btheta_{\bm{\omega}} \;\coloneqq\; u\bm{\omega} \;\in\; \Theta \;\;(\bm{\omega} \in \{-1, +1\}^d),
    \qquad
    r \;\coloneqq\; u\sqrt{d},
    \qquad
    t \;\coloneqq\; \frac{d u}{16}.
\end{align*}
Centered at $\bar{\btheta} = \zero$, every corner satisfies $\norm{f_{\btheta_{\bm{\omega}}} - f_{\zero}}_\mu = u\sqrt{d} = r$ and $12 n r^2 = 12 n u^2 d \le \frac{d}{3}$. For any fixed action $\xb \in \{-1, +1\}^d$, we have $\subopt(\xb; f_{\btheta_{\bm{\omega}}}) = u(d - \sum_{s=1}^d \omega_s x_s)$, so under $\bm{\omega} \sim \unif(\{-1, +1\}^d)$ Hoeffding's inequality gives
\begin{align*}
    \PP_{\bm{\omega}}\big(\xb \in G_{f_{\btheta_{\bm{\omega}}}}(t)\big)
    \;=\; \PP_{\bm{\omega}}\Big(\sum_{s=1}^d \omega_s x_s \ge \frac{15}{16}\,d\Big)
    \;\le\; \exp\Big(-\frac{225 d}{512}\Big).
\end{align*}
Averaging over $\xb \sim p$ for any $p \in \Delta(\cA)$ yields $\min_{\bm{\omega}} p(G_{f_{\btheta_{\bm{\omega}}}}(t)) \le \EE_{\bm{\omega}}[p(G_{f_{\btheta_{\bm{\omega}}}}(t))] \le e^{-225 d / 512}$. By Definition~\ref{def:decision-entropy}, because $\frac{225}{512} > \frac{1}{3} \vee \log\frac{3}{2}$,
\begin{align*}
    \Ent(\cF_{\zero, r}, t)
    \;\ge\; \frac{225 d}{512}
    \;\ge\; \frac{d}{3} \;\vee\; \log\frac{3}{2}
    \;\ge\; 12 n r^2 \;\vee\; \log\frac{3}{2}
\end{align*}
for every $d \ge 1$. Definition~\ref{def:dem} and Lemma~\ref{lem:fano-dem-lb} therefore yield
\begin{align}\label{eq:hypercube-dem-lb}
    R_n(\cF_\Theta, \mu)
    \;\ge\; \frac{1}{6}\,\udec_n(\cF_\Theta, \mu)
    \;\ge\; \frac{t}{6}
    \;=\; \frac{d u}{96}
    \;\gtrsim\; d b \;\wedge\; \frac{d}{\sqrt{n}}.
\end{align}

\paragraph{Matching upper bound on $R_n$ and $\udec_n$ via Theorem~\ref{thm:rank-multiscale}.}
Recall from Definition~\ref{def:convex-chain} and Theorem~\ref{thm:rank-multiscale} that whenever every $f \in \cF_\Theta$ admits an $S$-scale affine decomposition $f(\xb) = \Delta_0(f) + \sum_{s=1}^S f_s(\xb)$ with affine $\Delta_0$ and $f \mapsto f_s$, the minimax risk obeys
\begin{align*}
    R_n(\cF_\Theta, \mu) \;\lesssim\; \sum_{s=1}^S \mathfrak{R}_s(n),
    \qquad
    \mathfrak{R}_s(n) \;=\; \max_{\emptyset \ne \cI \subseteq \cG_s} \min_{L \in \cI}\Big(B(L) \;\wedge\; \sigma(L)\sqrt{\log(e|\cI|)}\Big),
\end{align*}
where $\cG_s = \{f \mapsto f_s(\xb) : \xb \in \cA^{\mathrm{opt}}\}$. Since both $\mathbf{1}$ and $\mathbf{1} - 2\eb_s$ lie in $\cA = \{-1, +1\}^d$, each coordinate $\theta_s = \frac{1}{2}(f_{\btheta}(\mathbf{1}) - f_{\btheta}(\mathbf{1} - 2\eb_s))$ is a linear functional of $f_{\btheta} \in \cF_\Theta$. We therefore write the $d$-scale affine decomposition explicitly as
\begin{align*}
    f_{\btheta}(\xb) \;=\; \underbrace{0}_{\Delta_0(f_{\btheta})} + \sum_{s=1}^d \underbrace{\theta_s x_s}_{f_s(\xb)}
    \qquad \big(\xb \in \{-1, +1\}^d\big).
\end{align*}
Every action $\xb \in \cA^{\mathrm{opt}} = \{-1, +1\}^d$ has $x_s \in \{-1, +1\}$, so $\cG_s = \{L_s^+, L_s^-\}$ (with $|\cG_s| = 2$), where $L_s^\pm(f_{\btheta}) \coloneqq \pm \theta_s$. Evaluating $B(L_s^\pm)$ and $\sigma(L_s^\pm)$ directly from Definition~\ref{def:convex-chain}:
\begin{itemize}[leftmargin=*]
    \item Since $\theta_s, \theta'_s \in [-b, b]$, the range is
    \begin{align*}
        B(L_s^\pm) \;=\; \frac{1}{2}\sup_{\btheta, \btheta' \in \Theta} |\theta_s - \theta'_s| \;=\; b.
    \end{align*}
    \item Since $\norm{f_{\btheta} - f_{\btheta'}}_\mu = \norm{\btheta - \btheta'}_2 \ge |\theta_s - \theta'_s|$ for all $\btheta, \btheta' \in \Theta$, with equality at $\btheta = b\eb_s$ and $\btheta' = \zero$, the statistical slope is
    \begin{align*}
        \sigma(L_s^\pm)
        \;=\; \frac{1}{\sqrt{n}}\sup_{\substack{\btheta, \btheta' \in \Theta \\ \norm{f_{\btheta} - f_{\btheta'}}_\mu > 0}} \frac{|\theta_s - \theta'_s|}{\norm{f_{\btheta} - f_{\btheta'}}_\mu}
        \;=\; \frac{1}{\sqrt{n}}.
    \end{align*}
\end{itemize}
Because $|\cG_s| = 2$, the scale-$s$ complexity in~\eqref{eq:rank-complexity} equals
\begin{align*}
    \mathfrak{R}_s(n) \;=\; b \;\wedge\; \sqrt{\frac{\log(2e)}{n}} \;\asymp\; b \;\wedge\; \frac{1}{\sqrt{n}}
    \qquad \text{for every } s \in [d].
\end{align*}
Applying Theorem~\ref{thm:rank-multiscale} therefore yields
\begin{align*}
    R_n(\cF_\Theta, \mu)
    \;\lesssim\; \sum_{s=1}^d \mathfrak{R}_s(n)
    \;\asymp\; d b \;\wedge\; \frac{d}{\sqrt{n}}.
\end{align*}
Combining this with~\eqref{eq:hypercube-dem-lb} and $\udec_n(\cF_\Theta, \mu) \le 6 R_n(\cF_\Theta, \mu)$ (Lemma~\ref{lem:fano-dem-lb}) establishes~\eqref{eq:hypercube-box-iso}.
\end{proof}

\subsection{Linear Bandits on the Unit Sphere: Exact Spectral Characterization}\label{app:ex-linear-sphere}

We consider linear bandits on any compact action space $\cA$ satisfying $\mathbb{S}^{d-1} \subseteq \cA \subseteq \mathbb{B}_2^d$ ($d \ge 1$, e.g., $\cA = \mathbb{S}^{d-1}$ or $\cA = \mathbb{B}_2^d$, a compact metric action space as in Remark~\ref{rem:infinite-actions}; cf.\ \citealp{dani2008stochastic,abbasi2011improved,li2022pessimism}), with parameter ball $b\mathbb{B}_2^d$ ($b \in (0, 1]$), reward class
\begin{align*}
    \cF_{\mathrm{lin}} \;\coloneqq\; \big\{f_{\btheta}(\xb) = \dotp{\btheta}{\xb} \,:\, \btheta \in b\mathbb{B}_2^d\big\},
\end{align*}
and any Borel logging policy $\mu \in \Delta(\cA)$ whose second-moment matrix $\bSigma \coloneqq \EE_{X \sim \mu}[X X^\top]$ is positive definite with eigenvalues $0 < \lambda_1 \le \lambda_2 \le \dots \le \lambda_d$. Define the three spectral quantities
\begin{align}\label{eq:spectral-quantities}
    D_{\bSigma} \;\coloneqq\; \frac{1}{\lambda_1},
    \qquad
    W_{\bSigma} \;\coloneqq\; \max_{k \in [d]} \frac{k}{\lambda_k},
    \qquad
    T_{\bSigma} \;\coloneqq\; \sum_{i=1}^d \frac{1}{\lambda_i} \;=\; \operatorname{tr}(\bSigma^{-1}),
\end{align}
which obey $D_{\bSigma} \le W_{\bSigma} \le T_{\bSigma} \le h_d W_{\bSigma}$ (where $h_d \coloneqq \sum_{i=1}^d 1/i$).

\begin{proposition}[Three-Level Spectral Characterization of Linear Bandits on $\mathbb{S}^{d-1}$]\label{prop:ex-linear-sphere}
Under the spherical linear bandit setting above ($\mathbb{S}^{d-1} \subseteq \cA \subseteq \mathbb{B}_2^d$, $d \ge 1$), for every $n \ge 1$, with universal constants independent of $\bSigma$,
\begin{align}\label{eq:ex-linear-general}
    \offdec_{1/\sqrt{n}}(\cF_{\mathrm{lin}}, \mu) \;=\; b \wedge \sqrt{\frac{D_{\bSigma}}{n}},
    \quad
    \udec_n(\cF_{\mathrm{lin}}, \mu) \;\asymp\; b \wedge \sqrt{\frac{W_{\bSigma}}{n}},
    \quad
    R_n(\cF_{\mathrm{lin}}, \mu) \;\asymp\; b \wedge \sqrt{\frac{T_{\bSigma}}{n}}.
\end{align}
In particular, for any isotropic logging policy ($\bSigma = \frac{1}{d}\Ib_d$, e.g., $\mu = \unif(\mathbb{S}^{d-1})$), $\offdec_{1/\sqrt{n}} = b \wedge \sqrt{d / n}$ while $\udec_n \asymp R_n \asymp b \wedge d / \sqrt{n}$.
\end{proposition}

\begin{proof}
Let $\bSigma = \sum_{i=1}^d \lambda_i \vb_i \vb_i^\top$ with orthonormal eigenvectors $\vb_1, \dots, \vb_d$ and eigenvalues $0 < \lambda_1 \le \dots \le \lambda_d$. For all $\btheta, \bar{\btheta} \in b\mathbb{B}_2^d$, we have $\norm{f_{\btheta} - f_{\bar{\btheta}}}_\mu = \norm{\btheta - \bar{\btheta}}_{\bSigma}$. Because $\mathbb{S}^{d-1} \subseteq \cA \subseteq \mathbb{B}_2^d$, every nonzero $\btheta$ with $\hat{\btheta} \coloneqq \btheta / \norm{\btheta}_2 \in \mathbb{S}^{d-1}$ satisfies $f_{\btheta}^\star = \norm{\btheta}_2$ and (using $\norm{\xb}_2 \le 1$, with equality on $\mathbb{S}^{d-1}$)
\begin{align}\label{eq:sphere-subopt-exact}
    \subopt(\xb; f_{\btheta})
    \;=\; \norm{\btheta}_2 - \dotp{\btheta}{\xb}
    \;\ge\; \frac{\norm{\btheta}_2}{2}\norm{\xb - \hat{\btheta}}_2^2
    \qquad \text{for all } \xb \in \cA.
\end{align}

\paragraph{Exact offline DEC.}
Recall from Definition~\ref{def:off-dec} that at radius $r \ge 0$ and center $\bar{\btheta} \in b\mathbb{B}_2^d$,
\begin{align*}
    \offdec_r(\bar{\btheta}; \cF_{\mathrm{lin}}, \mu)
    \;=\; \inf_{\pi \in \Delta(\cA)} \sup_{\btheta \in \Theta_{\bar{\btheta}, r}} \big(\norm{\btheta}_2 - \dotp{\btheta}{\EE_{\xb \sim \pi}[\xb]}\big),
\end{align*}
where $\Theta_{\bar{\btheta}, r} \coloneqq \{\btheta \in b\mathbb{B}_2^d : \norm{\btheta - \bar{\btheta}}_{\bSigma} \le r\}$. As $\pi$ ranges over $\Delta(\cA)$, its mean $\yb \coloneqq \EE_{\xb \sim \pi}[\xb]$ ranges over $\conv(\cA) = \mathbb{B}_2^d$. Applying Sion's minimax theorem (Lemma~\ref{lem:sion}) on $\mathbb{B}_2^d \times \Delta_{\mathrm{fin}}(\Theta_{\bar{\btheta}, r})$ therefore yields
\begin{align*}
    \offdec_r(\bar{\btheta}; \cF_{\mathrm{lin}}, \mu)
    &\;=\; \inf_{\yb \in \mathbb{B}_2^d} \sup_{\nu \in \Delta_{\mathrm{fin}}(\Theta_{\bar{\btheta}, r})} \big(\EE_\nu\norm{\btheta}_2 - \dotp{\EE_\nu\btheta}{\yb}\big) \\
    &\;=\; \sup_{\nu \in \Delta_{\mathrm{fin}}(\Theta_{\bar{\btheta}, r})} \big(\EE_\nu\norm{\btheta}_2 - \norm{\EE_\nu\btheta}_2\big).
\end{align*}
For any prior $\nu \in \Delta_{\mathrm{fin}}(\Theta_{\bar{\btheta}, r})$, writing $\mb \coloneqq \EE_\nu\btheta$, the triangle inequality, Jensen's inequality, and the variance-minimizing property of the mean give
\begin{align*}
    \EE_\nu\norm{\btheta}_2 - \norm{\mb}_2
    \;\le\; \EE_\nu\norm{\btheta - \mb}_2
    \;\le\; \sqrt{\EE_\nu\norm{\btheta - \mb}_2^2}
    \;\le\; \sqrt{\EE_\nu\norm{\btheta - \bar{\btheta}}_2^2}
    \;\le\; \frac{r}{\sqrt{\lambda_1}},
\end{align*}
where the last inequality uses $\norm{\btheta - \bar{\btheta}}_2^2 \le \lambda_1^{-1}\norm{\btheta - \bar{\btheta}}_{\bSigma}^2 \le r^2 / \lambda_1$. Clearly $\EE_\nu\norm{\btheta}_2 - \norm{\mb}_2 \le b$ as well. Conversely, at center $\bar{\btheta} = \zero$, the two models $\btheta_\pm \coloneqq \pm(b \wedge r / \sqrt{\lambda_1})\vb_1$ lie in $\Theta_{\zero, r}$ (since $\norm{\btheta_\pm}_{\bSigma} = \sqrt{\lambda_1}\norm{\btheta_\pm}_2 \le r$), and the uniform prior $\nu = \frac{1}{2}(\delta_{\btheta_+} + \delta_{\btheta_-})$ has $\EE_\nu\btheta = \zero$ and value $\EE_\nu\norm{\btheta}_2 = b \wedge r / \sqrt{\lambda_1}$. Taking $r = 1/\sqrt{n}$ establishes $\offdec_{1/\sqrt{n}}(\cF_{\mathrm{lin}}, \mu) = b \wedge \sqrt{D_{\bSigma} / n}$.

\paragraph{Exact DEM.}
Recall from Definitions~\ref{def:decision-entropy} and~\ref{def:dem} (with $c_1 = 12$ and $c_2 = \log\frac{3}{2}$) that $\udec_n(\cF_{\mathrm{lin}}, \mu)$ is the supremum of all $t > 0$ admitting $(\bar{\btheta}, r)$ with $\Ent(\cF_{\bar{\btheta}, r}, t) \ge 12 n r^2 \vee \log\frac{3}{2}$, where $\cF_{\bar{\btheta}, r} = \{f_{\btheta} : \btheta \in \Theta_{\bar{\btheta}, r}\}$.

For the lower bound, fix center $\bar{\btheta} = \zero$:
\begin{itemize}[leftmargin=*]
    \item \emph{Case $k \in \{1, 2, 3\}$:} Take $\btheta_\pm \coloneqq \pm u\vb_1$ with $u \coloneqq b \wedge \sqrt{\frac{\log 2}{12 n \lambda_1}}$ and $r \coloneqq u\sqrt{\lambda_1}$, so that $12 n r^2 \le \log 2$. For every $\xb \in \cA$, $\subopt(\xb; f_{\btheta_+}) + \subopt(\xb; f_{\btheta_-}) = 2 u$, so the sets $G_{f_{\btheta_+}}(u/2)$ and $G_{f_{\btheta_-}}(u/2)$ are disjoint. Hence $\Ent(\cF_{\zero, r}, u/2) \ge \log 2 \ge 12 n r^2 \vee \log\frac{3}{2}$, yielding $\udec_n(\cF_{\mathrm{lin}}, \mu) \ge u / 2 \gtrsim b \wedge (n\lambda_1)^{-1/2}$. Because $\lambda_1 \le \lambda_2 \le \lambda_3$, this also satisfies $\udec_n(\cF_{\mathrm{lin}}, \mu) \gtrsim b \wedge \sqrt{k / (n\lambda_k)}$ for $k \in \{1, 2, 3\} \cap [d]$.
    \item \emph{Case $k \in \{4, \dots, d\}$:} Let $V_k \coloneqq \operatorname{span}\{\vb_1, \dots, \vb_k\}$, on which $\norm{\btheta}_{\bSigma} \le \sqrt{\lambda_k}\norm{\btheta}_2$. For $\bm{\xi}, \bm{\xi}' \in \{-1, +1\}^k$, the unit vectors $\wb = \frac{1}{\sqrt{k}}\sum_{i=1}^k \xi_i \vb_i$ and $\wb' = \frac{1}{\sqrt{k}}\sum_{i=1}^k \xi'_i \vb_i$ in $\mathbb{S}^{d-1} \cap V_k$ satisfy $\norm{\wb - \wb'}_2 < 1$ if and only if the Hamming distance $d_H(\bm{\xi}, \bm{\xi}') < k / 4$. Under $\bm{\xi}' \sim \unif(\{-1, +1\}^k)$, Hoeffding's inequality gives $\PP(d_H(\bm{\xi}, \bm{\xi}') < k / 4) \le e^{-k/8}$, so a maximal $1$-packing $\cW \subset \frac{1}{\sqrt{k}}\{-1, +1\}^k$ (embedded in $V_k$) has size $|\cW| \ge e^{k/8}$. Set
    \begin{align*}
        u \;\coloneqq\; b \;\wedge\; \sqrt{\frac{k}{96 n \lambda_k}},
        \qquad
        \btheta_{\wb} \;\coloneqq\; u\wb \;\;(\wb \in \cW),
        \qquad
        r \;\coloneqq\; u\sqrt{\lambda_k},
        \qquad
        t \;\coloneqq\; \frac{u}{16}.
    \end{align*}
    Then $\btheta_{\wb} \in \Theta_{\zero, r}$ with $12 n r^2 \le \frac{k}{8}$. By~\eqref{eq:sphere-subopt-exact}, any $\xb \in G_{f_{\btheta_{\wb}}}(u/16)$ obeys $\norm{\xb - \wb}_2 \le 1/\sqrt{8} < 1/2$, so $\norm{\wb - \wb'}_2 \ge 1$ ensures that $\{G_{f_{\btheta_{\wb}}}(t)\}_{\wb \in \cW}$ are pairwise disjoint. Because $k \ge 4$,
    \begin{align*}
        \Ent(\cF_{\zero, r}, t)
        \;\ge\; \log|\cW|
        \;\ge\; \frac{k}{8}
        \;\ge\; 12 n r^2 \;\vee\; \log\frac{3}{2},
    \end{align*}
    giving $\udec_n(\cF_{\mathrm{lin}}, \mu) \ge t = u / 16 \gtrsim b \wedge \sqrt{k / (n\lambda_k)}$.
\end{itemize}
Maximizing over $k \in [d]$ establishes $\udec_n(\cF_{\mathrm{lin}}, \mu) \gtrsim b \wedge \sqrt{W_{\bSigma} / n}$.

For the upper bound on $\udec_n$, fix any admissible $(\bar{\btheta}, r, t)$ satisfying
\begin{align*}
    \Ent(\cF_{\bar{\btheta}, r}, t) \;\ge\; 12 n r^2 \;\vee\; \log\frac{3}{2}.
\end{align*}
First, every $f_{\btheta} \in \cF_{\mathrm{lin}}$ takes values in $[-b, b]$, so every action has suboptimality at most $2b$; hence $t \le 2b$ (otherwise $G_{f_{\btheta}}(t) = \cA$ for all $\btheta$, giving $\Ent(\cF_{\bar{\btheta}, r}, t) = 0$). Second, we must have $r > 0$, because $\bSigma \succ 0$ implies $\Theta_{\bar{\btheta}, 0} = \{\bar{\btheta}\}$, which is a singleton and likewise gives $\Ent = 0 < \log\frac{3}{2}$.

Next, we upper-bound $\Ent(\cF_{\bar{\btheta}, r}, t)$ via a Euclidean cover of the local parameter set. Observe that
\begin{align*}
    \Theta_{\bar{\btheta}, r} \;\subseteq\; \bar{\btheta} + E_r,
    \qquad
    E_r \;\coloneqq\; \big\{\zb \in \RR^d \,:\, \norm{\zb}_{\bSigma} \le r\big\}.
\end{align*}
Let $\cN \subset \RR^d$ be a minimal Euclidean $(t / 2)$-cover of the shifted ellipsoid $\bar{\btheta} + E_r$; by translation invariance of $\norm{\cdot}_2$, its cardinality is $|\cN| = N(E_r, \norm{\cdot}_2, t / 2)$. For each cover point $\btheta' \in \cN$, choose a maximizer $\xb^\star(\btheta') \in \argmax_{\xb \in \mathbb{S}^{d-1}} \dotp{\btheta'}{\xb}$. For any $\btheta \in \Theta_{\bar{\btheta}, r}$, pick $\btheta' \in \cN$ with $\norm{\btheta - \btheta'}_2 \le t / 2$ and let $\xb^\star(\btheta) \in \argmax_{\xb \in \mathbb{S}^{d-1}} \dotp{\btheta}{\xb}$; then
\begin{align*}
    \subopt\big(\xb^\star(\btheta'); f_{\btheta}\big)
    &\;=\; \dotp{\btheta}{\xb^\star(\btheta) - \xb^\star(\btheta')} \\
    &\;=\; \dotp{\btheta - \btheta'}{\xb^\star(\btheta) - \xb^\star(\btheta')} + \underbrace{\dotp{\btheta'}{\xb^\star(\btheta) - \xb^\star(\btheta')}}_{\le\, 0} \\
    &\;\le\; \norm{\btheta - \btheta'}_2\norm{\xb^\star(\btheta) - \xb^\star(\btheta')}_2
    \;\le\; 2\norm{\btheta - \btheta'}_2
    \;\le\; t,
\end{align*}
where the penultimate inequality uses $\norm{\xb^\star(\btheta) - \xb^\star(\btheta')}_2 \le 2$ on $\mathbb{S}^{d-1}$. Hence $\xb^\star(\btheta') \in G_{f_{\btheta}}(t)$. Placing the uniform distribution $p \in \Delta(\mathbb{S}^{d-1})$ on the finite action set $\{\xb^\star(\btheta') : \btheta' \in \cN\}$ therefore ensures $p(G_{f_{\btheta}}(t)) \ge 1 / |\cN|$ simultaneously for all $\btheta \in \Theta_{\bar{\btheta}, r}$, so Definition~\ref{def:decision-entropy} yields
\begin{align*}
    \Ent(\cF_{\bar{\btheta}, r}, t)
    \;\le\; \log|\cN|
    \;=\; \log N(E_r, \norm{\cdot}_2, t / 2).
\end{align*}
To bound the Euclidean covering number of the ellipsoid $E_r$, we use the following weak spectral bound (proved immediately after this proposition).

\begin{lemma}[Weak Spectral Ellipsoid Entropy Bound]\label{lem:ellipsoid-entropy}
Let $\bSigma \succ 0$ have eigenvalues $0 < \lambda_1 \le \dots \le \lambda_d$ and let $E_r \coloneqq \{\zb \in \RR^d : \norm{\zb}_{\bSigma} \le r\}$. For every $r, u > 0$, the Euclidean $u$-covering number of $E_r$ satisfies
\begin{align}\label{eq:ellipsoid-entropy}
    \log N(E_r, \norm{\cdot}_2, u) \;\le\; \frac{18 W_{\bSigma} r^2}{u^2}.
\end{align}
\end{lemma}

Applying Lemma~\ref{lem:ellipsoid-entropy} at $u = t / 2$ yields
\begin{align*}
    12 n r^2
    \;\le\; \Ent(\cF_{\bar{\btheta}, r}, t)
    \;\le\; \log N(E_r, \norm{\cdot}_2, t / 2)
    \;\le\; \frac{72 W_{\bSigma} r^2}{t^2}.
\end{align*}
Cancelling $r^2 > 0$ gives $t \le \sqrt{6 W_{\bSigma} / n}$. Combining this with $t \le 2b$ and taking the supremum over all admissible $(\bar{\btheta}, r, t)$ proves $\udec_n(\cF_{\mathrm{lin}}, \mu) \le 2b \wedge \sqrt{6 W_{\bSigma} / n}$, establishing the DEM characterization in~\eqref{eq:ex-linear-general}.

\paragraph{Exact minimax risk.}
For the upper bound, playing any fixed action incurs suboptimality at most $2b$. Alternatively, define the unbiased estimator $\tilde{\btheta} \coloneqq \frac{1}{n}\bSigma^{-1}\sum_{t=1}^n Y_t X_t$ and play $\hat{\xb} \in \argmax_{\xb \in \mathbb{S}^{d-1}} \dotp{\tilde{\btheta}}{\xb}$. Writing $\theta_i \coloneqq \dotp{\btheta}{\vb_i}$ and $Z_{t, i} \coloneqq \dotp{X_t}{\vb_i}$, we have $\EE[Y_t Z_{t, i}] = \lambda_i \theta_i$, $\EE[Z_{t, i}^2] = \lambda_i$, and $\EE[Y_t^2 \given X_t] = \dotp{\btheta}{X_t}^2 + 1 \le 2$, whence
\begin{align}\label{eq:unbiased-mse}
    \EE\norm{\tilde{\btheta} - \btheta}_2^2
    \;=\; \sum_{i=1}^d \frac{\operatorname{Var}(Y_1 Z_{1, i})}{n\lambda_i^2}
    \;\le\; \sum_{i=1}^d \frac{2\,\EE[Z_{1, i}^2]}{n\lambda_i^2}
    \;=\; \frac{2 T_{\bSigma}}{n}.
\end{align}
Because $\subopt(\hat{\xb}; f_{\btheta}) \le 2\norm{\btheta - \tilde{\btheta}}_2$, Jensen's inequality gives $R_n(\cF_{\mathrm{lin}}, \mu) \le 2b \wedge 2\sqrt{2 T_{\bSigma} / n}$.

For the matching lower bound, use an anisotropic Assouad construction across all $d$ eigendirections simultaneously. Set
\begin{align*}
    a \;\coloneqq\; \frac{1}{2}\bigg(\frac{b}{\sqrt{T_{\bSigma}}} \;\wedge\; \frac{1}{\sqrt{n}}\bigg),
    \qquad
    \delta_i \;\coloneqq\; \frac{a}{\sqrt{\lambda_i}} \;\;(i \in [d]),
    \qquad
    \btheta_{\bm{\omega}} \;\coloneqq\; \sum_{i=1}^d \omega_i \delta_i \vb_i
    \;\;(\bm{\omega} \in \{-1, +1\}^d).
\end{align*}
Every $\btheta_{\bm{\omega}}$ has identical Euclidean norm $\rho \coloneqq (\sum_{i=1}^d \delta_i^2)^{1/2} = \frac{1}{2}(b \wedge \sqrt{T_{\bSigma} / n}) \le b$, and neighboring models differing at coordinate $i$ obey $\btheta_{\bm{\omega}} - \btheta_{\bm{\omega}^{\oplus i}} = 2\omega_i \delta_i \vb_i$, so~\eqref{eq:gaussian-kl-exact} gives
\begin{align*}
    \kl{P_{f_{\btheta_{\bm{\omega}}}}^{\otimes n}}{P_{f_{\btheta_{\bm{\omega}^{\oplus i}}}}^{\otimes n}}
    \;=\; \frac{n}{2}\norm{\btheta_{\bm{\omega}} - \btheta_{\bm{\omega}^{\oplus i}}}_{\bSigma}^2
    \;=\; 2 n \lambda_i \delta_i^2
    \;=\; 2 n a^2
    \;\le\; \frac{1}{2}.
\end{align*}
For any action $\xb \in \cA$ with $x_i \coloneqq \dotp{\xb}{\vb_i}$, \eqref{eq:sphere-subopt-exact} gives (with $\mathrm{sign}(0) \coloneqq +1$)
\begin{align*}
    \subopt(\xb; f_{\btheta_{\bm{\omega}}})
    \;\ge\; \frac{\rho}{2}\sum_{i=1}^d \Big(x_i - \frac{\omega_i \delta_i}{\rho}\Big)^2
    \;\ge\; \frac{1}{2\rho}\sum_{i=1}^d \delta_i^2\,\ind\{\mathrm{sign}(x_i) \ne \omega_i\}.
\end{align*}
For any offline algorithm outputting $\hat{\pi}(\cD) \in \Delta(\cA)$, write $p_i(\cD, \omega_i) \coloneqq \PP_{\hat{X} \sim \hat{\pi}(\cD)}(\mathrm{sign}(\dotp{\hat{X}}{\vb_i}) \ne \omega_i) \in [0, 1]$ (which obeys $p_i(\cD, \omega_i) + p_i(\cD, -\omega_i) = 1$) and $P_{\bm{\omega}}^{\otimes n} \coloneqq P_{f_{\btheta_{\bm{\omega}}}}^{\otimes n}$. Under $\bm{\omega} \sim \unif(\{-1, +1\}^d)$, pairing $\bm{\omega}$ with $\bm{\omega}^{\oplus i}$ at each coordinate $i \in [d]$ and applying Lemma~\ref{lem:bh} yields
\begin{align*}
    \EE_{\bm{\omega}}\EE_{P_{\bm{\omega}}^{\otimes n}}\big[\subopt(\hat{\pi}(\cD); f_{\btheta_{\bm{\omega}}})\big]
    &\;\ge\; \frac{1}{4\rho}\sum_{i=1}^d \delta_i^2\,\EE_{\bm{\omega}}\Big[\EE_{P_{\bm{\omega}}^{\otimes n}}\big[p_i(\cD, \omega_i)\big] + \EE_{P_{\bm{\omega}^{\oplus i}}^{\otimes n}}\big[1 - p_i(\cD, \omega_i)\big]\Big] \\
    &\;\ge\; \frac{1}{4\rho}\sum_{i=1}^d \delta_i^2\,\EE_{\bm{\omega}}\Big[1 - \tv{P_{\bm{\omega}}^{\otimes n}}{P_{\bm{\omega}^{\oplus i}}^{\otimes n}}\Big] \\
    &\;\ge\; \frac{e^{-1/2}}{8\rho}\sum_{i=1}^d \delta_i^2
    \;=\; \frac{e^{-1/2}}{8}\,\rho
    \;\asymp\; b \;\wedge\; \sqrt{\frac{T_{\bSigma}}{n}},
\end{align*}
completing the proof of~\eqref{eq:ex-linear-general}.
\end{proof}

\begin{proof}[Proof of Lemma~\ref{lem:ellipsoid-entropy}]
Working in an orthonormal eigenbasis of $\bSigma$ (which preserves $\norm{\cdot}_2$), we may assume $\bSigma = \mathrm{diag}(\lambda_1, \dots, \lambda_d)$ so that $E_r = \{\zb \in \RR^d : \sum_{i=1}^d \lambda_i z_i^2 \le r^2\}$. The descending semiaxes $a_i \coloneqq r / \sqrt{\lambda_i}$ obey $a_i \le r\sqrt{W_{\bSigma} / i}$. Let $m \in \{0, \dots, d\}$ be the number of axes with $a_i > u / 2$, so that $a_i \le u / 2$ for all $i > m$. For every $\zb \in E_r$, the trailing coordinates satisfy (vacuously $0$ when $m = d$)
\begin{align*}
    \sum_{i=m+1}^d z_i^2
    \;\le\; \frac{1}{\lambda_{m+1}}\sum_{i=m+1}^d \lambda_i z_i^2
    \;\le\; a_{m+1}^2
    \;\le\; \frac{u^2}{4}.
\end{align*}
If $m = 0$, the origin alone is a $(u / 2)$-cover of $E_r$, giving $\log N(E_r, \norm{\cdot}_2, u) = 0$.

Assume $m \ge 1$ and define the projected ellipsoid $E_r^{(m)} \coloneqq \{\zb \in \RR^m : \sum_{i=1}^m (z_i / a_i)^2 \le 1\}$. Let $\cN_m \subset E_r^{(m)}$ be a maximal $(u / 2)$-packing of $E_r^{(m)}$ in Euclidean norm. Then $\cN_m$ is a $(u / 2)$-cover of $E_r^{(m)}$; padding each point of $\cN_m$ with $d - m$ zeros gives a cover of $E_r$ at Euclidean radius $\sqrt{(u/2)^2 + (u/2)^2} = u/\sqrt{2} < u$, so $N(E_r, \norm{\cdot}_2, u) \le |\cN_m|$. Moreover, every $\wb \in \frac{u}{4}\mathbb{B}_2^m$ satisfies $\sum_{i=1}^m (w_i / a_i)^2 \le \frac{4}{u^2}\norm{\wb}_2^2 \le \frac{1}{4}$ (since $a_i > u/2$ for $i \le m$), hence $\wb \in \frac{1}{2} E_r^{(m)}$ and $E_r^{(m)} + \frac{u}{4}\mathbb{B}_2^m \subseteq \frac{3}{2} E_r^{(m)}$. Because the Euclidean $(u/4)$-balls centered at $\cN_m$ are pairwise disjoint and contained in $\frac{3}{2} E_r^{(m)}$, comparing $m$-dimensional volumes yields
\begin{align*}
    N(E_r, \norm{\cdot}_2, u)
    \;\le\; |\cN_m|
    \;\le\; \prod_{i=1}^m \frac{\frac{3}{2} a_i}{u / 4}
    \;=\; \prod_{i=1}^m \frac{6 a_i}{u}
    \;\le\; \frac{(6 r \sqrt{W_{\bSigma}} / u)^m}{\sqrt{m!}}
    \;\le\; \bigg(\frac{6\sqrt{e}\,r\sqrt{W_{\bSigma}}}{u\sqrt{m}}\bigg)^m,
\end{align*}
where the last step uses $m! \ge (m / e)^m$. Taking logarithms and applying $\sup_{m > 0} \frac{m}{2}\log(A / m) = A / (2e)$ at $A = 36 e W_{\bSigma} r^2 / u^2$ proves~\eqref{eq:ellipsoid-entropy}.
\end{proof}

Note that on $\mathbb{S}^{d-1}$, a Euclidean $\sqrt{2\epsilon / b}$-net of $\mathbb{S}^{d-1}$ covers every $G_{f_{\btheta}}(\epsilon)$ via~\eqref{eq:sphere-subopt-exact}, giving $\Ent(\cF_{\mathrm{lin}}, \epsilon) \lesssim d\log(e + b / \epsilon)$ for all $\epsilon > 0$. Thus Remark~\ref{rem:infinite-actions} applies with $L_n = \log(e + \Ent(\cF_{\mathrm{lin}}, 2\,\udec_n)) \lesssim \log(ed) + \log\log(e + b\sqrt{n})$, which is $O(\log(ed))$ whenever $n \le \exp(d^C)$ for any fixed constant $C > 0$.

\subsection{Parametric Quadratic Concave Bandits: Exact Spectral Characterization}\label{app:ex-quadratic}

We next consider strongly concave quadratic rewards on the closed Euclidean unit ball $\cA = \mathbb{B}_2^d$ ($d \ge 2$, again a compact metric action space as in Remark~\ref{rem:infinite-actions}; cf.\ \citealp{shamir2013complexity}), with curvature $\alpha \in (0, 1]$, parameter radius $b \in (0, \alpha / 2]$, and compact convex reward class
\begin{align*}
    \cF_{\mathrm{quad}} \;\coloneqq\; \big\{f_{\btheta} \,:\, \btheta \in b\mathbb{B}_2^d\big\},
    \qquad
    f_{\btheta}(\xb) \;\coloneqq\; -\frac{\alpha}{2}\norm{\xb}_2^2 + \dotp{\btheta}{\xb}.
\end{align*}
Let $\mu \in \Delta(\mathbb{B}_2^d)$ be any Borel logging policy with positive-definite covariance $\bSigma \coloneqq \EE_{X \sim \mu}[X X^\top]$ having eigenvalues $0 < \lambda_1 \le \lambda_2 \le \dots \le \lambda_d$ and spectral quantities $D_{\bSigma}, W_{\bSigma}, T_{\bSigma}$ as in~\eqref{eq:spectral-quantities}. The same spectral hierarchy now yields fast $O(1/n)$ rates.

\begin{proposition}[Three-Level Spectral Characterization Under Quadratic Curvature]\label{prop:ex-quadratic}
Under the quadratic concave bandit setting above, for every $n \ge 1$, with universal constants independent of $\bSigma$ and $\alpha$,
\begin{align}\label{eq:ex-quadratic-general}
    \offdec_{1/\sqrt{n}}(\cF_{\mathrm{quad}}, \mu) &\;=\; \frac{1}{2\alpha}\Big(b^2 \wedge \frac{D_{\bSigma}}{n}\Big), \nonumber\\
    \udec_n(\cF_{\mathrm{quad}}, \mu) &\;\asymp\; \frac{1}{\alpha}\Big(b^2 \wedge \frac{W_{\bSigma}}{n}\Big),
    \qquad
    R_n(\cF_{\mathrm{quad}}, \mu) \;\asymp\; \frac{1}{\alpha}\Big(b^2 \wedge \frac{T_{\bSigma}}{n}\Big).
\end{align}
In particular:
\begin{itemize}[leftmargin=*]
    \item \emph{(Isotropic $\bSigma = \frac{1}{d}\Ib_d$)} $\offdec_{1/\sqrt{n}} = \frac{1}{2\alpha}(b^2 \wedge \frac{d}{n})$ while $\udec_n \asymp R_n \asymp \frac{1}{\alpha}(b^2 \wedge \frac{d^2}{n})$ (a factor-of-$d$ DEC--DEM separation).
    \item \emph{(Harmonic spectrum $\lambda_i = \frac{2i}{d(d+1)}$, realized by $\mu(\eb_i) = \lambda_i$)} $D_{\bSigma} \asymp W_{\bSigma} \asymp d^2$ while $T_{\bSigma} \asymp d^2\log d$, yielding $\offdec_{1/\sqrt{n}} \asymp \udec_n \asymp \frac{d^2}{\alpha n}$ whereas $R_n \asymp \frac{d^2\log d}{\alpha n}$ in the unsaturated regime.
\end{itemize}
\end{proposition}

\begin{proof}
Let $\bSigma = \sum_{i=1}^d \lambda_i \vb_i \vb_i^\top$ with orthonormal eigenvectors $\vb_1, \dots, \vb_d$. Because $b \le \alpha / 2 \le \frac{1}{2}$, every $\btheta \in b\mathbb{B}_2^d$ and $\xb \in \mathbb{B}_2^d$ satisfy $|f_{\btheta}(\xb)| \le \frac{\alpha}{2} + b \le \alpha \le 1$. Completing the square gives $f_{\btheta}(\xb) = \frac{\norm{\btheta}_2^2}{2\alpha} - \frac{\alpha}{2}\norm{\xb - \btheta / \alpha}_2^2$; since $\btheta / \alpha \in \frac{1}{2}\mathbb{B}_2^d \subset \mathbb{B}_2^d$, the maximizer is $\xb^\star(\btheta) = \btheta / \alpha$, and
\begin{align}\label{eq:quad-subopt-exact}
    \subopt(\xb; f_{\btheta})
    \;=\; \frac{\alpha}{2}\Big\|\xb - \frac{\btheta}{\alpha}\Big\|_2^2
    \qquad \text{for all } \xb \in \mathbb{B}_2^d,\; \btheta \in b\mathbb{B}_2^d.
\end{align}
Moreover, the common term $-\frac{\alpha}{2}\norm{\xb}_2^2$ cancels in differences, so $\norm{f_{\btheta} - f_{\bar{\btheta}}}_\mu = \norm{\btheta - \bar{\btheta}}_{\bSigma}$ (cf.\ \citealp[Section~2.2, Corollary~1]{pathak2024noisy} for related minimax recovery under random linear observations and squared parameter loss).

\paragraph{Exact offline DEC.}
Recall from Definition~\ref{def:off-dec} that at radius $r \ge 0$ and center $\bar{\btheta} \in b\mathbb{B}_2^d$,
\begin{align*}
    \offdec_r(\bar{\btheta}; \cF_{\mathrm{quad}}, \mu)
    \;=\; \inf_{\pi \in \Delta(\mathbb{B}_2^d)} \sup_{\btheta \in \Theta_{\bar{\btheta}, r}} \EE_{\xb \sim \pi}\big[\subopt(\xb; f_{\btheta})\big],
\end{align*}
where $\Theta_{\bar{\btheta}, r} \coloneqq \{\btheta \in b\mathbb{B}_2^d : \norm{\btheta - \bar{\btheta}}_{\bSigma} \le r\}$. Playing the deterministic action $\bar{\btheta} / \alpha \in \frac{1}{2}\mathbb{B}_2^d$ yields, for every $\btheta \in \Theta_{\bar{\btheta}, r}$,
\begin{align*}
    \subopt\Big(\frac{\bar{\btheta}}{\alpha}; f_{\btheta}\Big)
    \;=\; \frac{1}{2\alpha}\norm{\btheta - \bar{\btheta}}_2^2
    \;\le\; \frac{1}{2\alpha\lambda_1}\norm{\btheta - \bar{\btheta}}_{\bSigma}^2
    \;\le\; \frac{r^2}{2\alpha\lambda_1},
\end{align*}
while playing $\zero \in \mathbb{B}_2^d$ yields $\subopt(\zero; f_{\btheta}) = \frac{\norm{\btheta}_2^2}{2\alpha} \le \frac{b^2}{2\alpha}$. Hence $\offdec_r(\cF_{\mathrm{quad}}, \mu) \le \frac{1}{2\alpha}(b^2 \wedge r^2 / \lambda_1)$.

For the matching lower bound, take center $\bar{\btheta} = \zero$ and the two models $\btheta_\pm \coloneqq \pm u_0 \vb_1 \in \Theta_{\zero, r}$, where $u_0 \coloneqq b \wedge (r / \sqrt{\lambda_1})$. By~\eqref{eq:quad-subopt-exact} and the parallelogram identity, every $\xb \in \mathbb{B}_2^d$ satisfies
\begin{align*}
    \frac{1}{2}\big(\subopt(\xb; f_{\btheta_+}) + \subopt(\xb; f_{\btheta_-})\big)
    \;=\; \frac{\alpha}{4}\bigg(\Big\|\xb - \frac{\btheta_+}{\alpha}\Big\|_2^2 + \Big\|\xb + \frac{\btheta_+}{\alpha}\Big\|_2^2\bigg)
    \;=\; \frac{\alpha}{2}\norm{\xb}_2^2 + \frac{u_0^2}{2\alpha}
    \;\ge\; \frac{u_0^2}{2\alpha}.
\end{align*}
Averaging over $\xb \sim \pi$ shows that every $\pi \in \Delta(\mathbb{B}_2^d)$ incurs $\max\{\subopt(\pi; f_{\btheta_+}), \subopt(\pi; f_{\btheta_-})\} \ge \frac{u_0^2}{2\alpha}$. Setting $r = 1/\sqrt{n}$ establishes $\offdec_{1/\sqrt{n}}(\cF_{\mathrm{quad}}, \mu) = \frac{1}{2\alpha}(b^2 \wedge D_{\bSigma} / n)$.

\paragraph{Exact DEM.}
Recall from Definitions~\ref{def:decision-entropy} and~\ref{def:dem} (with $c_1 = 12$ and $c_2 = \log\frac{3}{2}$) that $\udec_n(\cF_{\mathrm{quad}}, \mu)$ is the supremum of all $t > 0$ admitting $(\bar{\btheta}, r)$ with $\Ent(\cF_{\bar{\btheta}, r}, t) \ge 12 n r^2 \vee \log\frac{3}{2}$.

For the lower bound, fix center $\bar{\btheta} = \zero$ and reuse the $V_k$-packing construction from Proposition~\ref{prop:ex-linear-sphere}:
\begin{itemize}[leftmargin=*]
    \item \emph{Case $k \in \{1, 2, 3\}$:} Take $\btheta_\pm \coloneqq \pm u\vb_1$ with $u \coloneqq b \wedge \sqrt{\frac{\log 2}{12 n \lambda_1}}$, $r \coloneqq u\sqrt{\lambda_1}$ (so $12 n r^2 \le \log 2$), and $t \coloneqq \frac{u^2}{4\alpha}$. By the parallelogram identity above, $\subopt(\xb; f_{\btheta_+}) + \subopt(\xb; f_{\btheta_-}) \ge \frac{u^2}{\alpha} > 2 t$ for every $\xb \in \mathbb{B}_2^d$, so $G_{f_{\btheta_+}}(t) \cap G_{f_{\btheta_-}}(t) = \emptyset$. Thus $\Ent(\cF_{\zero, r}, t) \ge \log 2 \ge 12 n r^2 \vee \log\frac{3}{2}$, giving $\udec_n(\cF_{\mathrm{quad}}, \mu) \ge \frac{u^2}{4\alpha} \gtrsim \frac{1}{\alpha}(b^2 \wedge \frac{k}{n\lambda_k})$ for $k \in \{1, 2, 3\}$.
    \item \emph{Case $k \in \{4, \dots, d\}$:} Let $\cW \subset \mathbb{S}^{d-1} \cap V_k$ be the maximal $1$-packing of size $|\cW| \ge e^{k/8}$ from Proposition~\ref{prop:ex-linear-sphere}, and set
    \begin{align*}
        u \;\coloneqq\; b \;\wedge\; \sqrt{\frac{k}{96 n \lambda_k}},
        \qquad
        \btheta_{\wb} \;\coloneqq\; u\wb \;\;(\wb \in \cW),
        \qquad
        r \;\coloneqq\; u\sqrt{\lambda_k},
        \qquad
        t \;\coloneqq\; \frac{u^2}{16\alpha}.
    \end{align*}
    Then $\btheta_{\wb} \in \Theta_{\zero, r}$ with $12 n r^2 \le \frac{k}{8}$. By~\eqref{eq:quad-subopt-exact}, any $\xb \in G_{f_{\btheta_{\wb}}}(t)$ satisfies $\norm{\frac{\alpha}{u}\xb - \wb}_2 \le 1/\sqrt{8} < \frac{1}{2}$, so $\norm{\wb - \wb'}_2 \ge 1$ guarantees that $\{G_{f_{\btheta_{\wb}}}(t)\}_{\wb \in \cW}$ are pairwise disjoint. Because $k \ge 4$,
    \begin{align*}
        \Ent(\cF_{\zero, r}, t)
        \;\ge\; \log|\cW|
        \;\ge\; \frac{k}{8}
        \;\ge\; 12 n r^2 \;\vee\; \log\frac{3}{2},
    \end{align*}
    yielding $\udec_n(\cF_{\mathrm{quad}}, \mu) \ge t = \frac{u^2}{16\alpha} \gtrsim \frac{1}{\alpha}(b^2 \wedge \frac{k}{n\lambda_k})$.
\end{itemize}
Maximizing over $k \in [d]$ gives $\udec_n(\cF_{\mathrm{quad}}, \mu) \gtrsim \frac{1}{\alpha}(b^2 \wedge W_{\bSigma} / n)$.

For the upper bound on $\udec_n$, fix any admissible $(\bar{\btheta}, r, t)$ satisfying
\begin{align*}
    \Ent(\cF_{\bar{\btheta}, r}, t) \;\ge\; 12 n r^2 \;\vee\; \log\frac{3}{2}.
\end{align*}
First, because $\subopt(\zero; f_{\btheta}) = \frac{\norm{\btheta}_2^2}{2\alpha} \le \frac{b^2}{2\alpha}$ for all $\btheta \in b\mathbb{B}_2^d$, we must have $t \le \frac{b^2}{2\alpha}$ (otherwise $\zero \in G_{f_{\btheta}}(t)$ for all $\btheta$, giving $\Ent = 0$). Second, $r > 0$, because $\bSigma \succ 0$ forces $\Theta_{\bar{\btheta}, 0} = \{\bar{\btheta}\}$ to be a singleton with $\Ent = 0 < \log\frac{3}{2}$.

Set $u \coloneqq \sqrt{2\alpha t}$ and let $\cN \subset \RR^d$ be a minimal Euclidean $u$-cover of the shifted ellipsoid $\bar{\btheta} + E_r$, where $E_r \coloneqq \{\zb \in \RR^d : \norm{\zb}_{\bSigma} \le r\}$; by translation invariance, $|\cN| = N(E_r, \norm{\cdot}_2, u)$. For each $\btheta' \in \cN$, associate the projected action $\xb(\btheta') \coloneqq \Pi_{\frac{1}{2}\mathbb{B}_2^d}(\btheta' / \alpha) \in \mathbb{B}_2^d$. For any $\btheta \in \Theta_{\bar{\btheta}, r} \subseteq \bar{\btheta} + E_r$, pick $\btheta' \in \cN$ with $\norm{\btheta - \btheta'}_2 \le u$. Since $\btheta / \alpha \in \frac{1}{2}\mathbb{B}_2^d$ and Euclidean projection onto a closed convex set is non-expansive, \eqref{eq:quad-subopt-exact} yields
\begin{align*}
    \subopt\big(\xb(\btheta'); f_{\btheta}\big)
    \;=\; \frac{\alpha}{2}\Big\|\Pi_{\frac{1}{2}\mathbb{B}_2^d}\Big(\frac{\btheta'}{\alpha}\Big) - \Pi_{\frac{1}{2}\mathbb{B}_2^d}\Big(\frac{\btheta}{\alpha}\Big)\Big\|_2^2
    \;\le\; \frac{1}{2\alpha}\norm{\btheta' - \btheta}_2^2
    \;\le\; \frac{u^2}{2\alpha}
    \;=\; t,
\end{align*}
so $\xb(\btheta') \in G_{f_{\btheta}}(t)$. Placing the uniform distribution on $\{\xb(\btheta') : \btheta' \in \cN\}$ and applying Definition~\ref{def:decision-entropy} together with Lemma~\ref{lem:ellipsoid-entropy} at $u = \sqrt{2\alpha t}$ gives
\begin{align*}
    12 n r^2
    \;\le\; \Ent(\cF_{\bar{\btheta}, r}, t)
    \;\le\; \log|\cN|
    \;=\; \log N\big(E_r, \norm{\cdot}_2, \sqrt{2\alpha t}\big)
    \;\le\; \frac{9 W_{\bSigma} r^2}{\alpha t}.
\end{align*}
Cancelling $r^2 > 0$ yields $t \le \frac{3 W_{\bSigma}}{4\alpha n}$; combining with $t \le \frac{b^2}{2\alpha}$ proves $\udec_n(\cF_{\mathrm{quad}}, \mu) \asymp \frac{1}{\alpha}(b^2 \wedge W_{\bSigma} / n)$.

\paragraph{Exact minimax risk.}
For the upper bound, playing $\zero$ incurs risk at most $\frac{b^2}{2\alpha}$. Alternatively, subtracting the known quadratic term yields $\tilde{Y}_t \coloneqq Y_t + \frac{\alpha}{2}\norm{X_t}_2^2 = \dotp{\btheta}{X_t} + \varepsilon_t$ with $|\dotp{\btheta}{X_t}| \le b \le \frac{1}{2} < 1$, so $\tilde{\btheta} \coloneqq \frac{1}{n}\bSigma^{-1}\sum_{t=1}^n \tilde{Y}_t X_t$ obeys $\EE\norm{\tilde{\btheta} - \btheta}_2^2 \le 2 T_{\bSigma} / n$ by the exact calculation in~\eqref{eq:unbiased-mse}. Playing the projected action $\hat{\xb} \coloneqq \Pi_{\frac{1}{2}\mathbb{B}_2^d}(\tilde{\btheta} / \alpha) \in \mathbb{B}_2^d$ therefore achieves
\begin{align*}
    \EE\big[\subopt(\hat{\xb}; f_{\btheta})\big]
    \;=\; \frac{\alpha}{2}\,\EE\Big\|\Pi_{\frac{1}{2}\mathbb{B}_2^d}\Big(\frac{\tilde{\btheta}}{\alpha}\Big) - \frac{\btheta}{\alpha}\Big\|_2^2
    \;\le\; \frac{1}{2\alpha}\,\EE\norm{\tilde{\btheta} - \btheta}_2^2
    \;\le\; \frac{T_{\bSigma}}{\alpha n}.
\end{align*}

For the matching lower bound, reuse the anisotropic sign family $\btheta_{\bm{\omega}} = \sum_{i=1}^d \omega_i \delta_i \vb_i$ ($\bm{\omega} \in \{-1, +1\}^d$) from Proposition~\ref{prop:ex-linear-sphere}, where $a = \frac{1}{2}((b/\sqrt{T_{\bSigma}}) \wedge (1/\sqrt{n}))$ and $\delta_i = a / \sqrt{\lambda_i}$, so that $\norm{\btheta_{\bm{\omega}}}_2 = \frac{1}{2}(b \wedge \sqrt{T_{\bSigma}/n}) \le b$ and $\kl{P_{f_{\btheta_{\bm{\omega}}}}^{\otimes n}}{P_{f_{\btheta_{\bm{\omega}^{\oplus i}}}}^{\otimes n}} = 2 n a^2 \le \frac{1}{2}$. For any $\xb \in \mathbb{B}_2^d$ with $x_i \coloneqq \dotp{\xb}{\vb_i}$, \eqref{eq:quad-subopt-exact} gives
\begin{align*}
    \subopt(\xb; f_{\btheta_{\bm{\omega}}})
    \;=\; \frac{1}{2\alpha}\sum_{i=1}^d (\alpha x_i - \omega_i \delta_i)^2
    \;\ge\; \frac{1}{2\alpha}\sum_{i=1}^d \delta_i^2\,\ind\{\mathrm{sign}(x_i) \ne \omega_i\}.
\end{align*}
Applying the same randomized-policy pairing and Lemma~\ref{lem:bh} as in Proposition~\ref{prop:ex-linear-sphere} yields
\begin{align*}
    R_n(\cF_{\mathrm{quad}}, \mu)
    \;\ge\; \frac{e^{-1/2}}{8\alpha}\sum_{i=1}^d \delta_i^2
    \;=\; \frac{e^{-1/2}}{32\alpha}\Big(b^2 \;\wedge\; \frac{T_{\bSigma}}{n}\Big),
\end{align*}
completing the proof of~\eqref{eq:ex-quadratic-general}.
\end{proof}

\subsection{Multiple-Optima Bandits}\label{app:proof-mca-sharp}

\begin{proof}[Proof of Proposition~\ref{thm:mca-sharp}]
Recall from Section~\ref{sec:nonconvex} that $D \coloneqq n \wedge K$, $\lambda \coloneqq n/K$, $\ell \coloneqq \log(eD) \ge 1$, and $m_{n, K} \coloneqq 1 \vee \lambda \vee \frac{\ell}{\log(e + \ell / \lambda)}$. We aim to prove
\begin{align*}
    R_n(\cF_{K, A}, \mu)
    \;=\; \mathfrak{A}_n
    \;\asymp\; \frac{K - A}{K} \;\wedge\; \frac{\log(K / A)}{\sqrt{m_{n, K}\,\ell}},
    \qquad
    \mathfrak{A}_n \;\coloneqq\; \mathfrak{A}_n\big(\{\cF_S\}_{|S| = A}, \mu\big).
\end{align*}
Applying Theorem~\ref{thm:piecewise-decomp} directly to the convex-piece decomposition $\cF_{K, A} = \bigcup_{|S| = A} \cF_S$---where every piece $\cF_S$ admits a fixed optimal arm $i \in S$ and therefore has $R_n(\cF_S, \mu) = 0$---yields $R_n^{\mathrm{in}} = 0$ and hence $R_n(\cF_{K, A}, \mu) = \mathfrak{A}_n$. We therefore establish matching upper and lower bounds directly on $\mathfrak{A}_n$.

\paragraph{Upper bound on $\mathfrak{A}_n$.}
Fix any finite-support joint prior $\nu$ on $\{(S, f) : |S| = A,\, f \in \cF_S\}$. For every $f \in \cF_S$, the maximum value $V(f) = f^\star$ is attained at every arm $i \in S$, so by linearity of conditional expectation $g_S(\cD) = \EE_\nu[f \given I = S, \cD] \in \cF_S$ satisfies, for any $i \in S$ and any $\cD$-measurable policy $\hat{\pi}(\cD) \in \Delta([K])$,
\begin{align*}
    V\big(g_S(\cD)\big) &\;=\; g_S(\cD)(i) \;=\; \EE_\nu\big[V(f) \given I = S, \cD\big], \\
    V\big(g(\cD)\big) &\;=\; \max_{a \in [K]} g(\cD)(a) \;\ge\; \dotp{\hat{\pi}(\cD)}{g(\cD)} \;=\; \EE_\nu\big[\dotp{\hat{\pi}(\cD)}{f} \given \cD\big].
\end{align*}
Taking expectations therefore bounds the posterior Jensen gap in~\eqref{eq:agg-complexity} by
\begin{align}\label{eq:mca-agg-ub-reduction}
    \EE_{\nu}\bigg[\sum_{|S| = A} p_S(\cD)\,V\big(g_S(\cD)\big) - V\big(g(\cD)\big)\bigg]
    &\;\le\; \EE_{\nu}\big[\subopt(\hat{\pi}(\cD); f)\big] \nonumber\\
    &\;\le\; \sup_{f \in \cF_{K, A}} \EE_f\big[\subopt(\hat{\pi}(\cD); f)\big].
\end{align}
Substituting $\hat{\pi}(\cD) = \unif([K])$ into~\eqref{eq:mca-agg-ub-reduction} immediately yields $\mathfrak{A}_n \le \frac{K - A}{K}$. It thus suffices to construct a $\cD$-measurable policy $\hat{\pi}$ achieving $\sup_{f \in \cF_{K, A}} \EE_f[\subopt(\hat{\pi}(\cD); f)] \lesssim \frac{\log(K / A)}{\sqrt{m_{n, K}\ell}}$, which via~\eqref{eq:mca-agg-ub-reduction} and taking the supremum over $\nu$ establishes the upper bound on $\mathfrak{A}_n$.

\emph{Case 1: $\lambda \ge 32\ell$ (large-sample regime).} Here $n \ge 32 K\log(eK)$ and $m_{n, K} = \lambda$. Set $k \coloneqq \lfloor \lambda / 2 \rfloor \ge \lambda / 4$ and define $\cE_{\mathrm{cnt}} \coloneqq \{\min_{i \in [K]} N_i \ge k\}$, where $N_i \coloneqq \sum_{t=1}^n \ind\{X_t = i\}$. On $\cE_{\mathrm{cnt}}$, average the first $k$ observations of each arm $i \in [K]$ to form $\hat{f}_i = f(i) + \frac{1}{\sqrt{k}}Z_i$ (where $Z_1, \dots, Z_K \stackrel{\mathrm{iid}}{\sim} \cN(0, 1)$ independently of $X_{1:n}$) and output $\hat{a} \in \argmax_{i \in [K]} \hat{f}_i$; on $\cE_{\mathrm{cnt}}^c$, output $\unif([K])$. Fix any $f \in \cF_{K, A}$ with optimal set $S^\star \coloneqq \argmax_{i \in [K]} f(i)$ ($|S^\star| \ge A$). On $\cE_{\mathrm{cnt}}$, greedy optimality $\hat{f}_{\hat{a}} \ge \max_{i \in S^\star} \hat{f}_i = f^\star + \frac{1}{\sqrt{k}}\max_{i \in S^\star} Z_i$ yields
\begin{align*}
    \subopt(\hat{a}; f)
    \;=\; f^\star - f(\hat{a})
    \;\le\; \frac{1}{\sqrt{k}}\Big(\max_{i \in [K]} Z_i - \max_{i \in S^\star} Z_i\Big).
\end{align*}
To bound the expectation of this difference of Gaussian maxima, we use the following estimate (proved at the end of this subsection).

\begin{lemma}[Difference of Gaussian Maxima]\label{lem:gauss-max-diff}
Let $Z_1, \dots, Z_s \stackrel{\mathrm{iid}}{\sim} \cN(0, 1)$ with $s \ge 2$, and set $a_j \coloneqq \EE[\max_{i \in [j]} Z_i]$ for $j \ge 1$. For every $1 \le g \le s$,
\begin{align}\label{eq:gauss-max-diff}
    a_s - a_g \;\lesssim\; \frac{\log(s / g)}{\sqrt{\log(e s)}}.
\end{align}
\end{lemma}

Applying Lemma~\ref{lem:gauss-max-diff} with $|S^\star| \ge A$ gives
\begin{align*}
    \EE\big[\subopt(\hat{a}; f)\ind_{\cE_{\mathrm{cnt}}}\big]
    \;\le\; \frac{a_K - a_A}{\sqrt{k}}
    \;\lesssim\; \frac{\log(K / A)}{\sqrt{\lambda \ell}}
    \;=\; \frac{\log(K / A)}{\sqrt{m_{n, K}\ell}}.
\end{align*}
On $\cE_{\mathrm{cnt}}^c$, the uniform policy incurs suboptimality at most $\frac{K - A}{K} \le \log(K / A)$, while the multiplicative Chernoff bound gives
\begin{align*}
    \PP(\cE_{\mathrm{cnt}}^c)
    \;\le\; K e^{-\lambda / 8}
    \;=\; K e^{-\lambda / 16} e^{-\lambda / 16}
    \;\le\; K (eK)^{-2}\sqrt{\frac{16}{\lambda}}
    \;\le\; \frac{4}{K\sqrt{\lambda}}
    \;\lesssim\; \frac{1}{\sqrt{m_{n, K}\ell}}.
\end{align*}
Combining both events and applying~\eqref{eq:mca-agg-ub-reduction} gives $\mathfrak{A}_n \lesssim \frac{\log(K / A)}{\sqrt{m_{n, K}\ell}}$.

\emph{Case 2: $\lambda < 32\ell$ (small-sample regime).}
Unlike Case~1, when $n \lesssim K\log K$ the minimum arm count $\min_{i \in [K]} N_i$ can be zero, so we can no longer run empirical maximization across all $K$ arms. Instead, we exploit the abundance of optimal arms by restricting to the random subset $\cS \coloneqq \{i \in [K] : N_i \ge k\}$ of arms that receive at least $k$ pulls. This works for two reasons:
\begin{itemize}[leftmargin=*]
    \item \emph{Symmetry and optimal-arm coverage.} Because $\mu = \unif([K])$, the set $\cS$ depends only on the logged actions $X_{1:n}$ and is a uniformly random subset of $[K]$ independent of the reward noises. Whenever $|\cS| \ge \sqrt{D}$, it still captures roughly an $A/K$ fraction of the optimal arms.
    \item \emph{Equalized noise variance.} Truncating each arm in $\cS$ to its first $k$ observations equalizes the empirical-mean variance to $1/k$ across all arms in $\cS$. We can then apply Lemma~\ref{lem:gauss-max-diff} directly on $\cS$ to obtain suboptimality $O\big(\frac{\log(K/A)}{\sqrt{k\log(e|\cS|)}}\big)$.
\end{itemize}

To choose the largest feasible threshold $k$, note that each arm count $N_i \sim \mathrm{Binomial}(n, 1/K)$ has Poisson-type upper tail $\PP(N_i \ge x) \approx \exp(-x\log\frac{x}{e\lambda})$. The scale at which this tail equals $e^{-\ell} = (eD)^{-1}$---the typical maximum occupancy among the at most $D = n \wedge K$ observed arms---is captured by the unique solution $x^\star > e\lambda$ of
\begin{align}\label{eq:mca-m-def}
    x^\star \log\frac{x^\star}{e\lambda} \;=\; \ell.
\end{align}
Setting $m \coloneqq 1 \vee x^\star$ (extending $m \coloneqq \lambda$ for $\lambda \ge 32\ell$), since the solution of $w\log w = z$ ($z > 0$) obeys $w \asymp 1 \vee \frac{z}{\log(e + z)}$, substituting $w = x^\star / (e\lambda)$ and $z = \ell / (e\lambda)$ yields
\begin{align*}
    x^\star \;\asymp\; \lambda \vee \frac{\ell}{\log(e + \ell / \lambda)},
    \qquad
    m \;=\; 1 \vee x^\star \;\asymp\; m_{n, K},
\end{align*}
with $m \lesssim \ell$ whenever $\lambda < 32\ell$. Lowering the threshold from $m$ by a constant factor to $k \coloneqq 1 \vee \lfloor m / 64 \rfloor$ ensures that the expected number of retained arms grows to $\EE|\cS| = K\,\PP(N_1 \ge k) \gtrsim D^{3/4} \gg \sqrt{D}$ (either directly via $K\,\PP(N_1 \ge 1) \gtrsim D$ when $k = 1$, or by relaxing the tail exponent from $\ell$ to at most $\ell / 4$ when $k \ge 2$).

First dispose of the two boundary regimes where the uniform policy already achieves the target rate: if $D < D_0$ (for the universal constant $D_0$ from Lemma~\ref{lem:occupancy} below), then $m\ell \lesssim 1$ and $\frac{K - A}{K} \le \log(K / A) \lesssim \frac{\log(K / A)}{\sqrt{m\ell}}$; if $\log(K / A) \ge \ell / 8$, then $\frac{\log(K / A)}{\sqrt{m\ell}} \gtrsim 1 \ge \frac{K - A}{K}$. Assume henceforth that $D \ge D_0$ and $\log(K / A) < \ell / 8$, which implies $A / K > e^{-\ell / 8} = (eD)^{-1/8}$.

Following the design above, define the policy $\hat{\pi}(\cD)$ as follows: retain $\cS \coloneqq \{i \in [K] : N_i \ge k\}$ with $k \coloneqq 1 \vee \lfloor m / 64 \rfloor$; if $|\cS| \ge \lceil \sqrt{D} \rceil$, average the first $k$ observations of each arm $i \in \cS$ to form $\hat{f}_i = f(i) + \frac{1}{\sqrt{k}}Z_i$ and output $\hat{a} \in \argmax_{i \in \cS} \hat{f}_i$; otherwise fall back to $\unif([K])$. The following multinomial occupancy bounds (proved at the end of this subsection) guarantee that $|\cS| \ge \sqrt{D}$ holds with high probability, and also control $\max_i N_i$ for the lower bound below.

\begin{lemma}[Uniform-Logging Occupancy Bounds]\label{lem:occupancy}
Let $N = (N_1, \dots, N_K)$ be multinomial with $n \ge 1$ trials and uniform probabilities $(1/K, \dots, 1/K)$ over $K \ge 2$ arms, and let $D, \lambda, \ell, m$ be defined as above.
\begin{enumerate}[leftmargin=*]
    \item Suppose $\lambda < 32\ell$ and $D \ge D_0$ for a sufficiently large universal constant $D_0$. Set $k \coloneqq 1 \vee \lfloor m / 64 \rfloor$ and $\cS \coloneqq \{i \in [K] : N_i \ge k\}$. Then $\EE|\cS| \ge \frac{1}{4} D^{3/4}$ and $\PP(|\cS| < \sqrt{D}) \lesssim D^{-3/4}$.
    \item For every $n \ge 1$ and $K \ge 2$, $\PP(\max_{i \in [K]} N_i > 4e m + 1) \le \frac{1}{8}$.
\end{enumerate}
\end{lemma}

Fix any $f \in \cF_{K, A}$ with optimal set $S^\star$ ($|S^\star| \ge A$). On $\{|\cS| < \lceil \sqrt{D} \rceil\}$, the fallback uniform policy incurs suboptimality at most $\frac{K - A}{K}$, and Lemma~\ref{lem:occupancy}(1) gives
\begin{align*}
    \frac{K - A}{K}\,\PP\big(|\cS| < \lceil \sqrt{D} \rceil\big)
    \;\lesssim\; \frac{K - A}{K}\,D^{-3/4}
    \;\lesssim\; \frac{\log(K / A)}{\sqrt{m\ell}},
\end{align*}
since $\frac{K - A}{K} \le \log(K / A)$ and $\sqrt{m\ell} \lesssim \log(eD) \ll D^{3/4}$.

Next, condition on any size $|\cS| = s \ge \lceil \sqrt{D} \rceil$. By symmetry of $\mu = \unif([K])$, $\cS$ is a uniformly random size-$s$ subset of $[K]$ independent of the reward noises, so $|\cS \cap S^\star| \sim \mathrm{Hypergeometric}(K, |S^\star|, s)$ with mean $s\frac{|S^\star|}{K}$ and variance at most $s\frac{|S^\star|}{K}(1 - \frac{|S^\star|}{K}) \le s\frac{|S^\star|}{K}\frac{K - A}{K}$. Since $|S^\star| \ge A$, Chebyshev's inequality gives
\begin{align*}
    \PP\Big(|\cS \cap S^\star| < \frac{s A}{2 K} \,\Big|\, |\cS| = s\Big)
    &\;\le\; \PP\Big(|\cS \cap S^\star| < \frac{s |S^\star|}{2 K} \,\Big|\, |\cS| = s\Big) \\
    &\;\le\; \frac{4\operatorname{Var}(|\cS \cap S^\star| \given |\cS| = s)}{(s |S^\star| / K)^2}
    \;\le\; \frac{4(K - A)}{s A}.
\end{align*}
Since $s \ge \sqrt{D}$ and $A / K > (eD)^{-1/8}$, this failure event contributes at most $\frac{4(K - A)}{s A} \lesssim \frac{K - A}{K} D^{-3/8} \lesssim \frac{\log(K / A)}{\sqrt{m\ell}}$ (because $\sqrt{m\ell} \lesssim \log(eD) \ll D^{3/8}$ for $D \ge D_0$). On the complementary event $\{|\cS \cap S^\star| \ge \frac{s A}{2K}\}$, conditioning on $\cS$ and applying Lemma~\ref{lem:gauss-max-diff} to the $s$ retained arms gives
\begin{align*}
    \EE\big[\subopt(\hat{a}; f) \given \cS\big]
    \;\le\; \frac{a_s - a_{|\cS \cap S^\star|}}{\sqrt{k}}
    \;\lesssim\; \frac{\log(s / |\cS \cap S^\star|)}{\sqrt{k\log(es)}}
    \;\lesssim\; \frac{\log(s / |\cS \cap S^\star|)}{\sqrt{m\ell}},
\end{align*}
where the last step uses $k \asymp m$ and $\log(es) \ge \frac{1}{2}\log(eD) = \frac{1}{2}\ell$. To bound the numerator in expectation:
\begin{itemize}[leftmargin=*]
    \item If $A / K \le \frac{1}{2}$, then $\log(K / A) \ge \log 2$ and on $\{|\cS \cap S^\star| \ge \frac{s A}{2K}\}$ we have $\log(s / |\cS \cap S^\star|) \le \log(2K / A) \le 2\log(K / A)$.
    \item If $A / K > \frac{1}{2}$, then on $\{|\cS \cap S^\star| \ge \frac{s A}{2K}\}$ we have $|\cS \cap S^\star| / s \ge \frac{1}{4}$. Using $\log(1/x) \le 4(1 - x)$ on $[\frac{1}{4}, 1]$ yields
    \begin{align*}
        \EE\Big[\log\frac{s}{|\cS \cap S^\star|}\,\ind\Big\{|\cS \cap S^\star| \ge \frac{s A}{2K}\Big\} \,\Big|\, |\cS| = s\Big]
        &\;\le\; 4\,\EE\Big[1 - \frac{|\cS \cap S^\star|}{s} \,\Big|\, |\cS| = s\Big] \\
        &\;\le\; 4\,\frac{K - A}{K}
        \;\le\; 4\log\frac{K}{A}.
    \end{align*}
\end{itemize}
Combining all events and substituting into~\eqref{eq:mca-agg-ub-reduction} gives $\mathfrak{A}_n \lesssim \frac{K - A}{K} \wedge \frac{\log(K / A)}{\sqrt{m\ell}} \asymp \frac{K - A}{K} \wedge \frac{\log(K / A)}{\sqrt{m_{n, K}\ell}}$, establishing the upper bound on $\mathfrak{A}_n$ (and hence on $R_n(\cF_{K, A}, \mu) = \mathfrak{A}_n$).

\paragraph{Lower bound on $\mathfrak{A}_n$.}
To lower-bound $\mathfrak{A}_n$ directly from Definition~\ref{def:agg-complexity} (cf.\ the two-level Gaussian family and adjacent-swap structure in \citealp[Appendix~E.1]{ji2026optimal}), choose the uniform joint prior $\nu$ supported on the $\binom{K}{A}$ single-model-per-piece pairs $\{(S, f_S) : S \in \binom{[K]}{A}\}$, where $f_S \in \cF_S \subset \cF_{K, A}$ is the symmetric reward model
\begin{align*}
    f_S(i) \;\coloneqq\;
    \begin{cases}
        \frac{1}{2} + \frac{\delta}{2}, & i \in S, \\
        \frac{1}{2} - \frac{\delta}{2}, & i \notin S,
    \end{cases}
    \qquad
    \delta \;\coloneqq\; c_0\Big(1 \;\wedge\; \frac{\log(eK/A)}{\sqrt{m\ell}}\Big),
\end{align*}
with $c_0 \in (0, 1]$ a small universal constant chosen below. Because each piece $\cF_S$ carries only the single model $f_S$ under $\nu$, its conditional posterior mean is $g_S(\cD) = f_S$. Consequently,
\begin{align*}
    V\big(g_S(\cD)\big) &\;=\; \frac{1}{2} + \frac{\delta}{2}, \\
    g(\cD)(i) &\;=\; \frac{1}{2} + \frac{\delta}{2} - \delta\,\PP_\nu(i \notin S \given \cD) \quad (i \in [K]),
    \qquad
    V\big(g(\cD)\big) \;=\; \frac{1}{2} + \frac{\delta}{2} - \delta\min_{i \in [K]} \PP_\nu(i \notin S \given \cD).
\end{align*}
Substituting these identities into~\eqref{eq:agg-complexity} yields the exact posterior Jensen gap
\begin{align}\label{eq:mca-agg-lb-gap}
    \mathfrak{A}_n
    \;\ge\; \EE_\nu\bigg[\sum_{|S| = A} p_S(\cD)\,V\big(g_S(\cD)\big) - V\big(g(\cD)\big)\bigg]
    \;=\; \delta\,\EE_\nu\Big[\min_{i \in [K]} \PP_\nu(i \notin S \given \cD)\Big].
\end{align}
Define the observable centered sums $T_i \coloneqq \sum_{t : X_t = i} (Y_t - \frac{1}{2})$ ($i \in [K]$). Because the two mean levels $\frac{1}{2} \pm \frac{\delta}{2}$ are symmetric around $\frac{1}{2}$, the quadratic terms $(\pm \frac{\delta}{2})^2 N_i = \frac{\delta^2}{4} N_i$ cancel identically across all subsets $S \in \binom{[K]}{A}$. Consequently, under the uniform prior $\nu$, any two adjacent subsets $S, S' \in \binom{[K]}{A}$ with $S \setminus S' = \{i\}$ and $S' \setminus S = \{j\}$ have posterior log-odds
\begin{align}\label{eq:mca-sym-lr}
    \log\frac{p_S(\cD)}{p_{S'}(\cD)} \;=\; \delta(T_i - T_j).
\end{align}

Because $4e m + 1 \le 12 m$ (as $4e + 1 < 12$ and $m \ge 1$), define the dataset-measurable event
\begin{align*}
    \cE_{\mathrm{obs}} \;\coloneqq\; \Big\{\max_{i \in [K]} N_i \le 12 m \quad \text{and} \quad \max_{i \in [K]} |T_i| \le \sqrt{96 m \ell} + 6\delta m\Big\}.
\end{align*}
We verify $\PP_\nu(\cE_{\mathrm{obs}}) \ge \frac{3}{4}$. First, $\PP_\nu(\max_{i \in [K]} N_i > 12 m) \le \frac{1}{8}$ by Lemma~\ref{lem:occupancy}(2). Second, conditioned on $(S, X_{1:n})$ with $\max_{i \in [K]} N_i \le 12 m$, at most $D = n \wedge K$ arms are nonempty ($N_i \ge 1$), while $T_i = 0$ on every empty arm. On each nonempty arm, $T_i = \pm\frac{\delta}{2} N_i + \sum_{t : X_t = i} \varepsilon_t$ where $\sum_{t : X_t = i} \varepsilon_t \given (S, X_{1:n}) \sim \cN(0, N_i)$ with $N_i \le 12 m$. A Gaussian union bound over the at most $D$ nonempty arms yields
\begin{align*}
    \PP_\nu\bigg(\max_{i : N_i \ge 1} \Big|\sum_{t : X_t = i} \varepsilon_t\Big| > \sqrt{96 m \ell} \,\bigg|\, S, X_{1:n}\bigg)
    \;\le\; 2 D\,e^{-4\ell}
    \;=\; 2 D (eD)^{-4}
    \;\le\; 2 e^{-4}
    \;<\; \frac{1}{8}.
\end{align*}
Since $|T_i| \le |\sum_{t : X_t = i} \varepsilon_t| + \frac{\delta}{2} N_i \le |\sum_{t : X_t = i} \varepsilon_t| + 6\delta m$, a union bound gives $\PP_\nu(\cE_{\mathrm{obs}}) \ge 1 - \frac{1}{8} - \frac{1}{8} = \frac{3}{4}$.

Next, we check that on $\cE_{\mathrm{obs}}$, simultaneously for every adjacent pair $(S, S')$,
\begin{align}\label{eq:mca-lr-bound}
    \Big|\log\frac{p_S(\cD)}{p_{S'}(\cD)}\Big|
    \;=\; \delta|T_i - T_j|
    \;\le\; 2\delta\sqrt{96 m \ell} + 12\delta^2 m
    \;\le\; \log\frac{eK}{A}.
\end{align}
By definition of $\delta$, the first term satisfies $2\delta\sqrt{96 m \ell} \le 2 c_0\sqrt{96}\log(eK/A) \le \frac{1}{2}\log(eK/A)$ for $c_0 \le (4\sqrt{96})^{-1}$. To bound the second term $12\delta^2 m$, observe first that whenever $n < K$, we have $\lambda = n/K < 1$ and $\ell/\lambda = \frac{K}{n}\log(en) \ge \min\{2, \log(2e)\} > e^{1/e}$, so
\begin{align*}
    (e\ell)\log\frac{e\ell}{e\lambda} \;=\; e\ell\log\frac{\ell}{\lambda} \;>\; \ell.
\end{align*}
By monotonicity of $x \mapsto x\log\frac{x}{e\lambda}$ on $[e\lambda, \infty)$, this yields $x^\star < e\ell$ and hence $m = 1 \vee x^\star \le e\ell$. We now consider two cases:
\begin{itemize}[leftmargin=*]
    \item If $\frac{\log(eK/A)}{\sqrt{m\ell}} \le 1$, then $\frac{\log(eK/A)}{\ell} \le \sqrt{e}$ (for $n \ge K$ because $\log(eK/A) \le \log(eK) = \ell$, and for $n < K$ because $m \le e\ell$ implies $\log(eK/A) \le \sqrt{m\ell} \le \sqrt{e}\,\ell$), so
    \begin{align*}
        12\delta^2 m
        \;=\; 12 c_0^2\log\frac{eK}{A}\cdot\frac{\log(eK/A)}{\ell}
        \;\le\; 12\sqrt{e}\,c_0^2\log\frac{eK}{A}
        \;\le\; \frac{1}{2}\log\frac{eK}{A}
    \end{align*}
    for $c_0 \le (24\sqrt{e})^{-1/2}$.
    \item If $\frac{\log(eK/A)}{\sqrt{m\ell}} > 1$, then $\delta = c_0$ and $m \le e\ell$ holds in all cases (for $n < K$ as shown above, and for $n \ge K$ because $m > \ell$ would contradict $\sqrt{m\ell} > \ell = \log(eK) \ge \log(eK/A)$). Hence $m \le \sqrt{e}\,\sqrt{m\ell} < \sqrt{e}\,\log(eK/A)$, giving
    \begin{align*}
        12\delta^2 m
        \;=\; 12 c_0^2 m
        \;\le\; 12\sqrt{e}\,c_0^2\log\frac{eK}{A}
        \;\le\; \frac{1}{2}\log\frac{eK}{A}.
    \end{align*}
\end{itemize}
Thus~\eqref{eq:mca-lr-bound} holds on $\cE_{\mathrm{obs}}$ for $c_0 \coloneqq (4\sqrt{96})^{-1}$, meaning $p_S(\cD) \le \frac{eK}{A}\,p_{S'}(\cD)$ for every adjacent pair $(S, S')$.

Finally, fix any dataset $\cD \in \cE_{\mathrm{obs}}$ and any arm $i \in [K]$. Sum $p_S(\cD) \le \frac{eK}{A}\,p_{S'}(\cD)$ over all adjacent pairs $(S, S') \in \binom{[K]}{A}^2$ with $i \in S$, $i \notin S'$, and $|S \triangle S'| = 2$. Every $S \ni i$ has $K - A$ such neighbors $S' \not\ni i$, and every $S' \not\ni i$ has $A$ such neighbors $S \ni i$, so
\begin{align*}
    (K - A)\,\PP_\nu(i \in S \given \cD)
    \;=\; (K - A)\sum_{S \ni i} p_S(\cD)
    \;\le\; \frac{eK}{A}\cdot A\sum_{S' \not\ni i} p_{S'}(\cD)
    \;=\; eK\,\PP_\nu(i \notin S \given \cD).
\end{align*}
Using $\PP_\nu(i \in S \given \cD) = 1 - \PP_\nu(i \notin S \given \cD)$ gives $\min_{i \in [K]} \PP_\nu(i \notin S \given \cD) \ge \frac{K - A}{(K - A) + eK} \ge \frac{K - A}{(1 + e)K}$ on $\cE_{\mathrm{obs}}$. Substituting this bound into~\eqref{eq:mca-agg-lb-gap} together with $\PP_\nu(\cE_{\mathrm{obs}}) \ge \frac{3}{4}$ and noting that $\frac{K - A}{K}\log\frac{eK}{A} \asymp \log\frac{K}{A}$ for all $1 \le A < K$ yields
\begin{align*}
    R_n(\cF_{K, A}, \mu)
    \;=\; \mathfrak{A}_n
    \;\ge\; \frac{3}{4}\cdot\frac{K - A}{(1 + e)K}\,\delta
    \;\asymp\; \frac{K - A}{K} \;\wedge\; \frac{\log(K / A)}{\sqrt{m\ell}}
    \;\asymp\; \frac{K - A}{K} \;\wedge\; \frac{\log(K / A)}{\sqrt{m_{n, K}\ell}},
\end{align*}
completing the proof.
\end{proof}

\paragraph{Convex-hull comparison for $\cF_{K, A}$.}
We verify the claim in Section~\ref{sec:nonconvex} that $R_n(\conv \cF_{K, A}, \mu) \asymp \frac{K - A}{K} \wedge \sqrt{\frac{K\log K}{n}}$. For the upper bound, uniform play incurs risk at most $\frac{K - A}{K}$ on every $f \in \cF_{K, A}$ and hence on $\conv \cF_{K, A}$ by convexity of $f \mapsto \subopt(\unif([K]); f)$, while Corollary~\ref{thm:tabular-general} bounds $R_n(\conv \cF_{K, A}, \mu) \le R_n([0, 1]^K, \mu) \lesssim \sqrt{\frac{K\log K}{n}}$. For the lower bound, set $q \coloneqq \frac{A - 1}{K - 1} \in [0, 1)$. For each $i \in [K]$, averaging the indicators $\mathbf{1}_S \in \cF_{K, A}$ over all $A$-subsets $S \ni i$ yields $h_i \coloneqq q\mathbf{1} + (1 - q)\eb_i \in \conv \cF_{K, A}$, while the constant function $q\mathbf{1} \in \cF_{K, A} \subset \conv \cF_{K, A}$. Interpolating between $q\mathbf{1}$ and $h_i$ gives $K$ functions $f_i \coloneqq q\mathbf{1} + \delta\eb_i \in \conv \cF_{K, A}$ of height $\delta \coloneqq (1 - q) \wedge \sqrt{\frac{K\log K}{12 n}}$. At center $\bar{f} = q\mathbf{1}$, every $f_i$ lies within radius $r = \delta / \sqrt{K} \le \sqrt{\frac{\log K}{12 n}}$ with pairwise disjoint $(\delta / 2)$-optimal sets $G_{f_i}(\delta / 2) = \{i\}$, so $\Ent((\conv \cF_{K, A})_{\bar{f}, r}, \delta / 2) \ge \log K \ge 12 n r^2 \vee \log\frac{3}{2}$. Applying Lemma~\ref{lem:fano-dem-lb} gives $R_n(\conv \cF_{K, A}, \mu) \ge \delta / 12 \asymp \frac{K - A}{K} \wedge \sqrt{\frac{K\log K}{n}}$.

\paragraph{Supporting Lemmas for Multiple-Optima Bandits.}
\begin{proof}[Proof of Lemma~\ref{lem:gauss-max-diff}]
Let $\Phi$ and $\phi$ denote the standard normal CDF and PDF. Because $a_j = \int_0^\infty (1 - \Phi(x)^j)\,\ud x - \int_{-\infty}^0 \Phi(x)^j\,\ud x$, taking differences gives
\begin{align*}
    a_{j+1} - a_j \;=\; \int_{-\infty}^\infty \Phi(x)^j\big(1 - \Phi(x)\big)\,\ud x \qquad (j \ge 1).
\end{align*}
Set $x_j \coloneqq \frac{1}{2}\sqrt{\log(ej)} > 0$. On $[x_j, \infty)$, the Gaussian Mills ratio (Lemma~\ref{lem:mills}) gives $1 - \Phi(x) \le \phi(x)/x \le \phi(x)/x_j$, so
\begin{align*}
    \int_{x_j}^\infty \Phi(x)^j\big(1 - \Phi(x)\big)\,\ud x
    \;\le\; \frac{1}{x_j}\int_{x_j}^\infty \Phi(x)^j \phi(x)\,\ud x
    \;=\; \frac{1 - \Phi(x_j)^{j+1}}{(j + 1) x_j}
    \;\le\; \frac{2}{(j + 1)\sqrt{\log(ej)}}.
\end{align*}
On $(-\infty, x_j]$, Lemma~\ref{lem:mills} gives $1 - \Phi(x_j) \ge \frac{x_j}{x_j^2 + 1}\phi(x_j) \ge c_1 (ej)^{-1/8}/\sqrt{\log(ej)}$ for a universal constant $c_1 > 0$, whence $\Phi(x_j)^j \le \exp(-c_1 j^{7/8}/\sqrt{\log(ej)})$. Since $\int_{-\infty}^{x_j} \Phi(x)^j(1 - \Phi(x))\,\ud x \le \Phi(x_j)^{j-1}\int_{-\infty}^\infty \Phi(x)(1 - \Phi(x))\,\ud x \lesssim \Phi(x_j)^{j-1}$, this left tail is dominated by $O(1/(j\sqrt{\log(ej)}))$. Summing over $j = g, \dots, s - 1$ yields
\begin{align*}
    a_s - a_g
    &\;\lesssim\; \sum_{j=g}^{s-1} \frac{1}{j\sqrt{\log(ej)}}
    \;\lesssim\; \int_g^s \frac{\ud u}{u\sqrt{\log(eu)}} \\
    &\;=\; 2\Big(\sqrt{\log(es)} - \sqrt{\log(eg)}\Big)
    \;=\; \frac{2\log(s/g)}{\sqrt{\log(es)} + \sqrt{\log(eg)}}
    \;\lesssim\; \frac{\log(s/g)}{\sqrt{\log(es)}},
\end{align*}
establishing~\eqref{eq:gauss-max-diff}.
\end{proof}

\begin{proof}[Proof of Lemma~\ref{lem:occupancy}]
\emph{Part 1.} Suppose $\lambda < 32\ell$ and $D \ge D_0$, with $k = 1 \vee \lfloor m / 64 \rfloor$ and $S = |\cS| = \sum_{i=1}^K \ind\{N_i \ge k\}$. We bound $\EE[S] = K\,\PP(N_1 \ge k)$ in three cases:
\begin{itemize}[leftmargin=*]
    \item If $k = 1$, then $\PP(N_1 \ge 1) = 1 - (1 - 1/K)^n \ge 1 - e^{-n/K} \ge \frac{1}{2}(1 \wedge \frac{n}{K}) = \frac{D}{2K}$, so $\EE[S] \ge \frac{1}{2} D \ge \frac{1}{2} D^{3/4}$.
    \item If $k \ge 2$ and $\lambda \ge 2k$, then $\lambda \ge 4$ and the multiplicative Chernoff bound for $N_1 \sim \mathrm{Binomial}(n, 1/K)$ gives $\PP(N_1 < k) \le \PP(N_1 \le \lambda/2) \le e^{-\lambda / 8} \le e^{-1/2} < \frac{3}{4}$, so $\EE[S] \ge \frac{1}{4} K \ge \frac{1}{4} D \ge \frac{1}{4} D^{3/4}$.
    \item If $k \ge 2$ and $\lambda < 2k$, then $k = \lfloor m / 64 \rfloor \ge 2$ implies $m = x^\star \ge 128$ and $\lambda < 2k \le m / 32$, so $\frac{m}{e\lambda} > \frac{32}{e} > e^2$. By~\eqref{eq:mca-m-def}, $m = \ell / \log(m/(e\lambda)) < \ell / 2$, whence $\lambda < m / 32 < \ell / 64$. Moreover, $k \le m / 64 < \ell / 128 \le n$ (and $k \le n$ trivially when $n \ge K$ since $k \le \ell / 128 < K \le n$). Using $\binom{n}{k} \ge (n/k)^k$ and $(1 - 1/K)^K \ge \frac{1}{4} > e^{-2}$ for $K \ge 2$,
    \begin{align*}
        \PP(N_1 \ge k)
        \;\ge\; \PP(N_1 = k)
        \;=\; \binom{n}{k}\Big(\frac{1}{K}\Big)^k\Big(1 - \frac{1}{K}\Big)^{n - k}
        \;\ge\; \Big(\frac{\lambda}{k}\Big)^k e^{-2\lambda}.
    \end{align*}
    If $k \le e\lambda$, then $k\log(k/\lambda) \le k < \ell/128$; if $k > e\lambda$, then $k \le m/64$ gives $k\log(k/\lambda) = k + k\log(k/(e\lambda)) \le \frac{m}{64} + \frac{m}{64}\log\frac{m}{e\lambda} < \frac{\ell}{128} + \frac{\ell}{64} = \frac{3\ell}{128}$. Since $2\lambda < \ell/32$, we obtain $\PP(N_1 \ge k) \ge e^{-7\ell/128} > e^{-\ell/4} = (eD)^{-1/4}$, and hence $\EE[S] = K\,\PP(N_1 \ge k) \ge D (eD)^{-1/4} = e^{-1/4} D^{3/4}$.
\end{itemize}
In all three cases, $\EE[S] \ge \frac{1}{4} D^{3/4}$. Because the multinomial counts $(N_1, \dots, N_K)$ are negatively associated \citep{joagdev1983negative}, the nondecreasing indicators $\ind\{N_i \ge k\}$ satisfy $\operatorname{Cov}(\ind\{N_i \ge k\}, \ind\{N_j \ge k\}) \le 0$ for $i \ne j$, so $\operatorname{Var}(S) \le \sum_{i=1}^K \operatorname{Var}(\ind\{N_i \ge k\}) \le \EE[S]$. For $D \ge D_0$ large enough that $\frac{1}{4} D^{3/4} \ge 2\sqrt{D}$, Chebyshev's inequality yields
\begin{align*}
    \PP\big(S < \sqrt{D}\big)
    \;\le\; \PP\Big(|S - \EE[S]| > \frac{1}{2}\EE[S]\Big)
    \;\le\; \frac{4\operatorname{Var}(S)}{(\EE[S])^2}
    \;\le\; \frac{4}{\EE[S]}
    \;\le\; 16 D^{-3/4}.
\end{align*}

\emph{Part 2.} Recall the binomial Chernoff tail bound: for $W \sim \mathrm{Binomial}(n', 1/K)$ with mean $\mu_W \le \lambda$ and any $M \ge e\lambda$, $\PP(W \ge M) \le (e\lambda / M)^M = \exp(-M\log\frac{M}{e\lambda})$. Set $M \coloneqq \lceil 4e m \rceil$.
\begin{itemize}[leftmargin=*]
    \item If $n \ge K$, then $D = K$ and $\ell = \log(eK)$. When $\lambda \ge 32\ell$, we have $m = \lambda$ and $M\log\frac{M}{e\lambda} \ge 4e\lambda \ge 128 e \ell$, so $K\,\PP(N_1 \ge M) \le K e^{-128 e \ell} < \frac{1}{8}$. When $\lambda < 32\ell$, monotonicity of $x \mapsto x\log\frac{x}{e\lambda}$ on $[e\lambda, \infty)$ together with $m \ge x^\star$ gives $M\log\frac{M}{e\lambda} \ge 4e x^\star \log\frac{x^\star}{e\lambda} = 4e\ell$, so a union bound over $[K]$ yields $\PP(\max_i N_i \ge M) \le K (eK)^{-4e} < \frac{1}{8}$.
    \item If $n < K$, then $D = n$, $\ell = \log(en)$, and $\lambda < 1 < 32\ell$. For each observation $t \in [n]$, let $N^{(t)} \coloneqq \sum_{s \ne t} \ind\{X_s = X_t\} \sim \mathrm{Binomial}(n - 1, 1/K)$. Whenever $\max_i N_i \ge M + 1$, at least one sample $t \in [n]$ satisfies $N^{(t)} \ge M$. Because $m = 1 \vee x^\star \ge x^\star > e\lambda$, we again have $M\log\frac{M}{e\lambda} \ge 4e\ell = 4e\log(en)$, so union-bounding over the $n$ samples gives
    \begin{align*}
        \PP\Big(\max_{i \in [K]} N_i > 4e m + 1\Big)
        \;\le\; \PP\Big(\max_{i \in [K]} N_i \ge M + 1\Big)
        \;\le\; n\,\PP\big(N^{(1)} \ge M\big)
        \;\le\; n (en)^{-4e}
        \;<\; \frac{1}{8}.
    \end{align*}
\end{itemize}
This completes the proof.
\end{proof}

\subsection{Isotropic Sparse Linear Bandits: Non-Convex DEM and Piecewise Decomposition}\label{app:ex-sparse-linear}

We next consider non-convex $s$-sparse linear bandits on the unit sphere $\cA = \mathbb{S}^{d-1}$ ($d \ge 2$; cf.\ \citealp{abbasi2012online,hao2020high,lattimore2020bandit}), with sparsity level $1 \le s \le d$, parameter radius $b \in (0, 1]$, non-convex parameter set
\begin{align*}
    \Theta_{s, b} \;\coloneqq\; \big\{\btheta \in \RR^d \,:\, \norm{\btheta}_0 \le s,\; \norm{\btheta}_2 \le b\big\},
\end{align*}
reward class $\cF_{s, b} \coloneqq \{f_{\btheta}(\xb) = \dotp{\btheta}{\xb} : \btheta \in \Theta_{s, b}\}$, and any isotropic Borel logging policy $\mu \in \Delta(\mathbb{S}^{d-1})$ satisfying $\EE_{X \sim \mu}[X X^\top] = \frac{1}{d}\Ib_d$ (so that $\norm{f_{\btheta} - f_{\bar{\btheta}}}_\mu = \frac{1}{\sqrt{d}}\norm{\btheta - \bar{\btheta}}_2$ for all $\btheta, \bar{\btheta} \in \RR^d$). In the piecewise-convex framework (extended to compact metric action spaces in Appendix~\ref{app:proof-piecewise-decomp}), $\cF_{s, b}$ decomposes into $M \coloneqq \binom{d}{s}$ compact convex $s$-dimensional spherical linear branches:
\begin{align}\label{eq:sparse-piece-decomp}
    \cF_{s, b} \;=\; \bigcup_{|S| = s} \cF_S,
    \qquad
    \cF_S \;\coloneqq\; \big\{f_{\btheta} \,:\, \supp(\btheta) \subseteq S,\; \norm{\btheta}_2 \le b\big\}.
\end{align}
Unlike the multiple-optima class $\cF_{K, A}$ in Appendix~\ref{app:proof-mca-sharp} where $\udec_n$ collapses, here the universal non-convex lower bound of Theorem~\ref{thm:dem-char} already captures the exact minimax rate, while the compact-metric piecewise-convex decomposition in Appendix~\ref{app:proof-piecewise-decomp} yields a matching upper bound purely from within-piece risk and Lemma~\ref{lem:mixture-kl}---without designing any sparse thresholding estimator.

\begin{proposition}[Exact Characterization of Isotropic Sparse Linear Bandits]\label{prop:ex-sparse-linear}
Under the isotropic $s$-sparse linear bandit setting above, for every $n \ge 1$,
\begin{align}\label{eq:sparse-iso-sharp}
    \offdec_{1/\sqrt{n}}(\cF_{s, b}, \mu) \;=\; b \;\wedge\; \sqrt{\frac{d}{n}},
    \qquad
    \udec_n(\cF_{s, b}, \mu) \;\asymp\; R_n(\cF_{s, b}, \mu) \;\asymp\; b \;\wedge\; \sqrt{\frac{s d \log(e d / s)}{n}}.
\end{align}
\end{proposition}

\begin{proof}
We first evaluate $\offdec_{1/\sqrt{n}}$, then establish the minimax lower bound directly via $\udec_n$ (which requires no convexity), and finally derive the matching upper bound via the compact-metric piecewise-convex decomposition in Appendix~\ref{app:proof-piecewise-decomp}.

\paragraph{Exact offline DEC.}
Because $\cF_{s, b} \subseteq \cF_{\mathrm{lin}}$, Definition~\ref{def:off-dec} and Proposition~\ref{prop:ex-linear-sphere} (with $\bSigma = \frac{1}{d}\Ib_d$, $D_{\bSigma} = d$) immediately give $\offdec_{1/\sqrt{n}}(\cF_{s, b}, \mu) \le \offdec_{1/\sqrt{n}}(\cF_{\mathrm{lin}}, \mu) = b \wedge \sqrt{d / n}$. Conversely, at center $\bar{\btheta} = \zero$, the two $1$-sparse models $\btheta_\pm \coloneqq \pm(b \wedge \sqrt{d / n})\eb_1$ belong to $\Theta_{s, b}$ (for every $s \ge 1$) and obey $\norm{f_{\btheta_\pm} - f_{\zero}}_\mu = \norm{\btheta_\pm}_2 / \sqrt{d} \le 1/\sqrt{n}$. As in Proposition~\ref{prop:ex-linear-sphere}, every $\pi \in \Delta(\mathbb{S}^{d-1})$ incurs $\max\{\subopt(\pi; f_{\btheta_+}), \subopt(\pi; f_{\btheta_-})\} \ge b \wedge \sqrt{d / n}$, proving $\offdec_{1/\sqrt{n}}(\cF_{s, b}, \mu) = b \wedge \sqrt{d / n}$.

\paragraph{Lower bound on $\udec_n$ and $R_n$ (without convexity).}
Recall from Definitions~\ref{def:decision-entropy} and~\ref{def:dem} (with $c_1 = 12$ and $c_2 = \log\frac{3}{2}$) that $\udec_n(\cF_{s, b}, \mu)$ is the supremum of all $t > 0$ admitting $(\bar{\btheta}, r)$ with $\Ent(\cF_{\bar{\btheta}, r}, t) \ge 12 n r^2 \vee \log\frac{3}{2}$. To construct a well-separated family of sparse models around $\bar{\btheta} = \zero$, we use the following packing bound (proved immediately after this proposition).

\begin{lemma}[Sparse Unit-Sphere Packing]\label{lem:sparse-packing}
For all integers $d \ge 2$ and $1 \le s \le d$, there exists a finite set $\cW \subset \{\wb \in \mathbb{S}^{d-1} : \norm{\wb}_0 \le s\}$ satisfying $\norm{\wb - \wb'}_2 \ge 1$ for all distinct $\wb, \wb' \in \cW$ and
\begin{align}\label{eq:sparse-packing}
    \log|\cW| \;\ge\; \frac{1}{64}\,s\log\Big(\frac{e d}{s}\Big) \;\vee\; \log\frac{3}{2}.
\end{align}
\end{lemma}

Let $\cW$ be the packing from Lemma~\ref{lem:sparse-packing}, and set
\begin{align*}
    u \;\coloneqq\; b \;\wedge\; \sqrt{\frac{d\log|\cW|}{12 n}},
    \qquad
    \btheta_{\wb} \;\coloneqq\; u\wb \;\;(\wb \in \cW),
    \qquad
    r \;\coloneqq\; \frac{u}{\sqrt{d}},
    \qquad
    t \;\coloneqq\; \frac{u}{16}.
\end{align*}
Every $\btheta_{\wb}$ lies in $\Theta_{s, b}$ and satisfies $\norm{f_{\btheta_{\wb}} - f_{\zero}}_\mu = u / \sqrt{d} = r$, with $12 n r^2 = \frac{12 n u^2}{d} \le \log|\cW|$. By~\eqref{eq:sphere-subopt-exact}, any action $\xb \in G_{f_{\btheta_{\wb}}}(t)$ satisfies $\frac{u}{2}\norm{\xb - \wb}_2^2 \le \frac{u}{16}$, i.e., $\norm{\xb - \wb}_2 \le 1/\sqrt{8} < \frac{1}{2}$. Because $\norm{\wb - \wb'}_2 \ge 1$ for distinct $\wb, \wb' \in \cW$, the good-action sets $\{G_{f_{\btheta_{\wb}}}(t)\}_{\wb \in \cW}$ are pairwise disjoint, so Definition~\ref{def:decision-entropy} and~\eqref{eq:sparse-packing} yield
\begin{align*}
    \Ent(\cF_{\zero, r}, t)
    \;\ge\; \log|\cW|
    \;\ge\; 12 n r^2 \;\vee\; \log\frac{3}{2}.
\end{align*}
Hence Definition~\ref{def:dem} gives
\begin{align*}
    \udec_n(\cF_{s, b}, \mu)
    \;\ge\; t \;=\; \frac{u}{16}
    \;\gtrsim\; b \;\wedge\; \sqrt{\frac{s d \log(e d / s)}{n}}.
\end{align*}
Crucially, the lower bound of Theorem~\ref{thm:dem-char} (Lemma~\ref{lem:fano-dem-lb}) requires no convexity of $\cF_{s, b}$, and therefore immediately implies
\begin{align}\label{eq:sparse-dem-lb}
    R_n(\cF_{s, b}, \mu)
    \;\ge\; \frac{1}{6}\,\udec_n(\cF_{s, b}, \mu)
    \;\gtrsim\; b \;\wedge\; \sqrt{\frac{s d \log(e d / s)}{n}}.
\end{align}

\paragraph{Upper bound via compact-metric piecewise-convex decomposition (Appendix~\ref{app:proof-piecewise-decomp}).}
First note that playing $\unif(\mathbb{S}^{d-1})$ yields $\EE_{\xb \sim \unif}[\dotp{\btheta}{\xb}] = 0$ and hence $\subopt(\unif(\mathbb{S}^{d-1}); f_{\btheta}) = \norm{\btheta}_2 \le b$ for every $\btheta \in \Theta_{s, b}$, giving $R_n(\cF_{s, b}, \mu) \le b$ (and $\mathfrak{A}_n \le R_n \le b$) for all $n \ge 1$. For $n = 1$, $b \wedge \sqrt{s d \log(e d / s)} = b$, so the upper bound holds trivially.

Assume $n \ge 2$ and consider the piecewise-convex union $\cF_{s, b} = \bigcup_{|S| = s} \cF_S$ in~\eqref{eq:sparse-piece-decomp} ($M = \binom{d}{s}$). Recall from the compact-metric extension of Theorem~\ref{thm:piecewise-decomp} in Appendix~\ref{app:proof-piecewise-decomp} that
\begin{align}\label{eq:sparse-thm42-recall}
    R_n(\cF_{s, b}, \mu)
    \;\le\; \underbrace{R_n^{\mathrm{in}}}_{\text{within-piece risk}}
    \;+\; \underbrace{\mathfrak{A}_n\big(\{\cF_S\}_{|S| = s}, \mu\big)}_{\text{cross-piece aggregation}},
    \qquad
    R_n^{\mathrm{in}} \;\coloneqq\; \max_{|S| = s} R_n(\cF_S, \mu).
\end{align}

We first bound the cross-piece aggregation complexity $\mathfrak{A}_n(\{\cF_S\}_{|S| = s}, \mu)$ in Definition~\ref{def:agg-complexity}. Fix any finite-support joint prior $\nu$ on $\{(S, f) : |S| = s,\, f \in \cF_S\}$ generating $(I, f) \sim \nu$ with $f = f_{\btheta}$ and $Z_{1:n} \given (I, f) \sim P_f^{\otimes n}$. For each $t \in \{0, \dots, n\}$, write
\begin{align*}
    g_t \;\coloneqq\; \EE_{\nu}[f \given Z_{1:t}] \;=\; f_{\bar{\btheta}_t},
    \qquad
    g_{t, I} \;\coloneqq\; \EE_{\nu}[f \given I, Z_{1:t}] \;=\; f_{\bar{\btheta}_{t, I}}.
\end{align*}
Because $V(\cdot)$ is convex, Jensen's inequality gives $\EE_{\nu}[V(g_{n, I})] \le \EE_{\nu}[V(f)]$ and $\EE_{\nu}[V(g_t)] \le \EE_{\nu}[V(g_n)]$ for every $t \le n$. Setting $n_1 \coloneqq \lfloor n / 2 \rfloor \ge 1$ and $n_2 \coloneqq n - n_1 = \lceil n / 2 \rceil \ge n / 2$, and averaging the piecewise Bayes identity~\eqref{eq:bayes-decomp} over $t \in \{n_1, \dots, n - 1\}$, we obtain
\begin{align}\label{eq:sparse-avg-decomp}
    &\EE_{\nu}\bigg[\sum_{|S| = s} p_S(\cD)\,V\big(g_S(\cD)\big) - V\big(g(\cD)\big)\bigg]
    \;=\; \EE_{\nu}\big[V(g_{n, I}) - V(g_n)\big]
    \;\le\; \EE_{\nu}\big[V(f) - V(g_n)\big] \nonumber\\
    &\qquad\le\; \underbrace{\frac{1}{n_2}\sum_{t=n_1}^{n-1} \EE_{\nu}\big[V(f) - V(g_{t, I})\big]}_{\text{(I) within-piece risk}}
    \;+\; \underbrace{\frac{1}{n_2}\sum_{t=n_1}^{n-1} \EE_{\nu}\big[V(g_{t, I}) - V(g_t)\big]}_{\text{(II) cross-piece dispersion}}.
\end{align}
We control the two underbraced terms in~\eqref{eq:sparse-avg-decomp} separately:
\begin{itemize}[leftmargin=*]
    \item \emph{Term~(I):} Fix any $t \in \{n_1, \dots, n - 1\}$ and any support $S \in \binom{[d]}{s}$ with $\PP_{\nu}(I = S) > 0$. Conditioned on $I = S$, the conditional prior $\nu_S(\cdot) \coloneqq \nu(\cdot \given I = S)$ is supported on $\cF_S$, and $g_{t, S} = \EE_{\nu_S}[f \given Z_{1:t}]$ is the $t$-sample posterior mean under $\nu_S$, so playing a maximizer of $g_{t, S}$ is Bayes-optimal for $\nu_S$ given $Z_{1:t}$ and achieves Bayes risk $\EE_{\nu}[V(f) - V(g_{t, S}) \given I = S]$. Since the Bayes risk under any prior on $\cF_S$ is at most the minimax risk $R_t(\cF_S, \mu)$, and $R_t(\cF_S, \mu) \le R_{n_1}(\cF_S, \mu)$ for $t \ge n_1$ (by ignoring extra samples), we have
    \begin{align*}
        \EE_{\nu}\big[V(f) - V(g_{t, I}) \given I = S\big]
        &\;=\; \inf_{\mathtt{Alg}_t} \EE_{f \sim \nu_S}\EE_{P_f^{\otimes t}}\Big[\subopt\big(\mathtt{Alg}_t(Z_{1:t}); f\big)\Big] \\
        &\;\le\; R_t(\cF_S, \mu)
        \;\le\; R_{n_1}(\cF_S, \mu)
        \;\le\; R_{n_1}^{\mathrm{in}}.
    \end{align*}
    Taking expectation over $I$ and averaging over $t \in \{n_1, \dots, n - 1\}$ bounds Term~(I) by $R_{n_1}^{\mathrm{in}} = R_{\lfloor n / 2 \rfloor}^{\mathrm{in}}$.
    \item \emph{Term~(II):} Since $V(f_{\btheta}) = \norm{\btheta}_2$ for linear rewards on $\mathbb{S}^{d-1}$, the reverse triangle inequality and isotropy ($\norm{\btheta - \btheta'}_2 = \sqrt{d}\norm{f_{\btheta} - f_{\btheta'}}_\mu$) give
    \begin{align*}
        V(g_{t, I}) - V(g_t)
        \;=\; \norm{\bar{\btheta}_{t, I}}_2 - \norm{\bar{\btheta}_t}_2
        \;\le\; \norm{\bar{\btheta}_{t, I} - \bar{\btheta}_t}_2
        \;=\; \sqrt{d}\,\norm{g_{t, I} - g_t}_\mu.
    \end{align*}
    Because $Z_{t+1} \perp (I, Z_{1:t}) \given f$, the conditional observation laws $\bar{P}_{t, I} \coloneqq \EE[P_f \given I, Z_{1:t}]$ and $\bar{P}_t \coloneqq \EE[P_f \given Z_{1:t}]$ are mixtures of $P_f$ with mean functions $g_{t, I}$ and $g_t$, respectively. Applying Cauchy--Schwarz, Lemma~\ref{lem:mixture-kl}, and the chain rule for mutual information yields
    \begin{align*}
        \frac{1}{n_2}\sum_{t=n_1}^{n-1} \EE_{\nu}\big[V(g_{t, I}) - V(g_t)\big]
        &\;\le\; \sqrt{\frac{d}{n_2}\sum_{t=n_1}^{n-1} \EE_{\nu}\big[\norm{g_{t, I} - g_t}_\mu^2\big]} \\
        &\;\le\; \sqrt{\frac{4 d}{n_2}\sum_{t=n_1}^{n-1} I(I; Z_{t+1} \given Z_{1:t})} \\
        &\;=\; \sqrt{\frac{4 d}{n_2}\,I(I; Z_{n_1+1:n} \given Z_{1:n_1})}
        \;\le\; \sqrt{\frac{4 d \log M}{n_2}}
        \;\le\; \sqrt{\frac{8 s d \log(e d / s)}{n}},
    \end{align*}
    where the last two inequalities use $I(I; Z_{n_1+1:n} \given Z_{1:n_1}) \le H(I) \le \log M = \log\binom{d}{s} \le s\log(e d / s)$ and $n_2 \ge n / 2$.
\end{itemize}
Taking the supremum over $\nu$ in~\eqref{eq:sparse-avg-decomp} and combining with $\mathfrak{A}_n \le b$ gives
\begin{align}\label{eq:sparse-agg-ub}
    \mathfrak{A}_n\big(\{\cF_S\}_{|S| = s}, \mu\big)
    \;\le\; b \;\wedge\; \bigg(R_{\lfloor n / 2 \rfloor}^{\mathrm{in}} + \sqrt{\frac{8 s d \log(e d / s)}{n}}\bigg).
\end{align}
Substituting~\eqref{eq:sparse-agg-ub} into~\eqref{eq:sparse-thm42-recall} reduces the problem to bounding the within-piece risk $R_m^{\mathrm{in}}$:
\begin{align}\label{eq:sparse-reduced-ub}
    R_n(\cF_{s, b}, \mu)
    \;\le\; b \;\wedge\; \bigg(\underbrace{R_n^{\mathrm{in}}}_{\text{within-piece}} \;+\; \underbrace{R_{\lfloor n / 2 \rfloor}^{\mathrm{in}} + \sqrt{\frac{8 s d \log(e d / s)}{n}}}_{\text{cross-piece via~\eqref{eq:sparse-agg-ub}}}\bigg).
\end{align}

It remains to bound the within-piece risk $R_m^{\mathrm{in}} = \max_{|S| = s} R_m(\cF_S, \mu)$ ($m \ge 1$) by applying Proposition~\ref{prop:ex-linear-sphere} directly. Fix any support $S \subseteq [d]$ of size $|S| = s \ge 1$. On $\cF_S$, every reward $f_{\btheta}(\xb) = \dotp{\btheta_S}{\xb_S}$ depends only on the coordinate projection $\xb_S$, whose image over $\xb \in \mathbb{S}^{d-1}$ is $\cA_S \coloneqq \mathbb{B}_2^s$ when $s < d$ and $\cA_S \coloneqq \mathbb{S}^{d-1}$ when $s = d$ (satisfying $\mathbb{S}^{s-1} \subseteq \cA_S \subseteq \mathbb{B}_2^s$ in all cases). The pushed-forward logging policy $\mu_S \in \Delta(\cA_S)$ of $X_S$ ($X \sim \mu$) has covariance
\begin{align*}
    \bSigma_S \;\coloneqq\; \EE_{X \sim \mu}\big[X_S X_S^\top\big] \;=\; \frac{1}{d}\,\Ib_s,
    \qquad
    T_{\bSigma_S} \;\coloneqq\; \operatorname{tr}(\bSigma_S^{-1}) \;=\; s d.
\end{align*}
Applying Proposition~\ref{prop:ex-linear-sphere} directly on $\cA_S$ in dimension $s$ immediately yields
\begin{align}\label{eq:sparse-rin-exact}
    R_m^{\mathrm{in}}
    \;=\; \max_{|S| = s} R_m(\cF_S, \mu)
    \;\asymp\; b \;\wedge\; \sqrt{\frac{T_{\bSigma_S}}{m}}
    \;=\; b \;\wedge\; \sqrt{\frac{s d}{m}}
    \qquad \text{for every } m \ge 1.
\end{align}
Substituting~\eqref{eq:sparse-rin-exact} (at $m = n$ and $m = \lfloor n / 2 \rfloor \ge n / 3$) into~\eqref{eq:sparse-reduced-ub} yields
\begin{align*}
    R_n(\cF_{s, b}, \mu)
    \;\lesssim\; b \;\wedge\; \bigg(\underbrace{\sqrt{\frac{s d}{n}}}_{\text{within-piece}} \;+\; \underbrace{\sqrt{\frac{s d \log(e d / s)}{n}}}_{\text{cross-piece}}\bigg)
    \;\asymp\; b \;\wedge\; \sqrt{\frac{s d \log(e d / s)}{n}}.
\end{align*}
Combining this matching upper bound with~\eqref{eq:sparse-dem-lb} and the universal bound $\udec_n(\cF_{s, b}, \mu) \le 6 R_n(\cF_{s, b}, \mu)$ (Lemma~\ref{lem:fano-dem-lb}) completes the proof of~\eqref{eq:sparse-iso-sharp}.
\end{proof}

\begin{proof}[Proof of Lemma~\ref{lem:sparse-packing}]
We consider two regimes according to $d / s$:
\begin{itemize}[leftmargin=*]
    \item \emph{Case 1: $d \le 16 e^4 s$.} Here $\log(e d / s) \le 5 + \log 16 < 8$. If $s \le 3$, take $\cW \coloneqq \{\eb_1, -\eb_1\}$, which has $\norm{\eb_1 - (-\eb_1)}_2 = 2 \ge 1$ and $\log|\cW| = \log 2 \ge \frac{1}{64}\,s\log(e d / s) \vee \log\frac{3}{2}$. If $s \ge 4$, take the $s$-dimensional hypercube packing $\cW \subset \frac{1}{\sqrt{s}}\{-1, +1\}^s \times \{0\}^{d-s} \subset \mathbb{S}^{d-1}$ from Proposition~\ref{prop:ex-linear-sphere}, which has $\norm{\wb - \wb'}_2 \ge 1$ and $\log|\cW| \ge \frac{s}{8} \ge \frac{1}{64}\,s\log(e d / s) \vee \log\frac{3}{2}$.
    \item \emph{Case 2: $d > 16 e^4 s$.} If $s = 1$, take $\cW \coloneqq \{\eb_1, \dots, \eb_d\}$, which has $\norm{\eb_i - \eb_j}_2 = \sqrt{2} \ge 1$ and $\log|\cW| = \log d \ge \frac{1}{2}\log(e d) \vee \log\frac{3}{2}$. If $s \ge 2$, let $\cS \subseteq \binom{[d]}{s}$ be a maximal collection with $|S \cap S'| \le s / 2$ for distinct $S, S' \in \cS$, and set $r_s \coloneqq \lfloor s / 2 \rfloor \in [s / 4, s / 2]$. For any fixed $S \in \binom{[d]}{s}$, every $S' \in \binom{[d]}{s}$ with $|S \cap S'| > s / 2$ has $q \coloneqq |S' \setminus S| \le r_s$. Since $d - s > (16 e^4 - 1) s > 2 r_s$, we have $\binom{d - s}{q} \le \binom{d - s}{r_s}$ for all $q \le r_s$, so at most $\sum_{q=0}^{r_s}\binom{s}{s - q}\binom{d - s}{q} \le 2^s\binom{d - s}{r_s}$ sets violate $|S \cap S'| \le s / 2$. By maximality of $\cS$,
    \begin{align*}
        |\cS|
        \;\ge\; \frac{\binom{d}{s}}{2^s\binom{d - s}{r_s}}
        \;\ge\; \frac{(d / s)^s}{2^s (e d / r_s)^{r_s}}
        \;\ge\; \frac{(d / s)^s}{2^s (4 e d / s)^{s / 2}}
        \;=\; \Big(\frac{d}{16 e s}\Big)^{s / 2}.
    \end{align*}
    Since $d / (16 e s) > e^3$, we have $\log|\cS| \ge \frac{s}{2}\log\frac{d}{16 e s} \ge 3 > \log\frac{3}{2}$ and $(d / (16 e s))^4 > e^9 \cdot \frac{d}{16 e s} > \frac{e d}{s}$, giving $\log|\cS| \ge \frac{s}{8}\log(e d / s)$. Setting $\cW \coloneqq \{\frac{1}{\sqrt{s}}\mathbf{1}_S : S \in \cS\}$ yields $\norm{\wb_S}_2 = 1$, $\norm{\wb_S}_0 = s$, and $\norm{\wb_S - \wb_{S'}}_2^2 = \frac{2(s - |S \cap S'|)}{s} \ge 1$ for distinct $S, S' \in \cS$.
\end{itemize}
In all cases, $\cW$ satisfies~\eqref{eq:sparse-packing}.
\end{proof}

Notice that from the piecewise-convex viewpoint in Theorem~\ref{thm:piecewise-decomp}, the within-piece risk is $R_n^{\mathrm{in}} \asymp b \wedge \sqrt{s d / n}$, so in the unsaturated regime with $d / s$ sufficiently large (where $R_n^{\mathrm{in}} = o(R_n)$), Theorem~\ref{thm:piecewise-decomp} gives $\mathfrak{A}_n \asymp R_n \asymp \sqrt{s d \log(e d / s) / n}$, isolating the support-selection penalty $\sqrt{\log(e d / s)}$. Meanwhile, naive convexification fails polynomially: relaxing $\cF_{1, 1}$ to its convex hull $\conv(\cF_{1, 1}) = \{f_{\btheta} : \norm{\btheta}_1 \le 1\} \supseteq \{f_{\btheta} : \norm{\btheta}_2 \le 1/\sqrt{d}\}$ inflates the risk at $n = d^3$ from $\Theta(\sqrt{\log d} / d)$ to $\Omega(1 / \sqrt{d})$, losing a factor of $\sqrt{d / \log d}$.

\section{Auxiliary Lemmas}\label{app:auxiliary}

This section collects standard results from the literature used in the proofs.

\begin{lemma}[Sion's Minimax Theorem, {\citealt{sion1958general}}]\label{lem:sion}
Let $\cX$ be a compact convex subset of a linear topological space, let $\cY$ be a convex subset of a linear topological space, and let $\phi : \cX \times \cY \to \RR$ be a function such that $\phi(\cdot, y)$ is lower semicontinuous and convex on $\cX$ for every $y \in \cY$, and $\phi(x, \cdot)$ is upper semicontinuous and concave on $\cY$ for every $x \in \cX$. Then $\min_{x \in \cX}\sup_{y \in \cY} \phi(x, y) = \sup_{y \in \cY}\min_{x \in \cX} \phi(x, y)$.
\end{lemma}

\begin{lemma}[Fano's Inequality, {\citealt[Proposition~15.12]{wainwright2019high}}]\label{lem:fano-std}
Let $\{P_1, \dots, P_M\}$ be probability measures with $M \ge 2$, let $Q$ be a reference measure with $P_i \ll Q$ for all $i \in [M]$, and let $\hat{\Psi}$ be any estimator taking values in $[M]$. Then $\max_{i \in [M]} P_i(\hat{\Psi} \ne i) \ge \frac{1}{M}\sum_{i=1}^M P_i(\hat{\Psi} \ne i) \ge 1 - \frac{\frac{1}{M}\sum_{i=1}^M \kl{P_i}{Q} + \log 2}{\log M}$.
\end{lemma}

\begin{lemma}[Bretagnolle--Huber Inequality, {\citealt[Lemma~2.6]{tsybakov2009introduction}}]\label{lem:bh}
For any two probability measures $P, Q$ on the same measurable space, $1 - \tv{P}{Q} \ge \frac{1}{2}\exp(-\kl{P}{Q})$.
\end{lemma}

\begin{lemma}[Gaussian Mills Ratio, {\citealt{gordon1941values}}]\label{lem:mills}
Let $\Phi$ and $\phi$ denote the standard normal cumulative distribution function and density. For every $x > 0$,
\begin{align*}
    \frac{x}{x^2 + 1}\,\phi(x) \;\le\; 1 - \Phi(x) \;\le\; \frac{1}{x}\,\phi(x).
\end{align*}
\end{lemma}

\bibliographystyle{ims}
\bibliography{reference}

\end{document}